\documentclass[10pt]{article}
\usepackage[a4paper,hmargin=.765in,top=.715in,bottom=.745in]{geometry}
\usepackage[T1]{fontenc}
\usepackage{lmodern}
\usepackage{amsmath,amssymb,amsthm,mathtools,bm}
\usepackage{microtype}
\usepackage{float,graphicx,booktabs,tabularx,array,caption}
\usepackage{xcolor}
\usepackage[round,authoryear]{natbib}
\usepackage{hyperref}
\usepackage[capitalize,nameinlink,noabbrev]{cleveref}
\definecolor{linkblue}{RGB}{21,68,105}
\hypersetup{pdfauthor={Arian Eamaz},colorlinks=true,linkcolor=linkblue,citecolor=linkblue,urlcolor=linkblue,
 pdftitle={Threshold Kernels: How Discrete Jumps Govern Dense Low-Bit Training},
 pdfkeywords={quantization-aware training, straight-through estimators, threshold crossings, cross-entropy, linear complementarity}}
\usepackage{titlesec,enumitem,needspace}
\setlist{nosep,leftmargin=*}
\titleformat{\section}{\large\bfseries}{\thesection}{.65em}{}
\titleformat{\subsection}{\normalsize\bfseries}{\thesubsection}{.65em}{}
\titlespacing*{\section}{0pt}{7pt plus 1pt minus 1pt}{2pt}
\titlespacing*{\subsection}{0pt}{5pt plus 1pt minus 1pt}{1pt}
\titlespacing*{\paragraph}{0pt}{2pt plus 1pt}{.55em}
\AtBeginDocument{%
 \setlength{\abovedisplayskip}{3pt plus 1pt minus 1pt}
 \setlength{\belowdisplayskip}{3pt plus 1pt minus 1pt}
 \setlength{\abovedisplayshortskip}{2pt plus 1pt}
 \setlength{\belowdisplayshortskip}{4pt plus 1pt minus 1pt}}
\newtheoremstyle{compact}{3pt}{3pt}{\itshape}{}{\bfseries}{.}{.5em}{}
\theoremstyle{compact}
\definecolor{pale}{RGB}{237,245,248}
\definecolor{navy}{RGB}{15,63,88}

\newtheorem{theorem}{Theorem}[section]
\newtheorem{lemma}[theorem]{Lemma}
\newtheorem{proposition}[theorem]{Proposition}
\newtheorem{corollary}[theorem]{Corollary}
\theoremstyle{remark}

\crefname{lemma}{Lemma}{Lemmas}
\crefname{corollary}{Corollary}{Corollaries}
\crefname{proposition}{Proposition}{Propositions}
\providecommand{\ba}{\mathbf{a}}
\providecommand{\bb}{\mathbf{b}}

\providecommand{\bd}{\mathbf{d}}
\providecommand{\be}{\mathbf{e}}
\providecommand{\bg}{\mathbf{g}}

\providecommand{\bj}{\mathbf{j}}

\providecommand{\bl}{\mathbf{l}}

\providecommand{\bp}{\mathbf{p}}
\providecommand{\bq}{\mathbf{q}}
\providecommand{\br}{\mathbf{r}}
\providecommand{\bs}{\mathbf{s}}
\providecommand{\bt}{\mathbf{t}}
\providecommand{\bu}{\mathbf{u}}
\providecommand{\bv}{\mathbf{v}}
\providecommand{\bw}{\mathbf{w}}
\providecommand{\bx}{\mathbf{x}}
\providecommand{\by}{\mathbf{y}}
\providecommand{\bz}{\mathbf{z}}
\providecommand{\bA}{\mathbf{A}}
\providecommand{\bB}{\mathbf{B}}
\providecommand{\bC}{\mathbf{C}}
\providecommand{\bD}{\mathbf{D}}

\providecommand{\bF}{\mathbf{F}}
\providecommand{\bG}{\mathbf{G}}
\providecommand{\bH}{\mathbf{H}}
\providecommand{\bI}{\mathbf{I}}
\providecommand{\bJ}{\mathbf{J}}
\providecommand{\bK}{\mathbf{K}}
\newcommand{\Kpi}{{\bK_{\pi}}}
\newcommand{\afail}{{\delta}}
\providecommand{\bM}{\mathbf{M}}

\providecommand{\bO}{\mathbf{O}}
\providecommand{\bP}{\mathbf{P}}
\providecommand{\bQ}{\mathbf{Q}}
\providecommand{\bR}{\mathbf{R}}

\providecommand{\bU}{\mathbf{U}}
\providecommand{\bV}{\mathbf{V}}
\providecommand{\bW}{\mathbf{W}}
\providecommand{\bX}{\mathbf{X}}
\providecommand{\bY}{\mathbf{Y}}
\providecommand{\bZ}{\mathbf{Z}}
\newcommand{\bff}{\mathbf{f}}
\newcommand{\bzero}{\mathbf{0}}
\newcommand{\bsens}[1]{{\mathbf{d}^{\mathrm{in}}_{#1}}}
\newcommand{\Xf}{\mathbf{h}}
\newcommand{\Hf}{\mathbf{t}}

\providecommand{\bGamma}{\boldsymbol{\Gamma}}
\providecommand{\bLambda}{\boldsymbol{\Lambda}}
\providecommand{\bSigma}{\boldsymbol{\Sigma}}
\providecommand{\bmu}{\boldsymbol{\mu}}

\providecommand{\btheta}{\boldsymbol{\theta}}
\providecommand{\bomega}{\boldsymbol{\omega}}

\providecommand{\bupsilon}{\boldsymbol{\upsilon}}
\providecommand{\bell}{\boldsymbol{\ell}}

\providecommand{\bxi}{\boldsymbol{\xi}}
\providecommand{\bpsi}{\boldsymbol{\psi}}

\providecommand{\bchi}{\boldsymbol{\chi}}

\providecommand{\bDelta}{\boldsymbol{\Delta}}

\providecommand{\bOmega}{\boldsymbol{\Omega}}
\providecommand{\bPhi}{\boldsymbol{\Phi}}

\newcommand{\E}{\mathbb E}
\newcommand{\R}{\mathbb R}

\newcommand{\PP}{\mathbb P}
\newcommand{\eps}{\varepsilon}
\newcommand{\op}{\top}
\newcommand{\one}{\mathbf 1}
\newcommand{\diag}{\operatorname{diag}}
\newcommand{\sym}{\operatorname{sym}}
\newcommand{\Lip}{\mathcal L}
\newcommand{\tO}{\widetilde{\mathcal{O}}}
\newcommand{\cK}{\mathfrak c_K}
\newcommand{\cG}{\mathfrak c_G}
\newcommand{\obs}{\mathrm{obs}}
\newcolumntype{Y}{>{\raggedright\arraybackslash}X}
\newcolumntype{L}[1]{>{\raggedright\arraybackslash}p{#1}}
\allowdisplaybreaks[1]

\newcommand{\bzeta}{\boldsymbol{\zeta}}
\newcommand{\bPi}{\boldsymbol{\Pi}}
\newcommand{\pdrv}[1]{{\bp^{\mathrm{sig}}_{#1}}}
\newcommand{\KL}{\operatorname{KL}}
\newcommand{\sm}{\operatorname{softmax}}

\newcommand{\tr}{\operatorname{tr}}

\newcommand{\Cov}{\operatorname{Cov}}
\newcommand{\sgn}{\operatorname{sgn}}
\newcommand{\risk}{\mathcal R}
\newcommand{\tok}{\lesssim_*}

\begin{document}

\begin{center}
{\LARGE\bfseries Threshold Kernels:\par}
{\Large\bfseries How Discrete Jumps Govern Dense Low-Bit Training\par}
\smallskip
{\large Arian Eamaz\par}
{\small\href{mailto:aeamaz2@uic.edu}{\texttt{aeamaz2@uic.edu}}\par}
\end{center}
\begin{abstract}%
A network with binary weights and activations has identical cross-entropy on two datasets at every weight setting. Yet straight-through training drives loss to zero on one, while loss on the other grows at least linearly in cumulative step size over an interval that lengthens with width. Backpropagation treats rounding as the identity, so an ignored input coordinate affects updates and gradient inner products reverse the ranking. Our threshold kernel predicts deployed loss in dense three-layer networks of width $m$ by weighting jumps by crossing frequency. Write $T$ for one plus cumulative step size. Under diagonal stability, $T$ times loss converges to an explicit constant as $m,T\to\infty$ with $\log T=o(m^\gamma)$, $0<\gamma<1/18$ fixed. Bounded unbiased minibatch weights preserve the limit, and averaging over $\log T$ extends the law to $\log T$ of order $\sqrt m$, up to logarithmic factors. For conflicting labels we derive equilibria and sampling costs. On handwritten digits with four-bit weights and activations at width 16,384, the kernel predicts loss within $2\%$, while gradient inner products underestimate loss by about $55\%$.
\end{abstract}

{\small\textbf{Keywords.} Low-bit training, straight-through estimators, threshold crossings, cross-entropy, linear complementarity.\par}

\section{Introduction}\label{sec:intro}
Rounding weights and activations to a few bits substantially reduces the memory and compute cost of neural networks \citep{ma2024,mx2023}. In quantization-aware training, the optimizer updates continuous \emph{shadow weights} while the forward pass evaluates their rounded values, or \emph{codes} \citep{hubara2018}; because the ordinary derivative vanishes inside every rounding interval, training relies on the straight-through estimator (STE), which passes gradients through rounding as if rounding were the identity \citep{bengio2013}. Yet whether STE training converges, how fast deployed loss decays, and why it can unexpectedly fail have remained central questions driving research and debate in recent years.

To see how sharply STE can defy standard intuition, take two training sets of three inputs each, all with the same label in a two-class problem:
\[
 \mathcal X=\{(5,0,0),(0,5,0),(-5,-5,1)\},\qquad
 \mathcal X'=\{(5,0,-4),(0,5,-4),(-5,-5,1)\}.
\]
A classifier that ignores its input solves both tasks. Round the weights and hidden activations of a three-layer network to $\pm1$. For any binary weights $(\zeta_1,\zeta_2,\zeta_3)$,
\[
 \sgn(5\zeta_j-4\zeta_3)=\zeta_j=\sgn(5\zeta_j),\qquad j=1,2,
\]
so every first-layer unit returns the same codes on both datasets. \emph{The two sets therefore induce the exact same loss at every setting of the weights.} Yet when we train all three layers from the same Gaussian initialization at width $65{,}536$, by the time the step sizes sum to $16$, the mean cross-entropy has fallen from $0.99$ to $0.14$ on $\mathcal X$ while rising to $2.86$ on $\mathcal X'$ (Figure~\ref{fig:sat}(a)).

\Cref{thm:failure} proves both outcomes in the wide-network limit. Letting $T$ be one plus the sum of the step sizes, the loss on $\mathcal X$ decays as $2.06/T$, whereas the loss on $\mathcal X'$ grows at least linearly in $T$ over an interval that lengthens with the width. By contrast, the usual gradient-based diagnostic ranks the two tasks in the wrong order. In a wide smooth network, a gradient step driven by input $\bx_j$ changes the score $f_c(\bx_i)$ of class $c$ in proportion to the inner product of the score gradients at $\bx_i$ and $\bx_j$. At initialization, these inner products form the neural tangent kernel (NTK) \citep{jacot2018}. The true gradient of a rounded network is zero almost everywhere, so we apply the NTK formula to the STE gradients $\widehat\nabla f_c$ that training uses:
\[
 G^0_{ij}=\lim_{m\to\infty}\bigl\langle\widehat\nabla f_c(\bx_i),\,\widehat\nabla f_c(\bx_j)\bigr\rangle ,
\]
where $m$ is the hidden width, the gradients are taken at initialization, and the limit holds in probability and is the same for every class. Equation~\eqref{gram} gives its value. The resulting Gram matrix $\bG^0$ is positive definite on both sets. If training followed $\bG^0$, the loss would decay as $1.80/T$ on $\mathcal X$ and as $0.155/T$ on $\mathcal X'$. The failing dataset would thus look almost twelve times easier.

The divergence begins on the backward pass. Because the STE multiplies the error at each first-layer unit by the original input, the entry $-4$ in the first two examples of $\mathcal X'$ drives the third weight even though the sign of that weight has no effect on the codes of those two examples. On the third example, however, the first two terms cancel whenever $\zeta_1=-\zeta_2$, leaving the third weight alone to decide the code. Updates from the first two examples therefore push the third weight across its threshold and systematically lower the margin of the third example.

Because a rounded network's predictions change only when an update moves a shadow weight or hidden activation across a rounding threshold, we \emph{count} these crossings and \emph{trace} how each discrete jump alters the class scores. The resulting operator is a \emph{threshold kernel} $\bK$, determined before training by the inputs, the rounding grid, and the initialization law. Its entry $K_{ij}$ measures the change in a class score on input $i$ per unit training signal from input $j$. Unlike a Gram matrix, $\bK$ can be asymmetric because input $j$ drives the update while input $i$ determines its effect---and on the two datasets above, $\bK$ predicts both outcomes.

\begin{figure}[!t]
\centering\includegraphics[width=.96\textwidth]{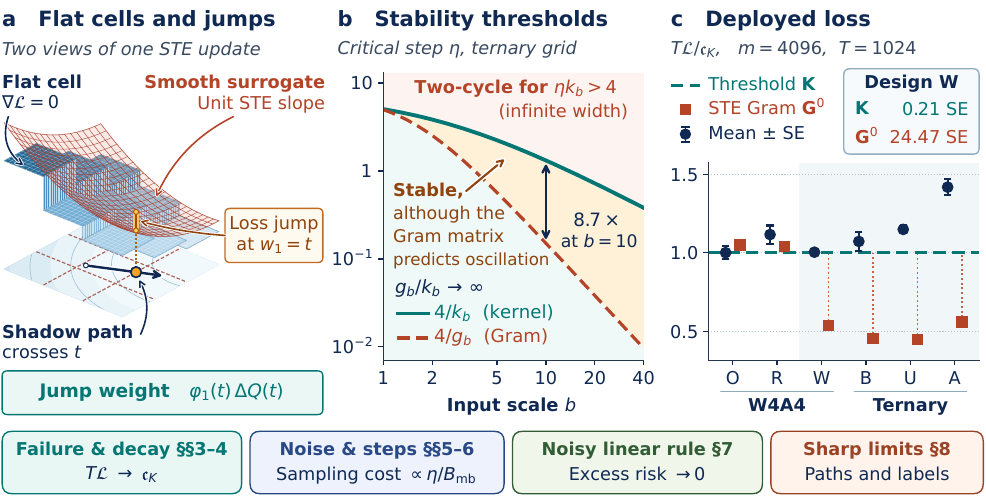}
\caption{\textbf{How rounding changes the loss.} (a) One update moves two shadow weights along the arrow. The deployed loss (blue) stays flat until one weight crosses a rounding threshold (orange dot). The gold segment marks the drop in loss. The red mesh illustrates the smooth response assumed in the backward pass. (b) The threshold response $k_b$ and gradient estimate $g_b$ give different critical steps for a balanced binary task at input scale $b$ (\cref{prop:critical}). (c) Dots give the mean scaled loss $T\Lip$ divided by the threshold prediction $\cK$, with one standard error (SE). Squares give the Gram prediction in the same units (Table~\ref{tab:main}).}\label{fig:hero}
\end{figure}

Write $\cK$ and $\cG$ for the coefficients of $1/T$ in the loss $\Lip$ predicted by $\bK$ and $\bG^0$, respectively. In Figure~\ref{fig:hero}, $\eta$ is the step size and $B_{\rm mb}$ the batch size. To compare the two predictions across regimes, panel~(c) varies the inputs and the rounding grid: the six designs use orthogonal ($\mathsf O$) or correlated ($\mathsf R$) inputs, scaled orthogonal inputs with four-bit ($\mathsf W$) or ternary ($\mathsf B,\mathsf U$) grids, and unequally scaled correlated inputs ($\mathsf A$). Table~\ref{tab:designs} lists the matrices and spacings.

In the opening example, changing the last coordinate to $-4$ affects only $K_{31}$ and $K_{32}$. Both fall from $-2.18$ to $-3.45$. A unit signal from either of the first two examples raises its own score by $4.62$. A signal from the third raises its own by $4.94$ and lowers each of the first two by $3.77$. Now no nonnegative combination of signals increases all three margins, the gaps between correct and competing scores. Halving the first-layer step restores convergence (Section~\ref{sec:separate}).

To see why a single weight change can help one input and hurt another, consider the ternary grid in Figure~\ref{fig:hero}(a). The arrow on the floor traces two shadow weights while all others remain fixed. Inside each rectangle both rounded weights stay fixed, giving the flat blue step above that rectangle. Let $Q$ round to the nearest of $-1,0,1$. Moving from $0.47$ to $0.49$ leaves the code at zero. An equal step to $0.51$ crosses the dashed line at $t=0.50$. At the orange dot the code jumps by $\Delta Q(t)=1$. The gold segment shows the drop in loss on this input. The same jump could raise the loss on another. The red mesh illustrates how the STE can move on a flat step by assigning slope one to rounding.

For a small common shift $h>0$, only weights between $t-h$ and $t$ cross $t$. With standard Gaussian density $\varphi_1$, their expected fraction is about $h\varphi_1(t)$. Multiplying by $\Delta Q(t)$ gives the mean code change to first order. A larger step widens the crossing interval while the jump stays fixed. In Figure~\ref{fig:hero}(b), this difference changes the predicted range of stable steps. Between the curves the Gram model predicts oscillation, yet the wide network converges to equal class probabilities on the balanced task (Section~\ref{sec:steps}).

\paragraph{From one update to a training trajectory.}
The same $m\times m$ matrix sends errors backward and code changes forward (Figure~\ref{fig:mechanism}). At width $m$, a bounded cumulative signal can change order $\sqrt m$ first codes up to logarithms. Together the changes can shift a second-layer input by about $m^{-1/4}$. Since one second-layer unit contributes only $\mathcal{O}(m^{-1/2})$ to a score, we must account for these shifts. By revealing the matrix in stages we can count crossings along every path of bounded total update size (\cref{thm:resp}).

\paragraph{Main result.} We derive the loss law from the threshold kernel.
Call $\bK$ \emph{diagonally stable} if positive row weights make its symmetric part positive definite. Write $\Lip_k$ for loss after $k$ steps of sizes $\eta_t$ and $T_k=1+\sum_{t<k}\eta_t$. For each input $i$ of weight $\pi_i$, divide each rival's probability by the correct class probability and multiply by $\pi_iT_k$. Stack these ratios in $\bd_k^\obs$. Under diagonal stability, for bounded nonnegative steps and $m,T_k\to\infty$ with $\log T_k=o(m^\gamma)$, $0<\gamma<1/18$ fixed, \cref{main} gives
\[
 T_k\Lip_k\xrightarrow{\PP}\cK,\qquad
 \bd_k^\obs\xrightarrow{\PP}\bq,\qquad
 \cK=\sum_{i,c}q_{ic}.\]
The arrows denote convergence in probability. Section~\ref{sec:law} computes $\bq$ from $\bK$ and the labels. Each $q_{ic}/\cK$ gives the limiting share of loss due to comparison $(i,c)$. For symmetric kernels $\cK$ is the inverse squared margin (\cref{thm:geometry}). Bounded, unbiased minibatch weights preserve both limits (\cref{thm:batch}). Figure~\ref{fig:hero}(c) tests the prediction $T\Lip/\cK\approx1$ on six designs.

\Needspace{5\baselineskip}
\paragraph{Duration of the loss law.}
For networks with rectified linear unit (ReLU) activations, \citet[Theorem~2]{yu2025} prove that the empirical tangent kernel departs from its limit during fixed-width binary cross-entropy gradient flow. Their theorem does not locate the departure time. \citet{geiger2020} identify a square-root width scale for output growth through scaling arguments and experiments. For rounded networks, \cref{thm:long} bounds the duration of the loss law from both sides. Averaging $T\Lip$ over $\log T$ preserves the constant through $\log T\le\sqrt m/(\log m)^{\beta_2}$ for some $\beta_2>0$, including under minibatch sampling. At log times of order $\sqrt m$ the scaled loss can have a random limit (\cref{thm:kink}). Since the largest code magnitude $W_{\max}$ bounds each score by $W_{\max}^2\sqrt m$, even the average diverges for $\log T\ge(2+\kappa_1)W_{\max}^2\sqrt m$ with any fixed $\kappa_1>0$.

\paragraph{Conflicting labels.}
Opposite errors can cancel at the output yet move the first layer because the original inputs differ. Section~\ref{sec:equilibria} derives the bias in class probabilities and the cost of sampling. Sections~\ref{sec:steps}--\ref{sec:counter} study large steps, a noisy linear rule and limits on uniform prediction. Section~\ref{sec:experiments} tests the predictions on synthetic inputs and digits. Sections~\ref{sec:related} and~\ref{sec:discussion} discuss related work, implications, scope, and three reusable proof techniques.

\subsection{Notation and conventions}\label{sec:notation}
Bold lowercase and uppercase letters denote vectors and matrices. We stack arrays row by row. Superscripts $0,\top,\mathrm H$ denote initialization (on network variables), transpose and Hermitian transpose. Write $\sym(\bA)=(\bA+\bA^\op)/2$. We use $\bA\preceq\bB$ when $\bB-\bA$ is positive semidefinite and $\succ0$ for positive definiteness. Write $[m]=\{1,\ldots,m\}$, $\bI$ for the identity, $\bzero,\one$ for zeros and ones, $\one_E$ for an indicator and $[x]_+=\max(x,0)$ entrywise. Norms are Euclidean or Frobenius. Subscripts $1,\infty,{\rm op},F$ denote the sum of absolute entries, maximum absolute entry, operator and Frobenius norms. Logarithms are natural unless marked.

Write $\PP,\E$ for probability and expectation, $\xrightarrow{\PP}$ for convergence in probability and $\lambda_{\min}$ for the smallest eigenvalue. \emph{With high probability} means with probability tending to one as $m$ grows. A subscript $\afail$ allows dependence on the chosen failure probability. We write $\lesssim$ for an upper bound up to a constant, $\asymp$ for bounds in both directions and $\tO,\tok$ to allow powers of $\log m$. For $a_m>0$, $\mathcal{O}_\PP(a_m)$ means the ratio to $a_m$ is bounded in probability, $o_\PP(a_m)$ means the ratio tends to zero in probability, and $\Theta_\PP(a_m)$ bounds both a positive ratio and its reciprocal in probability. We often omit $k$ on $S_k,T_k$.

\section{The threshold kernel}\label{sec:model}
Table~\ref{tab:layers} compares the effect of a training signal from input $\bx_j$ on the score at $\bx_i$. At initialization, $\Gamma_{ij}$ and $\Lambda_{ij}$ are the mean products of the two inputs' codes in the first and second hidden layers. Write $\nu$ for the mean squared weight code and $p_{\rm w}$ for the mean squared multiplier applied to a weight update. The jump densities $\rho$ and $\chi_i$ weight each threshold by its jump size for weights and second-layer activations, respectively. The vector $\bsens{i}$ measures how the mean first code changes when the first-layer shadows shift.
\begin{table}[H]
\centering\small
\caption{The response at $i$ to an error at $j$. The first-layer terms can disagree even in sign.}\label{tab:layers}
\begin{tabularx}{\linewidth}{@{}lccY@{}}
\toprule Layer&Threshold $K_{ij}$&Gradient Gram $G^0_{ij}$&What the gradient calculation uses\\\midrule
Output&$\rho\Lambda_{ij}$&$p_{\rm w}\Lambda_{ij}$&Squared mask in place of crossing density\\\midrule
Middle&$\chi_i\nu\rho\Gamma_{ij}$&$p_{\rm w}\nu\Gamma_{ij}$&A unit slope through the second quantizer\\\midrule
First&$\chi_i\nu^2(\bsens{i})^\op\bx_j$&$p_{\rm w}\nu^2\bx_i^\op\bx_j$&Input $\bx_i$ in place of code sensitivity $\bsens{i}$\\\bottomrule
\end{tabularx}
\end{table}

\subsection{Predictions and training updates}
Fix $N$ examples $(\bx_i,y_i)\in\R^d\times\{1,\ldots,C\}$, $C\ge2$, with $\pi_i>0$, $\sum_i\pi_i=1$. Inputs include any normalization. Both hidden layers have width $m$.

\paragraph{Grid and forward pass.}
The quantizer $Q$ is a nonconstant, nondecreasing step function with a finite set $\mathcal T$ of jumps (thresholds). The map is odd away from ties. At each tie, fix one adjacent value. Write $\Delta Q(t)=Q(t+)-Q(t-)>0$ and $W_{\max}=\max|Q|$. Level spacings may be arbitrary. Examples at scale $s>0$ include the ternary grid $s\{-1,0,1\}$ used in the BitNet family \citep[Sec.~2]{ma2024} and the W4A4 grid $s\{-7,\ldots,7\}$. Each uniform grid leaves one bit pattern unused. The FP4 format with two exponent bits and one mantissa bit (E2M1) \citep[Table~1]{mx2023} gives $s\{0,\pm\tfrac12,\pm1,\pm\tfrac32,\pm2,\pm3,\pm4,\pm6\}$.

Initialize all entries of the continuous weights (shadows) $\bU\in\R^{m\times d}$, $\bV_{\rm sh}\in\R^{m\times m}$ and $\bA_{\rm sh}\in\R^{m\times C}$ independently as standard normals. Apply $Q$ and a scalar map $\sigma$ (identity by default) entrywise, with $\sigma$ defined on every attainable sum. Each hidden unit receives all outputs of the preceding layer. Summing products in real arithmetic gives the weight codes, hidden vectors and class scores (logits)
\begin{equation}\label{forward}
 \bV=Q(\bV_{\rm sh}),\quad \bA=Q(\bA_{\rm sh}),\quad
 \Xf_i=Q(\sigma(Q(\bU)\bx_i)),\quad
 \Hf_i=Q(\bV\Xf_i/\sqrt m),\quad \bff_i=\bA^\op\Hf_i/\sqrt m .
\end{equation}

\paragraph{Loss and time.}
The softmax map converts a score vector $\bv$ into probabilities $\sm(\bv)_c=e^{v_c}/\sum_l e^{v_l}$. Write $\bp_{i,k}=\sm(\bff_{i,k})$. For each comparison $\alpha=(i,c)$, $c\ne y_i$, the contrast $\bb_{ic}=\be_{y_i}-\be_c$ uses coordinate vectors. The margin $\mu_{ic,k}=\bb_{ic}^\op\bff_{i,k}$ is the correct score minus the competing score. Stack margins in $\bmu_k$. Since $p_{ic,k}/p_{i y_i,k}=e^{-\mu_{ic,k}}$, the loss and the two time variables are
\begin{equation}\label{loss}
 \Lip_k=\sum_i\pi_i\log\!\left(1+\sum_{c\ne y_i} e^{-\mu_{ic,k}}\right),\qquad
 S_k=\sum_{t<k}\eta_t,\qquad T_k=1+S_k .
\end{equation}
\paragraph{Full-batch backward pass.}
Write $\Delta\bv_k=\bv_{k+1}-\bv_k$. Starting at zero, the \emph{cumulative signal} $u_{ic,k}$ accumulates the probability of wrong class $c$ times $\eta_k\pi_i$. The signed signal $\pdrv{i,k}$ sums the corresponding negative score gradients weighted by step size. Stack these signals in $\pdrv{k}$. Differentiating \eqref{loss} gives
\begin{equation}\label{signal}
 \Delta u_{ic,k}=\frac{\eta_k\pi_i e^{-\mu_{ic,k}}}{1+\sum_{l\ne y_i}e^{-\mu_{il,k}}},
 \qquad \pdrv{i,k}=\sum_{c\ne y_i}u_{ic,k}\bb_{ic}.
\end{equation}
Thus $\Delta\pdrv{i}=\eta\pi_i(\be_{y_i}-\bp_i)$ with the step index suppressed. The STE assigns derivative one to $Q\circ\sigma$ and $Q$ on activations, giving the common backward matrix $\bB=\bV^\op\bA/\sqrt m$. The unmasked increments are
\begin{equation}\label{updates}
 \Delta\bA_{\rm sh}=\frac{\sum_i\Hf_i(\Delta\pdrv{i})^\op}{\sqrt m},\qquad
 \Delta\bV_{\rm sh}=\frac{\sum_i(\bA\Delta\pdrv{i})\Xf_i^\op}{m},\qquad
 \Delta\bU=\frac{\sum_i(\bB\Delta\pdrv{i})\bx_i^\op}{\sqrt m}.
\end{equation}
For each entry, multiply the increment by a common bounded function of its current shadow. This mask equals one on a fixed neighborhood of each threshold. Update all layers simultaneously. The experiments use nearest rounding with ties away from zero and the open mask $\one_{\{|w|<W_{\max}\}}$ at shadow value $w$.

\subsection{Computing the response from Gaussian moments}
At initialization, one first-layer row $\bg\sim \mathcal{N}(\bzero,\bI_d)$ gives a single code per example. To average over initializations, put $\xi_i(\bg)=Q(\sigma(Q(\bg)^\op\bx_i))$, $\Gamma_{ij}=\E[\xi_i\xi_j]$, $\bsens{i}=\E[\bg\xi_i]$ and $\nu=\E[Q(g_1)^2]$. Assume $\Gamma_{ii}>0$ for each $i$. Across examples, the inputs to one second-layer quantizer (preactivations) have limiting law $\bz\sim \mathcal{N}(\bzero,\nu\bGamma)$. Let $\varphi_s$ be the density of $\mathcal{N}(0,s^2)$. Define
\[
 \Lambda_{ij}=\E[Q(z_i)Q(z_j)],\qquad
 \rho=\sum_{t\in\mathcal T}\Delta Q(t)\varphi_1(t),\qquad
 \chi_i=\sum_{t\in\mathcal T}\Delta Q(t)\varphi_{\sqrt{\nu\Gamma_{ii}}}(t).
\]
For $Z\sim \mathcal{N}(0,s^2)$, shifting $Z$ by $h>0$ crosses $t$ with probability $h\varphi_s(t)+\mathcal{O}(h^2)$. Weighting by the jump gives the responses $\rho$ for a weight and $\chi_i$ for the limiting second preactivation. Differentiating the shifted Gaussian density gives $\nabla_{\bv}\E[\xi_i(\bg+\bv)]|_{\bv=\bzero}=\bsens{i}$, accounting for both first-layer roundings. The logit response on $i$ to a signal from $j$ is
\begin{equation}\label{kernel}
 K_{ij}=
 \underbrace{\vphantom{\chi_i\nu^2(\bsens{i})^\op\bx_j}\rho\Lambda_{ij}}_{\text{output}}
 +\underbrace{\vphantom{\chi_i\nu^2(\bsens{i})^\op\bx_j}\chi_i\nu\rho\Gamma_{ij}}_{\text{middle}}
 +\underbrace{\chi_i\nu^2(\bsens{i})^\op\bx_j}_{\text{first}} .
\end{equation}
Let $p_{\rm w}$ be the expected squared weight mask for a standard Gaussian shadow.

Middle-weight jumps affect the output only through a changed activation code. The first-layer term uses the middle matrix in both directions. Exchanging $i,j$ can change the last two terms of \eqref{kernel}.
The inner products of the initial STE gradients of one class score converge in probability to
\begin{equation}\label{gram}
 G^0_{ij}=p_{\rm w}(\Lambda_{ij}+\nu\Gamma_{ij}+\nu^2\bx_i^\op\bx_j)
\end{equation}
(Appendix~\ref{sec:gram}). The same expression defines a kernel on arbitrary input pairs. We write $\cG$ for the constant obtained by using $\bG^0$ in the loss calculation of Section~\ref{sec:law} whenever the solution is unique.

\subsection{Input cells and the two update statistics}\label{sec:signatures}
Let $\mathcal V$ be the range of $Q$ and $\sigma$ measurable. List the output of one first-layer unit for every possible weight row. Inputs with the same list, or \emph{signature}, $(Q(\sigma(\bw^\op\bx)))_{\bw\in\mathcal V^d}$ form a cell $g=g(\bx)$ among $G$ cells. For every shadow state, $\Xf_g,\Hf_g,\bff_g$ in \eqref{forward} are common to the cell, as are $\Gamma_{gh},\Lambda_{gh},\bsens{g},\chi_g$ for any representatives. We now allow $\Gamma_{gg}=0$. Then $\xi_g\equiv0$ since every code row has positive probability. Zero is a code, so symmetry and monotonicity imply $Q(0)=0$ and $\bff_g=\bzero$. Set $\chi_g=0$ here.

For $(\bX,Y)\sim\mathcal D$ with input marginal $\mathcal D_X$, write $\bp_k(\bx)=\sm(\bff_k(\bx))$ and define the population risk $\risk(\bff_k)=\E[-\log p_{k,Y}(\bX)]$. At step $t$, let $\mu_t$ be the population law or the empirical distribution on a fixed sample or fresh batch. The signed training signal is the vector measure $d\Delta\pdrv{t}(\bx)=\eta_t\sum_y(\be_y-\bp_t(\bx))\,d\mu_t(\bx,y)$. Suppressing $t$, put
\[
 \Delta\pdrv{g}=\int_{g}d\Delta\bp^{\rm sig}(\bx),\qquad
 \Delta\bM=\int \bx\,d\Delta\bp^{\rm sig}(\bx)^\op .
\]
These are the cell totals and the first input moment. Before masking, \eqref{updates} becomes
\begin{equation}\label{eq:steps}
 \Delta\bA_{\rm sh}=\frac{\sum_g\Hf_g(\Delta\pdrv{g})^\op}{\sqrt m},\quad
 \Delta\bV_{\rm sh}=\frac{\sum_g(\bA\Delta\pdrv{g})\Xf_g^\op}{m},\quad
 \Delta\bU=\frac{\bB(\Delta\bM)^\op}{\sqrt m}.
\end{equation}
These increments determine the masked path by induction, including any contribution of zero-code cells to $\Delta\bM$. Write $\pdrv{g,k},\bM_k$ for cumulative sums from zero. Define variation after within-step cancellation by
\begin{equation}\label{eq:budget}
 \mathcal V_k^{\rm sig}
 =\sum_{t<k}\left(\sum_g\|\Delta\pdrv{g,t}\|_1+
 \|\Delta\bM_t\|_1\right).
\end{equation}
Since $\|\be_y-\bp_t(\bx)\|_1\le2$, $\mathcal V_k^{\rm sig}\le2(1+\sup_\bx\|\bx\|_1)S_k$. Population updates admit $\E\|\bX\|_1$ in place of the supremum. Using Frobenius norms on moment increments gives the same bounds with Euclidean input norms.

\begin{figure}[!t]\centering\includegraphics[width=\linewidth]{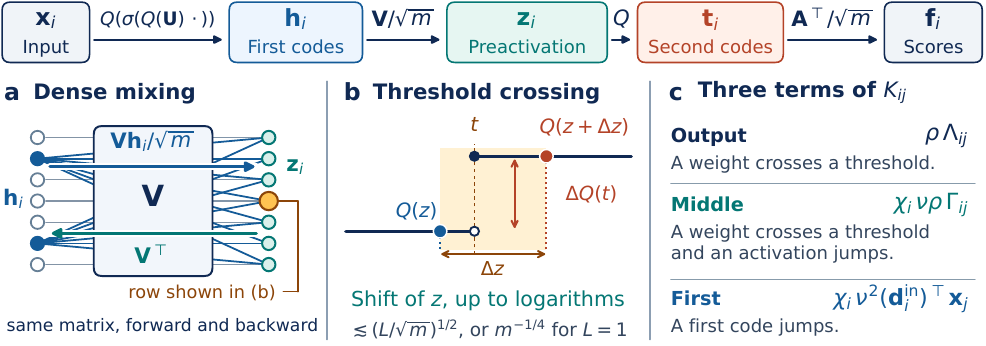}
\caption{\textbf{A first code affects every second-layer unit.} (a) The middle matrix $\bV$ sends codes forward and errors back. The selected columns and the signs of their effects are dependent. (b) In the highlighted row the input $z$ shifts by $\Delta z$ across threshold $t$, changing the code by $\Delta Q(t)$. For cumulative signal of size $L$, the predicted shift has scale up to $(L/\sqrt m)^{1/2}$ apart from logarithms, compared with $\mathcal{O}(m^{-1/2})$ for one second-layer unit's contribution to a score. (c) The three terms of \eqref{kernel} count crossings in the weight matrices.}\label{fig:mechanism}
\end{figure}
\subsection{The population operator}
Let $\bF_g$ denote row $g$ of $\bF$. Split \eqref{kernel} into a cell term and a linear response to the training input.
\begin{equation}\label{eq:kernel}
 R_{gh}=\rho\Lambda_{gh}+\chi_g\nu\rho\Gamma_{gh},\qquad
 \bF_g=\chi_g\nu^2(\bsens{g})^\op,\qquad
 K(\bx,\bx')=R_{g(\bx),g(\bx')}+\bF_{g(\bx)}\bx'.
\end{equation}
Thus $K_{ij}=K(\bx_i,\bx_j)$. For square-integrable signals $u\in L^2(\mathcal D_X)$ define $(\mathcal K u)(\bx)=\int K(\bx,\bx')u(\bx')\,d\mathcal D_X(\bx')$, acting classwise. For label-dependent functions first condition on the input. At fixed $d$, a finite second input moment ensures boundedness by Cauchy--Schwarz. The output is constant on each of $G$ cells, even for continuous inputs. Rank can grow with $d$, and $K$ can be asymmetric within a cell.
\subsection{Uniform approximation along adaptive updates}

\paragraph{Assumptions.}
Fix the grid, class count, mask bound and threshold neighborhoods. The input set is deterministic, with any $N$ up to infinity. Allow $d,\log(2G)$ to grow at most as powers of $\log m$. For $\Gamma_{gg}>0$, each possible first code $x$ is a \emph{type}. Require every positive type mass $\PP(\xi_g=x)\ge(\log(2m))^{-b}$ for a common fixed $b$. The mass bound holds at fixed $d$ since every code row has positive mass. For identity $\sigma$, counting regions cut by $|\mathcal V|^d|\mathcal T|$ hyperplanes gives $\log(2G)=\mathcal{O}(1+d^2)$ but does not ensure the mass bound.

Each update depends on the codes produced by earlier updates. To apply the approximation during training, we need one event that covers all such choices, regardless of the number of steps.
\begin{theorem}[Uniform response to signed updates]\label{thm:resp}
Fix a deterministic budget $1\le L\le m^{1/18}$. With probability at least $1-\mathcal{O}\left(m^{-10}\right)$ over the initialization, simultaneously on all adaptive paths of \eqref{eq:steps} up to every endpoint with variation at most $L$ in \eqref{eq:budget}, including its Frobenius variant,
\begin{equation}\label{eq:resp}
 \max_{g\le G}\left\| \bff_{g,k}-\bff_g^0-\sum_h R_{gh}\pdrv{h,k}
                        -(\bF_g\bM_k)^\op \right\|_\infty
 \tok m^{-1/16}L^{9/8}.
\end{equation}
The claim allows arbitrary step counts and independent specification of the two sets of increments. The right side vanishes for $L=\mathcal{O}(m^\gamma)$ with fixed $\gamma<1/18$.
\end{theorem}
Any fixed power of $m$ can replace $m^{-10}$ if the constant and the powers of $\log m$ in $\lesssim_*$ are enlarged.
Within budget, two paths from the same initialization with identical final cell totals and input moment differ in each score by at most twice the error in \eqref{eq:resp}. For batch updates the two terms integrate $K$ against the cumulative signal. Appendix~\ref{sec:path} does not assume definiteness.

On a fixed sample both terms combine into $\bK$. Define the signals by \eqref{signal} for arbitrary signal increments.
\begin{corollary}[Fixed training examples]\label[corollary]{response}
For the fixed data of Section~\ref{sec:model}, allow arbitrary nonnegative increments in $\bu$ and the associated updates in \eqref{signal} and \eqref{updates}. For any fixed $0<\gamma<1/18$ and deterministic $1\le L\le m^\gamma$, with probability at least $1-\mathcal{O}(m^{-10})$, simultaneously over all such paths and all endpoints with $\mathbf 1^\top\mathbf u\le L$, 
\begin{equation}\label{linear}
 \max_i\left\|\bff_i-\bff_i^0-\sum_j K_{ij}\pdrv{j}\right\|_\infty
 \lesssim_* m^{-1/16}L^{9/8}.
\end{equation}
\end{corollary}
One multiplication by $\bK$ per class predicts the score changes across all examples.
\Needspace{4\baselineskip}
\begin{proof}
Sum the example increments within each cell and set $\Delta\bM=\sum_i\bx_i(\Delta\pdrv{i})^\op$. Each contrast has $\ell_1$ norm two, so the Frobenius variation is at most $2(1+\max_i\|\bx_i\|)\one^\op\bu$. This fixed multiple of $L$ is eventually at most $m^{1/18}$. Substitute in \eqref{eq:resp} and expand \eqref{eq:kernel}.
\end{proof}

\paragraph{Why the approximation works.}
Follow the two blue inputs in Figure~\ref{fig:mechanism}(a) to the highlighted row. In (b) their changes move its weighted sum from $1/\sqrt7$ to $2/\sqrt7$, across $t=1/2$. The second-layer code jumps from zero to one. Panel (c) groups the effects on a score by the layer where the weight change began. With bounded signal and fixed data, up to order $\sqrt m$ first codes can change apart from logarithms. Square-root cancellation in their sum gives scale $m^{1/4}/\sqrt m=m^{-1/4}$.

The same row helps select the changes through backpropagation. Omitting that row during selection restores independence for that row. We count the discrepancies due to feedback over the entire path, then estimate crossing probabilities even at discrete point masses. Appendix~\ref{sec:path} treats the predicted changes and the feedback correction separately. Only the correction ranges over many patterns, and the correction is small. Up to logarithms the error in \eqref{eq:resp} is $L(L/\sqrt m)^{1/8}$.
\begin{table}[!htb]\small
\caption{Notation for the score and loss laws.}\label{tab:terms}
\centering
\begin{tabularx}{\linewidth}{@{}lYlY@{}}
\toprule
$m$&Hidden width&$S_k$&Sum of step sizes before step $k$\\
$Q$&Rounding map&$T_k$&Time $1+S_k$\\
$\bK$&Threshold response&$u_{ic,k}$&Cumulative signal for rival $c$ on $i$\\
$\bG^0$&Initial gradient Gram limit&$L$&Budget for cumulative signal\\
$\mu_{ic,k}$&Correct minus competing score&$\Lip_k$&Cross-entropy at step $k$\\
\bottomrule\end{tabularx}
\end{table}
\section{A failure that gradients hide}\label{sec:separate}
At fixed weights the opening datasets agree on every code. Their updates differ because only the first-layer term of \eqref{kernel} uses the training input itself. Let $\pi_{\min}=\min_i\pi_i$, fix $0<\gamma<1/18$ and use bounded nonnegative steps. In the minibatch statements below, sampling weights are bounded, nonnegative and conditionally unbiased for $\pi_i$ (\cref{thm:batch}). For minibatches, take deterministic steps for the pointwise limit. The growth bounds allow predictable steps, chosen before the current draw.

\begin{theorem}[Same loss function, opposite outcomes]\label{thm:failure}
Consider two classes, sign rounding, identity $\sigma$ and the open mask $\mathbf 1_{\{|w|<1\}}$. Let
\[
 \mathcal X=\bigl((5,0,0),(0,5,0),(-5,-5,1)\bigr),\qquad
 \mathcal X'=\bigl((5,0,-4),(0,5,-4),(-5,-5,1)\bigr).
\]
All examples have label one, and corresponding examples have the same positive weight $\pi_i$. Fix $0<\gamma<1/18$. Train both sets from a common initialization with bounded nonnegative steps, using full batches or the minibatches of Section~\ref{sec:minibatch}.
\begin{enumerate}
\item[(i)] \emph{Same loss.} For every width and every common setting of the shadow weights, the codes, scores and loss agree on the two sets.
\item[(ii)] \emph{Success on $\mathcal X$.} The kernel $\bK$ is diagonally stable. If $T_k\to\infty$ and $\log T_k=o(m^\gamma)$, then $T_k\Lip_k\to\cK\in(2.06130,2.06131)$ in probability.
\item[(iii)] \emph{Failure on $\mathcal X'$.} For every $\delta\in(0,1)$ there are constants $c_\delta,C_\delta>0$, independent of $m$, such that for all sufficiently large $m$, with probability at least $1-\delta$,
\[
 \Lip_k\ge c_\delta S_k-C_\delta\qquad\text{simultaneously for all }S_k\le m^\gamma .
\]
\item[(iv)] \emph{Frozen first layer.} If only the last two layers are trained, with common minibatch draws, the two runs coincide. Under the conditions of (ii), $T_k\Lip_k$ then converges in probability to a constant in $(2.41466,2.41467)$ on both sets.
\item[(v)] \emph{The Gram prediction.} Both limiting Gram matrices are positive definite. They predict the constant $1.798$ on $\mathcal X$ and a constant in $(0.15460,0.15461)$ on $\mathcal X'$. At equal large $T$, the predicted loss is about $11.6$ times smaller on the set where training fails.
\end{enumerate}
\end{theorem}
Since the two deployed loss functions coincide, no property of that function alone can decide whether STE training succeeds. The term $\chi_i\nu^2(\bsens{i})^\op\bx_j$ records how the raw input enters the backward pass. On $\mathcal X'$ the last two layers solve the task on their own. Training the first layer as well reverses the outcome over the stated interval.

\paragraph{Why training fails on $\mathcal X'$.}
Let $\mu_1,\mu_2,\mu_3$ be the margins of the three examples. By \eqref{linear}, a unit signal from example $j$ changes the margins by column $j$ of a matrix $\bP$, up to an error that vanishes with the width. For the two sets,
\[
 \bP(\mathcal X)\simeq\begin{pmatrix}9.24&0&-7.53\\0&9.24&-7.53\\-4.35&-4.35&9.87\end{pmatrix},\qquad
 \bP(\mathcal X')\simeq\begin{pmatrix}9.24&0&-7.53\\0&9.24&-7.53\\-6.90&-6.90&9.87\end{pmatrix}.
\]
For two classes $\bP=2\bK$, so these entries are twice the score responses in Section~\ref{sec:intro}.
Only two entries differ. The new input coordinate makes a signal from either of the first two examples lower the third margin by $6.90$ instead of $4.35$. The change is large enough to make success impossible. On $\mathcal X'$, follow the average $(5\mu_1+5\mu_2+7\mu_3)/17$. A unit signal from the first, second or third example changes the average by $-0.124$, $-0.124$ or $-0.367$. Every signal lowers the average, and training produces only nonnegative signals. As long as this linear response holds, the three margins cannot all grow and the loss cannot tend to zero. On $\mathcal X$ no average behaves in this way, because the signal $(0.680,0.680,0.701)$ raises every margin by one. The entries of this signal sum to $2.061$, the constant $\cK$ of \cref{thm:failure}(ii).

\begin{figure}[!t]
\centering\includegraphics[width=.47\linewidth]{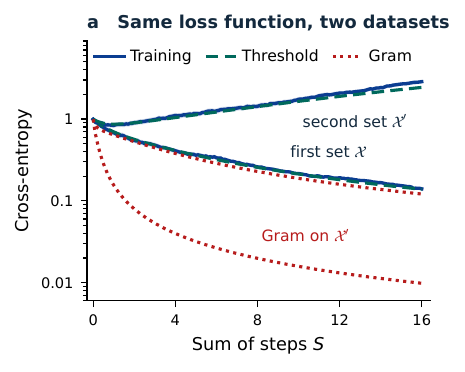}\hspace{.026\linewidth}\includegraphics[width=.47\linewidth]{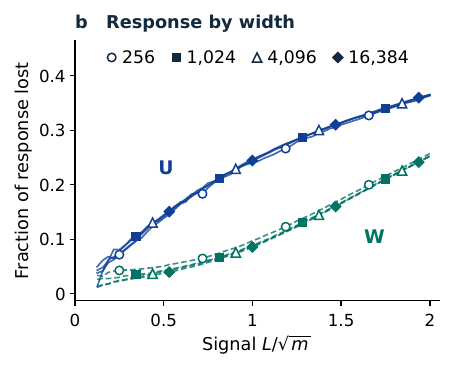}
\caption{\textbf{Two effects of threshold crossings.} (a) Full-batch loss on matched starts at width 65,536 and step size $0.1$ on a logarithmic vertical scale. The Gram model predicts faster decay on $\mathcal X'$, where the loss rises over the displayed interval. (b) Fraction of the predicted linear response lost along a prescribed signal on ternary and four-bit designs $\mathsf U,\mathsf W$ (Table~\ref{tab:designs}). Appendix~\ref{app:replication} defines the measurement.}\label{fig:sat}
\end{figure}

\paragraph{Training on the two sets.}
Figure~\ref{fig:sat}(a) pairs runs with identical starting weights. At width 65,536 the mean loss starts at $0.992$. By $S=16$ the loss falls to $0.140\pm0.006$ on $\mathcal X$ and rises to $2.86\pm0.15$ on $\mathcal X'$. The threshold predictions are $0.138$ and $2.44$, the Gram predictions $0.121$ and $0.010$. Across three widths, with full batches or one random example per step, all 272 pairs of runs end below the initial loss on $\mathcal X$ and above the initial loss on $\mathcal X'$ (Table~\ref{tab:E5}). On $\mathcal X'$ the full-batch mean at $S=8$ and width 65,536 is $1.43\pm0.10$ against a predicted $1.42$. At $S=16$ the measured loss exceeds the prediction by $17.5\%$. The reason is that the third margin is a small difference of two large effects, given by the last row of $\bP(\mathcal X')$. Between $S=8$ and $S=16$ the third example raises its own margin by a predicted $23.6$, and the first two examples lower the third margin by $26.3$, a net drop of $2.7$. A $3\%$ increase of the larger effect gives the observed drop of $3.5$.

\paragraph{A test for arbitrary data.}
The argument for $\mathcal X'$ applies to any data. We only need nonnegative weights $\bomega$ that take the place of $(5,5,7)/17$. For comparisons $(i,c),(j,l)$ define $P_{ic,jl}=K_{ij}\bb_{ic}^\op\bb_{jl}$. By \eqref{linear}, $\bmu=\bmu^0+\bP\bu+\be$ with $\|\be\|_\infty\le\eps=\tO(m^{-1/16}L^{9/8})$ for $\one^\op\bu\le L=m^\gamma$, and $\eps\le1$ for large $m$ because $\gamma<1/18$. A signal $\bu\ge0$ changes the average $\bomega^\op\bmu$ by $(\bP^\op\bomega)^\op\bu$, up to $\eps$. If $\bP^\op\bomega\le0$, the average cannot rise above its initial value by more than $\eps$. The initial margins are bounded with high probability: for every $B_0>0$,
\begin{equation}\label{eq:init-margin}
 \mathbb P\bigl(\|\bmu^0\|_\infty>B_0\bigr)\le p_{\rm init}(B_0):=2N(C-1)\exp\Bigl(-\frac{B_0^2}{4W_{\max}^4}\Bigr).
\end{equation}

\Needspace{8\baselineskip}
\begin{theorem}[An obstruction to interpolation]\label{thm:criterion}
Fix the examples of \cref{response}, $0<\gamma<1/18$, $B_0>0$ and $\bomega\ge0$ with $\one^\op\bomega=1$. Put $g=\pi_{\min}/(1+e^{B_0+1})$. The following hold for all sufficiently large $m$:
\begin{enumerate}[label=(\roman*)]
\item \emph{No decay.} Let $\bP^\op\bomega\le0$. With probability at least $1-p_{\rm init}(B_0)-\mathcal{O}(m^{-10})$, simultaneously for all nonnegative increments with $\one^\op\bu_k\le m^\gamma$,
\[
 \Lip_k\ge\pi_{\min}\log\bigl(1+e^{-B_0-1}\bigr).
\]
\item \emph{Growth with full batches.} Let $\bP^\op\bomega\le-\kappa_0\one$ with $\kappa_0>0$. On the event of (i), training with any nonnegative steps satisfies
\[
 \Lip_k\ge\pi_{\min}\bigl(\kappa_0gS_k-B_0-1\bigr)\qquad\text{simultaneously for all }S_k\le m^\gamma .
\]
\item \emph{Growth with minibatches.} Assume the condition of (ii), the sampling rule of Section~\ref{sec:minibatch} and bounded steps. For every $\afail\in(0,1)$ there is a constant $C_\afail$, which depends on $B_0$ but not on $m$ or $k$, such that with probability at least $1-p_{\rm init}(B_0)-\afail$,
\[
 \Lip_k\ge\pi_{\min}\bigl(\tfrac12\kappa_0gS_k-C_\afail\bigr)\qquad\text{simultaneously for all }S_k\le m^\gamma .
\]
\end{enumerate}
\end{theorem}
\paragraph{When the test applies.}
The condition in part (i) is exact. Weights $\bomega$ with $\bP^\op\bomega\le0$ exist if and only if no nonnegative signal raises every margin at once, that is, no $\bv\ge0$ satisfies $\bP\bv>0$. Both cannot hold together, since $0<\bomega^\op\bP\bv=(\bP^\op\bomega)^\op\bv\le0$ is impossible. If no such $\bv$ exists, a hyperplane separates the cone $\{\bP\bv:\bv\ge0\}$ from the open positive orthant. Its normal vector is nonnegative, has a nonpositive product with every column of $\bP$, and can be scaled to sum to one. Interpolation in this range therefore requires a nonnegative signal that raises every margin. The requirement is necessary, and Section~\ref{sec:law} gives a condition that is sufficient.

The Gram matrix cannot detect the obstruction. If $\bG^0$ is nonsingular, the matrix $\bP$ built from $\bG^0$ is symmetric positive definite. Then $\bomega^\op\bP\bomega>0$ for every nonzero $\bomega\ge0$, so $\bP^\op\bomega\le0$ never holds.

\paragraph{Back to $\mathcal X'$.}
The weights $\bomega=(5,5,7)/17$ satisfy the condition of \cref{thm:criterion}(ii) with $\kappa_0=0.124$. Here $N=3$, $C=2$ and $W_{\max}=1$. For every $B_0>0$ and all sufficiently large $m$, full-batch training therefore satisfies
\[
 \Lip_k\ge\pi_{\min}\bigl(0.124\,gS_k-B_0-1\bigr)\qquad\text{for all }S_k\le m^\gamma,
\]
with probability at least $1-6e^{-B_0^2/4}-\mathcal{O}(m^{-10})$. The three inputs of $\mathcal X'$ have distinct signatures, even up to sign, so the failure does not come from inputs that the first layer confuses.

\paragraph{Input scale and the first-layer step.}
Multiplying only $\Delta\bU$ by $a\ge0$ scales only the last term of \eqref{kernel}. On $\mathcal X'$ the cutoff is $a_*\simeq0.65262$ (Appendix~\ref{app:failure}). For $0\le a<a_*$ diagonal stability gives convergence, with constant about $10.30$ at $a=1/2$ and diverging as $a\uparrow a_*$. At equality \cref{thm:criterion}(i) applies. Above the cutoff part (ii) gives linear growth through $S_k\le m^\gamma$. With sign rounding, a common scale $c>0$ preserves all codes at fixed weights. By \eqref{updates}, training on $c\mathcal X'$ follows exactly the path for $\mathcal X'$ with $a=c$ given the same start, steps and draws. Thus either smaller inputs or a smaller first-layer step can restore convergence here. In a separate ternary test, scaling all inputs by 20 preserved the codes but increased the number of triples failing a principal-minor test from 1 to 870 out of 29,382. The test excludes diagonal stability without establishing loss growth (Appendix~\ref{app:replication}). The sign designs of \cref{sign} always pass the stability test.

\section{The loss law}\label{sec:law}
The same response that detects failure gives a sufficient condition for success and identifies each competitor's share of the loss.
\subsection{The margin kernel and active comparisons}
Raising one margin can raise or lower another. The contrast inner product converts the score response into the margin kernel $P_{ic,jl}=K_{ij}\bb_{ic}^\op\bb_{jl}$. Assume $\sym(\bD\bK)\succ0$ for a positive diagonal $\bD=\diag(s_i)$, normalized by its smallest entry so $s_i\ge1$. Taking $\bD=\bI$ tests $\sym(\bK)$ directly. Repeat $s_i$ for all competitors on $i$ to form $\hat{\bD}$. For any comparison vector $\bw$, set $\bv_i=\sum_{c\ne y_i}w_{ic}\bb_{ic}$ and let $\bv^{(l)}$ collect their $l$th coordinates. Expanding gives
\[
 \bw^\op\hat{\bD}\bP\bw=\sum_{l=1}^C(\bv^{(l)})^\op\bD\bK\bv^{(l)},\qquad
 \sum_i\|\bv_i\|^2=\|\bw\|^2+\sum_i\left(\sum_{c\ne y_i}w_{ic}\right)^2 .
\]
Hence $\lambda=\lambda_{\min}(\sym(\hat{\bD}\bP))\ge\lambda_{\min}(\sym(\bD\bK))>0$.

By \eqref{loss}, a comparison contributes at order $1/T_k$ only if its margin grows like $\log T_k$. A faster margin contributes nothing at order $1/T_k$. The linear complementarity problem \citep[Sec.~1.1]{cottle1992} for contributions $\bq$ and excess growth rates (slacks) $\br$ is
\begin{equation}\label{lcp}
 \bq\ge\bzero,\qquad \br=\bP\bq-\one\ge\bzero,\qquad
 \bq^\op\br=0,\qquad \cK=\one^\op\bq .
\end{equation}
Thus $q_\alpha r_\alpha=0$ componentwise. Active comparisons have $q_\alpha>0$, inactive ones $q_\alpha=0$. Strict complementarity means $q_\alpha+r_\alpha>0$ for all $\alpha$.

The solution exists and is unique, with $\cK>0$ (Appendix~\ref{sec:rate}). Substituting $\bG^0$ for $\bK$ defines the Gram prediction $\cG$ whenever the same stability test holds.
\paragraph{Why the complementarity equations arise.}
In logarithmic time the scaled wrong-class ratios compete like populations in a Lotka--Volterra system, with equilibrium $\bq$ and interaction matrix $\bP$ under the time change in \eqref{time}. The weighted entropy argument follows \citet{goh1977,takeuchi1980}. For symmetric kernels \eqref{lcp} is the dual problem for a multiclass support vector machine with unit margin. For generic binary linear data with spanning support vectors, \citet[Theorem~4]{soudry2018} already relate scaled residuals to dual weights. Here the task is to derive the interaction matrix from rounded predictions and control the error through training, including for asymmetric responses.

\subsection{The loss and competitor limits}
Two networks with the same loss can put their errors on different classes. We therefore track each rival separately. The observable $d^\obs_{ic,k}=T_k\pi_i e^{-\mu_{ic,k}}$ measures the weighted probability ratio on the scale of the proposed limit.
Fix an exponent $0<\gamma<1/18$, a deterministic nonnegative sequence $h_m=o(m^\gamma)$ and a failure probability $0<\afail<1$. Write $E_m=m^{-1/16+9\gamma/8}$. Let $\bar\eta$ be a finite upper bound on the step sizes.

\begin{theorem}[Deployed loss and competitor limits]\label{main}
Fix the data and maps in \eqref{forward}--\eqref{updates}, with $\Gamma_{ii}>0$ for every $i$. Suppose $\sym(\bD\bK)\succ0$ for a positive diagonal $\bD$ and $0\le\eta_k\le\bar\eta$. There are constants $C_\afail$ and $\beta_1$, independent of width and time, such that for all sufficiently large $m$, with probability at least $1-\afail$, simultaneously for $\log T_k\le h_m$,
\begin{equation}\label{sharploss}
 \|\bd^\obs_k-\bq\|+|T_k\Lip_k-\cK|
 \le C_\afail\left(\frac{1}{1+\log T_k}+E_m(\log m)^{\beta_1}\right).
\end{equation}
Hence $\sup_{\log T_k\le h_m} T_k\Lip_k=\mathcal{O}_{\PP}(1)$. Along sequences in the stated range with $T_k\rightarrow\infty$, both $\bd_k^\obs\xrightarrow{\PP}\bq$ and $T_k\Lip_k\xrightarrow{\PP}\cK$.
\end{theorem}
Only comparisons with $q_{ic}>0$ contribute at leading order. As $T_k\rightarrow\infty$, boundedness in probability and $\log(1+x)=x+\mathcal{O}(x^2)$ give
$T_k\pi_i\log(1+\sum_{c\ne y_i}e^{-\mu_{ic,k}})=\sum_{c\ne y_i}d^\obs_{ic,k}+\mathcal{O}_{\PP}(T_k^{-1})$.
Thus comparison $(i,c)$ contributes a share $q_{ic}/\cK$. Scaled probabilities have the same limits as scaled ratios since the correct probability tends to one. Appendix~\ref{sec:rate} derives \cref{main} from \cref{response}.

For symmetric kernels the largest attainable margin determines the speed of training. For a score array $\bff$ with class columns $\bff^{(l)}$, set $\|\bff\|_K^2=\sum_l(\bff^{(l)})^\op\bK^{-1}\bff^{(l)}$ and $\gamma_K=\max_{\|\bff\|_K\le1}\min_{ic}\bb_{ic}^\op\bff_i$.
\begin{theorem}[Margin and weighting]\label{thm:geometry}
If $\bK$ is symmetric positive definite, then
$\cK=\gamma_K^{-2}=\max_{\bz\ge0}(2\one^\op\bz-\bz^\op\bP\bz)$.
Increasing $\bK$ in positive semidefinite order or removing an example cannot increase $\cK$. For every diagonally stable kernel, $\bq$ and $\cK$ are independent of the positive weights $\pi_i$.
\end{theorem}
A small margin implies slow decay. Reweighting can still change the early loss.
\begin{proof}
Complementarity gives $\bq^\op\bP\bq=\cK$. Subtracting the objective from $\cK$ gives $(\bz-\bq)^\op\bP(\bz-\bq)+2\br^\op\bz\ge0$ with equality at $\bq$. The arrays $\bPhi_{ic}=\bK\be_i\bb_{ic}^\op$ represent the margins under the inner product induced by $\|\cdot\|_K$ and have Gram matrix $\bP$. Thus $\sum_\alpha q_\alpha\bPhi_\alpha$ has norm $\sqrt{\cK}$ and margins $\bP\bq\ge\one$. Conversely a unit vector with minimum margin $\gamma$ has inner product at least $\gamma\cK$ with that sum, hence $\gamma\cK\le\sqrt{\cK}$. Increasing $\bK$ increases $\bP$ in the same order by the contrast expansion above. Removing a point restricts the maximization to zero coefficients on its comparisons. Uniqueness in \eqref{lcp} gives weight independence.
\end{proof}

\paragraph{How quickly inactive comparisons disappear.}
Under strict complementarity the error in \eqref{sharploss} improves to $C_\afail(T_k^{-a}+m^{-1/16}(\log m)^{\beta_1})$ on any polynomial time range, for constants $a,\beta_1>0$ (\cref{strict}). Under the same strict condition, throughout the range of \cref{main},
\begin{equation}\label{slack}
 \mu_{\alpha,k}=(1+r_\alpha)\log T_k+\mathcal{O}_{\PP}(1),\qquad
 d^\obs_{\alpha,k}=\Theta_{\PP}(T_k^{-r_\alpha}).
\end{equation}
Appendix~\ref{sec:rate} sums inactive signals before solving for active ones. Without strict complementarity, $\log d^\obs_{\alpha,k}/\log T_k\xrightarrow{\PP}-r_\alpha$ still holds at diverging times in \cref{main}, even for $q_\alpha=r_\alpha=0$.

For $N>d$ the input Gram matrix is singular. The threshold kernel can still be positive definite. Fix an integer $p\ge1$.
\begin{corollary}[Sign inputs]\label[corollary]{sign}
Let $\sigma$ be the identity. Suppose every $\bx_i$ has exactly $p$ entries equal to $\pm1/\sqrt p$, all other entries zero, and $\bx_i\ne\pm\bx_j$ for $i\ne j$. If each $\xi_i$ is nonconstant, then $\bK$ is symmetric positive definite for every labeling. The conclusion holds for any common positive rescaling that preserves nonconstancy.
\end{corollary}
Thus \cref{main} applies to every labeling of these inputs, even when $N>d$. Distinct jump surfaces make $\bLambda\succ0$ even for singular $\bGamma$. The other terms of \eqref{kernel} are positive semidefinite (Appendix~\ref{app:sign}).
\subsection{Minibatches and the approach to the limit}\label{sec:minibatch}
Sampling changes the update at each step, so we must control the cumulative error on each comparison. Let $\mathcal F_k$ contain initialization and the preceding draws. In \eqref{signal} replace $\pi_i$ by $0\le\beta_{i,k}\le\bar\beta$ with $\E[\beta_{i,k}\mid\mathcal F_k]=\pi_i$. Independent batches with replacement, or fresh uniform subsets for equal weights, satisfy these conditions. The evaluation loss still uses $\pi_i$.
\begin{theorem}[Minibatches]\label{thm:batch}
Under the hypotheses of \cref{main} with the preceding sampling rule and deterministic bounded steps, \eqref{sharploss} holds with the same $\bq,\cK$ at confidence $1-\afail$ over initialization and sampling, simultaneously through $\log T_k\le h_m$.
\end{theorem}
Even single-example updates preserve the leading constant. Sampling fluctuations in the ratios have size $\mathcal{O}(\eta_k/T_k)$ per step once the loss is small, with summable squared sizes. When labels conflict the fluctuations can persist (\cref{thm:streamfloor}).

The scaled loss can approach its limit while individual ratios still differ appreciably from theirs. We quantify both errors. Write $\mathcal A=\{\alpha:q_\alpha>0\}$ and $\eps=C E_m(\log m)^{\beta_1}$ for the uniform margin error bound in \eqref{rec}.
\begin{theorem}[Approach to the constant]\label{thm:approach}
Under \cref{main}, for symmetric $\bK$ and $\ell=1+\log T$ the following holds at the same confidence throughout the stated horizon:
\[
 -C_\afail(\eps+\ell^{-2})\le T\Lip-\cK\le C_\afail(\eps+\ell/T).
\]
Under strict complementarity, set $r_*=\min_{\alpha\notin\mathcal A}r_\alpha$ (empty minimum $+\infty$) and $\rho_*=\min\Re\operatorname{spec}(\bP_{\mathcal A\mathcal A}\diag(\bq_\mathcal A))$. Then $0<\rho_*\le1$. For any diagonally stable $\bK$, every $0<a<\min(\rho_*,r_*)$ works in \cref{strict}. For symmetric $\bK$ the loss alone admits every $0<a'<\min(1,2\rho_*,r_*)$ there.
\end{theorem}
Errors on active comparisons enter the symmetric loss recurrence quadratically. For example, the orthogonal three-class design has a two-by-two block proportional to $\left(\begin{smallmatrix}2&1\\1&2\end{smallmatrix}\right)$ on each example, hence $\rho_*=1/3$. The exponents can approach $1/3$ for ratios and $2/3$ for loss. Appendix~\ref{sec:rate} gives both proofs.

\subsection{How far apart two kernels can be}\label{sec:compare}
Consider four equally weighted inputs with labels $(1,2,3,1)$ and identity $\sigma$. Order the eight comparisons by example and then by increasing rival class. The orthogonal and correlated designs use the respective row matrices
\begin{equation}\label{designs}
 \bO=\frac12\begin{pmatrix}
 1&1&1&1\\1&-1&1&-1\\1&1&-1&-1\\1&-1&-1&1
 \end{pmatrix},
 \qquad
 \bR=\frac12\begin{pmatrix}
 1&1&1&1\\1&1&1&-1\\1&1&-1&1\\1&1&-1&-1
 \end{pmatrix}.
\end{equation}
\begin{table}[H]\centering\small
\caption{Six designs for testing the two predictions. A change of input scale can move the predictions apart.}\label{tab:designs}
\begin{tabular*}{\linewidth}{@{\extracolsep{\fill}}lcccccc@{}}
\toprule Design&$\mathsf O$&$\mathsf R$&$\mathsf W$&$\mathsf B$&$\mathsf U$&$\mathsf A$\\\midrule
Inputs&$\bO$&$\bR$&$3\bO$&$3\bO$&$3\bO$&$\diag(4,2,2,4)\bR$\\
Grid&W4A4&W4A4&W4A4&Ternary&Ternary&Ternary\\
Spacing&1&1&$1/4$&$1.5$&1&1\\\bottomrule
\end{tabular*}\end{table}
We round ties away from zero and update weights only inside $(-W_{\max},W_{\max})$. On $\mathsf W,\mathsf B,\mathsf U$, $\bG^0\succeq\bK$, so $\cG\le\cK$ by \cref{thm:geometry}. To see how large the gap can become, fix the ternary grid $\{-1,0,1\}$ for the next two propositions.
\paragraph{Changing the scale.}
Multiply every row of $\bO$ by $b\ge1$. Each nonzero first-layer sum has magnitude at least $b/2$ and already rounds to an outer level. As in Figure~\ref{fig:hero}(a), scaling the step by $b$ widens the band of crossing weights by $b$ while the code jump stays fixed. The Gram calculation multiplies by $b$ again on the forward pass.

\begin{proposition}[Unbounded separation]\label[proposition]{prop:gap}
For the design $b\bO$ there are positive coefficients $\alpha,\beta,\alpha',\beta'$ independent of $b$ such that
\[
 \bK=(\alpha+\beta b)\bI,\qquad
 \bG^0=(\alpha'+\beta'b^2)\bI,\qquad
 \frac{\cK}{\cG}=\frac{\alpha'+\beta'b^2}{\alpha+\beta b}
 \longrightarrow\infty\quad\text{as }b\rightarrow\infty .
\]
\end{proposition}
The quadratic dependence on scale can therefore underestimate the leading loss by an arbitrarily large factor. We take the width and time limits at each fixed $b$ before comparing designs. Appendix~\ref{sec:scaling} gives the calculation.

\paragraph{Changing the direction of the response.}
Let $\bar{\bx}_i$ denote the transpose of row $i$ of $\bR$. Assign a multiplier $b_i\ge1$ to that row and collect the multipliers in $\bb$. On the unscaled design sign symmetry gives common density $\chi_i=\chi$ and $\bsens{i}=\tau\bar{\bx}_i$ for $\tau=\bar{\bx}_1^\op\bsens{1}$. Define
\[
 \alpha=\rho\Lambda_{11}+\chi\nu\rho\Gamma_{11},\qquad
 \beta=\chi\nu^2\tau,\qquad
 \zeta=\rho\Lambda_{12}+\chi\nu\rho\Gamma_{12}.
\]
The first two coefficients agree with those for $\bO$. Scaling preserves the first codes, so $(\bsens{i})^\op\bx_j$ acquires only the multiplier of example $j$. Unequal multipliers can destroy positivity of the symmetric part while preserving diagonal stability.

\begin{proposition}[Asymmetry and diagonal stability]\label[proposition]{prop:asym}
For $\bx_i=b_i\bar{\bx}_i$ with arbitrary $b_i\ge1$ fixed before width and time grow,
\begin{equation}\label{eq:factorR}
 \bK=(\alpha-2\zeta)\bI+\bR\bR^\op\diag(2\zeta+\beta b_i).
\end{equation}
A positive diagonal $\bD$ gives $\bD\bK\succ0$ throughout this family. For $\bb=(16,2,2,16)^\op$, $\sym\bK$ is indefinite. For $\bb=(4,2,2,4)^\op$, $K_{21}-K_{12}=\beta>0$ and outward-rounded interval arithmetic in Appendix~\ref{sec:asymcert} certifies
\[
 \lambda_{\min}(\sym\bK)\in(0.18414,0.18415),\qquad
 |\cK-6.46268|<10^{-5},\qquad |\cG-3.61132|<10^{-5}.
\]
\end{proposition}
For the second design, $K_{12}\simeq0.44467$ and $K_{21}\simeq0.68360$. Diagonal scaling certifies \cref{main} even for the first design, where $\sym\bK$ has a negative eigenvalue. The scaling enters only the proof (Appendices~\ref{sec:asymcert} and~\ref{sec:scaling}).

\subsection{How long the law lasts}
Put $U_k=\one^\op\bu_k$. For $U_k\le L$, the response error divided by $L$ has scale $(L/\sqrt m)^{1/8}$ up to logarithms. The relative error stays small almost up to $\sqrt m$, and an average over $\log T$ needs only a small relative error. For minibatches use the sampling rule above \cref{thm:batch}, with $\mathcal F_k$-measurable steps $0\le\eta_k\le\bar\eta$ and evaluation weights $\pi_i$.
\begin{theorem}[Duration of the loss law]\label{thm:long}
Fix the grid, data, $C,d$ and positive $\Gamma_{ii}$ as in \cref{response}. There exist $\beta_2>\beta_1>0$ with the following properties. Set $L_m=\sqrt m/(\log m)^{\beta_1}$ and $H_m=\sqrt m/(\log m)^{\beta_2}$. In (iv) and (v) choose $B_0$ with $p_{\rm init}(B_0)\le\afail/2$ and take $g$ from \cref{thm:criterion}.
\begin{enumerate}[label=(\roman*)]
\item With high probability, \eqref{eq:resp} for signed paths of variation at most $L$ and \eqref{linear} for nonnegative increments with $U_k\le L$ hold simultaneously for every $1\le L\le L_m$.
\item Under diagonal stability with bounded nonnegative full-batch steps or the stated minibatch rule, for any $\tau_0,\afail>0$ there exists $\ell_0$ such that for large $m$, with probability at least $1-\afail$ over initialization and sampling, simultaneously at $\ell_0\le\ell=\log T_k\le H_m$,
\[
 \max\left\{\Big\|\frac{\bu_k}{\ell}-\bq\Big\|,\ \Big|\frac{\sum_{t<k}\eta_t\Lip_t}{\ell}-\cK\Big|,\
 \Big|\frac{\log\Lip_k}{\ell}+1\Big|,\ \Big\|\frac{\bmu_k}{\ell}-\one-\br\Big\|_\infty\right\}\le\tau_0.
\]
\item At every width, under every update and sampling rule, $\Lip_k\ge\log(1+(C-1)e^{-2W_{\max}^2\sqrt m})$. If $\log T_k\ge(2+\kappa_1)W_{\max}^2\sqrt m$ for fixed $\kappa_1>0$, then both $T_k\Lip_k$ and $\sum_{t<k}\eta_t\Lip_t/\log T_k$ diverge as $m\to\infty$.
\item For full batches under the strict certificate of \cref{thm:criterion}(ii), for large $m$ with probability at least $1-\afail$, simultaneously for $S_k\le L_m$,
$\Lip_k\ge\pi_{\min}(\kappa_0 g S_k/2-B_0-1)$.
\item Under the same strict certificate, for minibatches the following bound holds with probability at least $1-\afail$ for large $m$, simultaneously for $S_k\le L_m/(N\bar\beta)$:
$\Lip_k\ge\pi_{\min}(\kappa_0 g S_k/4-C_\afail)$.
\end{enumerate}
\end{theorem}
For example, $\log T$ may grow like $m^{1/3}$ or any fixed positive power of $m$ below one half. Fixed data give polynomially many predicted code patterns. After division by log time, both the response error and sampling fluctuations vanish. Only comparisons whose normalized margins equal one can continue to collect signal. A weighted sum of the excess margins forces the limiting signal to equal $\bq$ per unit log time (Appendices~\ref{app:longresp} and~\ref{app:longlaw}).

We can discard any fixed initial fraction of the interval in log time.
\begin{corollary}[Local averages]\label[corollary]{cor:localavg}
Under \cref{thm:long}(ii), suppose $\sum_t\eta_t=\infty$ almost surely and fix $\kappa_2>0$. For all $\tau_0,\afail>0$ there exists $\ell_0$ such that for large $m$, with probability at least $1-\afail$, simultaneously for $\ell_0\le\ell\le H_m/(1+\kappa_2)$,
\[
 \left|\frac{1}{\kappa_2\ell}\sum_{t:\,\ell\le\log T_t<(1+\kappa_2)\ell}\eta_t\Lip_t-\cK\right|\le\tau_0.
\]
\end{corollary}
\begin{proof}
At either endpoint $a$, let $k$ be the last index with $\log T_k<a$. Then $a-\log T_k\le\log(1+\bar\eta)$. Apply part (ii) at $k$ with tolerance $\tau_0'<1/2$. Since $\Lip_k\le1$ for large $\ell$, the sum through $k$ differs from $\cK a$ by at most $\tau_0'a+\mathcal{O}(1)$. Subtraction gives an error at most $\tau_0'(2+\kappa_2)/\kappa_2+\mathcal{O}(1/\ell)$. Choose $\tau_0'$ small, then $\ell_0$ large.
\end{proof}

What happens when $\log T=x\sqrt m$ for fixed $x$? Consider one binary comparison and write $v=u/\sqrt m$ for the normalized cumulative signal. The mask freezes every readout weight outside $(-1,1)$. As $v$ grows from zero to one, movable readout weights that oppose the correct class cross zero, unless their hidden unit flips first. Either change raises the margin. By $v=1$ only a few hidden units can still flip, so the slope of the limiting normalized margin $\mu/\sqrt m$ drops from $0.704$ to $0.036$. Fluctuations of order one in the margin decide which side of the corner a run reaches at the critical time.

\begin{theorem}[A random limit at the critical scale]\label{thm:kink}
Use one input $0\in\R$, label one, two classes, identity $\sigma$, $Q(w)=1$ for $w\ge0$ and $-1$ otherwise, and mask $\one_{\{|w|<1\}}$. Then $\Gamma=1$ and $K=\rho+\rho^2>0$. With $\Phi$ the standard normal distribution function, put
\[
 \psi(v)=1-\Phi(\min(v,1)),\quad f(s)=\tfrac4\pi e^{-4s^2/\pi},\quad
 G(v)=2-4\psi(v)\left(1-\int_0^v f(s)\psi(s)\,ds\right).
\]
Let $x_*=G(1)$ and $x_\infty=G(\infty)$. At odd widths use any full-batch steps in $[0,\bar\eta]$ with divergent sum, possibly adaptive. In (i)--(iii) evaluate $T\Lip$ at the first $n_m$ with $\log T_{n_m}\ge x\sqrt m$ for fixed $x>0$.
\begin{enumerate}[label=(\roman*)]
\item[(0)] At any times with $\log T\to\infty$ and $(\log T)/\sqrt m\to0$ in probability, $T\Lip\xrightarrow{\PP}\cK$.
\item For $0<x<x_\infty$, $x\ne x_*$, the limit in probability is $1/G'(G^{-1}(x))$.
\item At $x=x_*$ put $l=G'(1-)\simeq0.7039$, $r=G'(1+)\simeq0.03589$ and let $Z\sim \mathcal{N}(0,\varsigma^2)$, where
$\varsigma^2=2x_*-x_*^2+8\psi(1)^2(1-\int_0^1 f(s)\,ds)\simeq0.7064$. With $\Rightarrow$ denoting convergence in distribution,
\[
 T\Lip\Rightarrow
 \begin{cases}
  1/l,& Z\ge\log l,\\
  e^{-Z}/[1+r(e^{-Z}-1/l)],& Z<\log l.
 \end{cases}
\]
The atom at $1/l\simeq1.4206$ has mass $\Phi(-\log l/\varsigma)\simeq0.662$. The continuous part spans the interval from $1/l$ to $1/r\simeq27.87$.
\item For $x\ge x_\infty$ the scaled loss tends to infinity in probability.
\end{enumerate}
\end{theorem}
The same conclusions hold for every single input $\bx\in\R^d$ with a frozen first layer (Appendix~\ref{app:kink}). Here $G'(0)=1/\cK$, $x_*\simeq1.562$ and $x_\infty\simeq1.573$. The random limit occurs at margins near $1.56\sqrt m$, below the largest possible margin $2\sqrt m$. Table~\ref{tab:E6} tests the pointwise prediction before the corner.

\section{Conflicting labels}\label{sec:equilibria}
Give the inputs $x=1$ and $x=2$ equal weight and opposite labels. On the unit ternary grid every rounded network assigns both inputs the same probability, so the best common prediction is $1/2$. Under the steps below, training favors the larger input. For equal errors the larger input moves the first layer twice as far per step, and the limiting probability of its label is about $0.568$ (Appendix~\ref{app:bias}). We compute such limits, the loss that remains and the extra loss caused by sampling. Even at a single input with balanced binary labels, $U_k=S_k/2$ while the signed update vanishes at equal probabilities.
\paragraph{Assumptions.}
Apply Theorem~\ref{thm:resp} with fixed $d,C$ and a fixed set of $G$ occupied cells of masses $\pi_g>0$. Take any population or empirical law with finite second input moment and fixed cell statistics, regardless of sample size. Train both width-$m$ hidden layers and the readout ($m^2+m(d+C)$ parameters) using deterministic full-batch updates.
For cell $g$, define the mean input, conditional class frequencies and mean kernel by $\bar{\bx}_g=\E[\bX\mid g]$, $\ba_g=\E[\be_Y\mid g]$, and
$\bar{K}_{gh}=R_{gh}+\bF_g\bar{\bx}_h$. Use $\mathcal L=\risk(\bff)$ for the loss under this law.
The conditional entropy $\mathcal L_*=-\sum_{g,c}\pi_g a_{gc}\log a_{gc}$, with $0\log0=0$, is the infimum over predictors constant within cells. Their excess cross-entropy $\mathcal L-\mathcal L_*$ is the mass-weighted average of the Kullback--Leibler (KL) divergences
$\KL(\ba_g\Vert \bp_g)=\sum_{c:a_{gc}>0}a_{gc}\log(a_{gc}/p_{gc})\ge0$ by $\log t\le t-1$. Knowing the exact input can lower this minimum to the Bayes entropy, the expected entropy of the class distribution given $\bX$.
Let $\bPi=\diag(\pi_g)$ and weight each source cell by its mass, giving $\Kpi=\bar{\bK}\bPi$. Assume a positive diagonal
$\bD_s$ satisfies $\sym(\bD_s\bar{\bK})\succ0$. Set $\bW=\bPi \bD_s$ and
$\lambda=\lambda_{\min}(\sym(\bW \Kpi))>0$, since
$\sym(\bW \Kpi)=\bPi\sym(\bD_s\bar{\bK})\bPi$. Cell matrices act separately
on each class. We use the Frobenius norm for arrays and the induced
operator norm for linear maps. In this section and Appendix~\ref{app:vi}, a single index $i$ denotes a pair $(g,c)$,
with $W_i=W_{gg}$.

Write $\bp=\sm(\bff)$ for rowwise class probabilities and $\bz$ for the initial
logits plus the cumulative threshold response. Let $\bJ$ average the covariance between inputs and class indicators within each cell. The resulting score drift is $\bj=\bF \bJ$, where
$\bF_g=\chi_g\nu^2 \bsens{g}^\op$ and
$\bJ=\E[(\bX-\bar{\bx}_g)\be_Y^\op]$ with $g$ the cell containing $\bX$.
Suppress the step index and denote the next iterate by a subscript $+$.
The signal in cell $g$ equals $\eta\pi_g(\ba_g-\bp_g)$, and
$\Delta \bM=\eta[\sum_g\pi_g\bar{\bx}_g(\ba_g-\bp_g)^\op+\bJ]$ in input-by-class
orientation. The predicted update is therefore
\begin{equation}\label{eq:latent-vi}
 \bff=\bz+\be,\qquad \bz_+=\bz-\eta[\Kpi(\bp-\ba)-\bj].
\end{equation}
Within the budget of \eqref{eq:budget}, the score error satisfies $\|\be\|_\infty\le\eps$.
Even when $\bp=\ba$, the predicted scores can drift by $\eta\bj$.

\paragraph{Finding the equilibrium.}
At equilibrium, each class retaining positive probability must have a maximal score increment in its cell. Otherwise its probability relative to the fastest growing class would vanish. Let $\mathcal P$ be the product of $G$ probability simplices, one nonnegative row summing to one per cell. We call an array interior if all its entries are positive. Seek
$\btheta\in\mathcal P$ satisfying
\begin{equation}\label{eq:equilVI}
 \langle \bW \bw,\bv-\btheta\rangle\ge0\quad(\bv\in\mathcal P),\qquad
 \bw=\Kpi(\btheta-\ba)-\bj,\qquad \omega_{gc}=w_{gc}-\min_j w_{gj}.
\end{equation}
The slack $\omega_{gc}$ measures the shortfall from the largest increment per unit step in cell $g$. The inequality in \eqref{eq:equilVI} is equivalent to $\theta_i \omega_i=0$ for each $i$, since minimizing a linear
function on a simplex places mass only on minimizing coordinates.
The solution exists and is unique. Indeed, project
$\bv-\tau \bW[\Kpi(\bv-\ba)-\bj]$ onto $\mathcal P$ in Euclidean distance.
A projection $\bu$ of $\bx$ minimizes a strictly convex quadratic on a
compact convex set. The directional derivative test gives
$\langle \bx-\bu,\bv-\bu\rangle\le0$ for every feasible $\bv$, which also suffices
by expanding the square. Adding the tests at $\bx,\bx'$ shows the projection
cannot increase distances. Before projection the ratio of squared distances is at
most $1-2\tau\lambda+\tau^2\|\bW \Kpi\|_{\rm op}^2<1$ for sufficiently small
$\tau>0$. Successive differences decay geometrically, giving a Cauchy
sequence. Its limit is the unique fixed point and the projection test
is exactly \eqref{eq:equilVI}. In particular, if $\ba+\Kpi^{-1}\bj$ belongs
to $\mathcal P$, the candidate equals $\btheta$. The inverse exists by strict positivity
of $\sym(\bW \Kpi)$.

\paragraph{Step sizes.}
Write $I=\{i:\theta_i>0\}$ for active classes and $Z=I^c$ for the rest. Let ${\bA'}$ have orthonormal columns
spanning the arrays supported on $I$ with zero row sums, choosing a
separate basis within each row. Define
\[
 {\bJ_{\rm sm}}=\diag_g\big(\diag(\btheta_g)-\btheta_g \btheta_g^\op\big),\qquad
 {{\bJ_{\rm sm}}}_I={\bA'}^\op {\bJ_{\rm sm}} {\bA'},\quad \bW_I={\bA'}^\op \bW {\bA'},\quad \bH=\bW_I {{\bJ_{\rm sm}}}_I .
\]
Here $\diag_g$ forms a block diagonal matrix. Each block is the covariance of a class indicator vector with probabilities $\btheta_g$. Since a centered active vector of zero variance must vanish, ${{\bJ_{\rm sm}}}_I\succ0$ on this space.
Since the weight is constant within each cell, $\bW_I$ commutes with ${{\bJ_{\rm sm}}}_I$. For ${\bA'}$ nonempty, the following matrix controls local contraction of active score differences. Put
${\bC_{\rm act}}=\bH^{1/2}{\bA'}^\op \Kpi {\bA'} {{\bJ_{\rm sm}}}_I \bH^{-1/2}$ and
$\mu=\lambda_{\min}(\sym {\bC_{\rm act}})>0$. Indeed,
\[
 \by^\op \bH {\bA'}^\op \Kpi {\bA'} {{\bJ_{\rm sm}}}_I \by
 =({\bA'} {{\bJ_{\rm sm}}}_I \by)^\op \bW \Kpi ({\bA'} {{\bJ_{\rm sm}}}_I \by)\ge\lambda\|{{\bJ_{\rm sm}}}_I \by\|^2 .
\]
With $a_0=\|\Kpi\|_{\rm op}$ and $w_0=\|\bW\|_{\rm op}$, use
\begin{equation}\label{eq:vistep}
 0\le\eta_k\le\min\left\{
 \frac1{2\sqrt G\,a_0+\|\bomega\|_\infty},\
 \frac{\lambda}{8\exp(2)w_0a_0^2},\
 \frac1{2\exp(2)\|\bomega\|_\infty},\
 \frac{\mu}{\|{\bC_{\rm act}}\|_{\rm op}^2}\right\}.
\end{equation}
Omit terms with a zero denominator and the last term for empty ${\bA'}$.
All step bounds use pre-training quantities. The question is whether the first-layer drift merely delays convergence or changes the limiting class probabilities.

\begin{theorem}[Probabilities and equilibrium bias]\label{thm:vi-prob}
Under these assumptions and \eqref{eq:vistep}, fix a failure probability
$0<\afail<1$. For all sufficiently large widths, with probability at least
$1-\afail$, the following estimates hold simultaneously on the indicated
time ranges, with $T=1+S$ and $S$ the cumulative step size. In particular,
\[
 \|\bp-\btheta\|\le C_\afail(\eps+1/T).
\]
For any fixed $0<\gamma<1/18$ one can take $S\le m^\gamma$ and
$\eps=\tO(m^{-1/16+9\gamma/8})$. When $\bJ=\bzero$ one can instead take
$S\le m^\alpha$ for any fixed $0<\alpha<1/16$ and
$\eps=\tO(m^{-1/16})$.
If $\theta_i+\omega_i>0$ everywhere, one can replace $1/T$ by
$\exp(-c_\afail S)$ for $c_\afail>0$. In particular, for interior $\btheta$,
writing $\mathcal L_*=-\sum_{g,c}\pi_g a_{gc}\log a_{gc}$ with
$0\log0=0$, we have
\[
 \mathcal L-\mathcal L_*=
 \sum_g\pi_g\KL(\ba_g\Vert \btheta_g)+\mathcal{O}_\afail(\eps+\exp(-c_\afail S)).
\]
For interior $\btheta=\ba$ the error improves to
$\mathcal{O}_\afail(\eps^2+\exp(-2c_\afail S))$.
\end{theorem}

At an interior equilibrium, nonzero drift $\bj$ leaves a strictly positive limiting excess loss. When $\btheta=\ba$ is interior, the excess loss is quadratic in the probability error. Appendix~\ref{app:vi} controls active probabilities and the mass assigned to $Z$ separately.

\subsection{The loss constant when a class probability vanishes}

Here a missing class means $\theta_{gc}=0$. A missing class can still occur in the data ($a_{gc}>0$). Its contribution to the loss depends on how fast its predicted probability vanishes.

\paragraph{Assumptions.}
Keep the assumptions and step sizes of Theorem~\ref{thm:vi-prob}.
Assume $Z\ne\varnothing$. Put $Z_0=\{i\in Z:\omega_i=0\}$,
$Z_+=Z\setminus Z_0$. For $i=(g,c)\in Z$, let column $i$ of ${\bZ_{\rm cmp}}$ equal
the coordinate vector of $i$ minus the average of the coordinate vectors
of active classes in row $g$. Put
\[
 \bK_{\rm red}={\bZ_{\rm cmp}}^\op \Kpi {\bZ_{\rm cmp}}-{\bZ_{\rm cmp}}^\op \Kpi {\bA'}({\bA'}^\op \Kpi {\bA'})^{-1}{\bA'}^\op \Kpi {\bZ_{\rm cmp}} ,
 \qquad \bK_{00}=(\bK_{\rm red})_{Z_0,Z_0}.
\]
The second term removes the response of active score differences. Take products through an empty ${\bA'}$ to be zero.
For general $\bJ$ restrict the first time range to $0<\gamma<1/34$.
For $\bJ=\bzero$ retain the full range $0<\alpha<1/16$.
Then $\eps T=o(1)$, so we can distinguish a missing class that still contributes at order $1/T$ from one whose probability decays faster.

\begin{theorem}[Missing classes and excess loss]\label{thm:schur}
There is a unique nonnegative vector $\bzeta$ on $Z_0$ with
$\bK_{00}\bzeta\ge\one$ and $\bzeta^\op(\bK_{00}\bzeta-\one)=0$.
Use the empty vector if $Z_0$ is empty.
As $m,T\rightarrow\infty$ in the stated ranges,
\begin{equation}\label{eq:schur-law}
 T \bp_{Z_0}\xrightarrow{\PP}\bzeta,\qquad
 -\log \bp_Z=\bomega_Z S+(\bK_{\rm red})_{Z,Z_0}\bzeta\log T+o_{\PP}(\log T).
\end{equation}
In particular, when $\bj=\bzero$,
\[
 T(\mathcal L-\mathcal L_*)\xrightarrow{\PP}
 \sum_{i=(g,c)\in Z}\pi_g \zeta_i>0.
\]
In general the linear and logarithmic coefficients of true loss are
the sums of the respective coefficients in \eqref{eq:schur-law} weighted
by $\pi_g a_{gc}$ over $Z$. Thus a positive true mass on a comparison
with $\omega_i>0$ forces linear divergence.
\end{theorem}

Positive slack gives exponential decay in $S$. Among vanishing probabilities, only those with zero slack and $\zeta_i>0$ have order $1/T$. With $\bj=\bzero$, their weighted sum fixes the excess-loss constant (Appendix~\ref{app:class}).

\subsection{The same loss constant in the two regimes}

For one labeled input per cell, every absent class is a competitor. Eliminating the active class recovers \cref{main} with the same weights.

\begin{corollary}[Agreement of the loss constants]\label[corollary]{cor:match}
Suppose each cell consists of one input of mass $\pi_i$ with deterministic label $y_i$, and assume diagonal stability. Let $\hat{\bPi}$ repeat $\pi_i$ on all comparisons of example $i$. In the notation of \cref{main,thm:schur},
\[
 \bK_{00}=\bP\hat{\bPi},\qquad
 \bq=\hat{\bPi}\bzeta,\qquad
 \br=\bK_{00}\bzeta-\one,\qquad
 \cK=\sum_{i,c\ne y_i}\pi_i \zeta_{ic}.
\]
\end{corollary}
Thus weighting each missing-class coefficient by its input mass recovers the full competitor vector.
\begin{proof}
The centered input moment $\bJ$ is zero, so $\btheta=\ba$ and $\bomega=\bzero$. Each cell has one positive class. Thus ${\bA'}$ has no columns, $Z_0=Z$ is the set of all competitors and the column of ${\bZ_{\rm cmp}}$ for $(i,c)$ equals $-\bb_{ic}$ on row $i$ and zero elsewhere. The $(ic,jl)$ entry of ${\bZ_{\rm cmp}}^\op\Kpi{\bZ_{\rm cmp}}$ is $\pi_j K_{ij}\bb_{ic}^\op\bb_{jl}$. Substitution in \eqref{lcp} and uniqueness give all four identities. On the common time and step range, $T\pi_i p_{ic}/p_{i y_i}\rightarrow\pi_i \zeta_{ic}$ in probability since $p_{i y_i}\rightarrow1$ in probability.
\end{proof}
The direct analysis of \cref{main} allows any fixed upper bound on the step size. With several positive classes, curvature can persist at equilibrium. \Cref{prop:critical} gives an explicit critical step.

\subsection{Ternary inputs at positive limiting loss}\label{sec:examples}
Conflicting labels can keep the loss positive. To compare the two predictions in this setting, we measure the excess over the best loss attainable by a predictor constant within each cell.

\paragraph{Assumptions.}
Fix $C$ and use independent Gaussian initialization, identity activation, unit ternary rounding with ties away from zero and the open weight mask $\one_{\{|w|<1\}}$. Unless specified, full batches follow the steps and time ranges of \cref{thm:vi-prob,thm:schur}. The results apply to populations and to weighted samples of arbitrary size obtained by splitting point masses across repeated examples. For inputs in $\R^d$ of the form
\[
 \bx=b \be_j+\bv,\qquad b\ge1,\qquad v_1=\cdots=v_p=0,\qquad
 \|\bv\|_1<1/2,\qquad j\le p,
\]
with fixed $p$, we allow even $d\asymp m$ and a continuous distribution of $\bv$. For every possible ternary row $\bw$, $Q(\bw^\op \bx)=w_j$ because $|\bw^\op \bv|<1/2$. Thus the first $p$ columns and the two upper matrices evolve exactly as in dimension $p$, sample by sample. The remaining columns may move but cannot change the hidden codes. Labels may still depend on these coordinates.

\subsection{A sharp positive-loss separation}
Use $p=1$, fixed $b$ and class probabilities $\ba$ with $l$ positive entries, $2\le l<C$. There are $z=C-l$ absent classes. Take $\bv=0$ for the Gram comparison. If $G_1$ is standard normal, put $\nu=\E Q(G_1)^2$, $\chi=2\varphi_\nu(1/2)$, $\Lambda_0=\E Q(\nu G_1)^2$. The sensitivity is $\bsens{x}=\rho \be_1$. The scalar threshold and Gram coefficients are
\[
 k_b=\alpha_0+\beta_0 b,\quad
 g_b=p_{\rm w}(\Lambda_0+\nu^2+\nu^2 b^2),\qquad
 \alpha_0=\rho\Lambda_0+\chi\nu^2\rho,\quad \beta_0=\chi\nu^2\rho .
\]
All coefficients and the cell entropy $\mathcal L_*$ are positive. The scale dependence determines the ratio of the two predictions.

\begin{corollary}[An unbounded ratio at positive limiting loss]
\label[corollary]{cor:unbounded}For $T\rightarrow\infty$, $T-1\le m^\alpha$, $0<\alpha<1/16$, the true excess satisfies
\[
 T(\mathcal L-\mathcal L_*)\xrightarrow{\PP}
 \frac{zl}{C k_b}.
\]
The ratio of this constant to the one obtained by substituting $\bG^0$ is $g_b/k_b\rightarrow\infty$ as $b\rightarrow\infty$, taking the training limit at each fixed $b$.
\end{corollary}
For three classes with frequencies $(1/2,1/2,0)$, the loss approaches $\log 2$ with leading excess $2/(3k_b T)$. At $b=10$ the Gram prediction understates that excess by a factor of about $8.7$.
\begin{proof}
In the reduced input model the centered input moment $\bJ$ is zero. The cell operator is $k_b$ times the identity on classes. The missing-class columns of ${\bZ_{\rm cmp}}$ in \cref{thm:schur} are orthogonal to the active contrasts. Their Gram matrix is $\bI_z+\one\one^\op/l$. Thus $\bK_{\rm red}=k_b(\bI_z+\one\one^\op/l)$. The complementarity solution is $l\one/(Ck_b)$ by multiplication. Apply Theorem~\ref{thm:schur}. The two formulas for the scalar coefficients give the ratio. Evaluating the Gaussian integrals gives $g_b/k_b$ of approximately $1.015$, $8.729$ and $101.922$ for $b=1,10,100$, respectively.
\end{proof}

Within a single cell, the larger input can receive enough weight to shift a balanced class frequency from $1/2$ to a predicted probability near $0.568$ (Appendix~\ref{app:bias}).
With two cells the same mechanism can even drive loss up linearly despite positive probabilities for both labels and a positive definite cell kernel (\cref{prop:diverge}).
\subsection{The leading cost of minibatch sampling}\label{sec:streamfloor}

A minibatch is a small random sample used for one update. Even at the best prediction for two equally likely labels, a fresh batch may contain more examples of one class. This imbalance moves the scores, and the next batch may move them back. The average update can vanish while these fluctuations still raise average loss.

For a fixed distribution, two quantities determine the leading cost. The first is the covariance of the update from one observation. The second is how quickly training damps a perturbation of the scores. We measure the cost by averaging the population loss of the individual networks visited during training.

\paragraph{Assumptions.}
Use the fixed grid, Gaussian initialization and dense updates of Theorem~\ref{thm:resp} with fixed $d,C$. The number of shadows is $P_{\rm par}=m^2+m(d+C)$. The law of $(\bX,Y)$ has bounded inputs and $G$ occupied cells with positive masses $\pi_g$ and positive first-code second moments. The law may be continuous or empirical with any sample size $N$. Keep the law fixed, or for varying empirical laws use the uniformity conditions in Appendix~\ref{app:stream} with each law's own coefficients.

As in Section~\ref{sec:equilibria}, let $\bPi=\diag(\pi_g)$, $\Kpi=\bar{\bK}\bPi$, and $\bW=\bPi \bD_s$, where $\bD_s$ is positive diagonal and $\sym(\bD_s\bar{\bK})$ is positive definite. With $\ba_g=\E[\be_Y\mid g]$, $\bJ=\E[(\bX-\bar{\bx}_{g(\bX)})\be_Y^\op]$, $\bF_g=\chi_g\nu^2 \bsens{g}^\op$ and $\bj=\bF \bJ$, assume $\btheta=\ba+\Kpi^{-1}\bj$ has strictly positive entries. Its rows sum to one because $\bJ\one=\bzero$. Draw a fresh batch of $B_{\rm mb}\ge1$ independent pairs at each of $n$ steps, with replacement for empirical laws. Use a constant step $\eta>0$ within each run. Let
\[
 S=n\eta,\qquad \delta_b=\eta/B_{\rm mb},\qquad
 L=m^\gamma,\qquad 0<\gamma<1/18 .
\]
Assume $cS\le L$ for $c=2(1+\sup_{\bx}\|\bx\|_2)$ using the Frobenius budget, $\eta\rightarrow0$ and $S^{-1}+\eps^2=o(\delta_b)$, where $\eps=\tO(m^{-1/16}L^{9/8})$ bounds the score error. For instance, take $B_{\rm mb}=1$, $\gamma=1/50$, $\eta=m^{-1/100}$ and $n=\lfloor m^{3/100}/(2c)\rfloor$.

\paragraph{Computing the coefficient.}
Stack arrays by rows and apply cell matrices separately to each class. Subtracting each row mean leaves probabilities unchanged. Restrict score operators to these centered arrays. Write $\bz_*$ for the centered logarithm of $\btheta$ and define
\[
 {\bJ_{\rm sm}}=\diag_{g}\big(\diag(\btheta_g)-\btheta_g\btheta_g^\op\big),\qquad \bH=\Kpi {\bJ_{\rm sm}}.
\]
Each $\btheta_g$ is a column vector. Here ${\bJ_{\rm sm}}$ is the derivative of softmax at $\bz_*$, and $\bH$ determines how small score errors decay. For one observation, the predicted score increment in cell $i$ per unit step at probabilities $\bp$ is
\[
 \bupsilon_i(\bp;\bX,Y)=K(i,\bX)(\be_Y-\bp_{g(\bX)}),\qquad
 K(i,\bX)=\bar{K}_{i,g(\bX)}+\bF_i(\bX-\bar{\bx}_{g(\bX)}).
\]
Thus $\E \bupsilon(\bp;\bX,Y)=\Kpi(\ba-\bp)+\bj=-\Kpi(\bp-\btheta)$ for deterministic $\bp$. Write $\bOmega(\bp)$ for its covariance. The matrix of second derivatives of risk with respect to probabilities (the Hessian) is $\bR_a$ at $\btheta$, where
\[
 \bR_a=\diag_{g,c}\left(\frac{\pi_g a_{gc}}{\theta_{gc}^2}\right),\qquad
 \mathcal R(\bp)=-\sum_{g,c}\pi_g a_{gc}\log p_{gc}.
\]
\Needspace{14\baselineskip}
The trace $\tr$ sums diagonal entries. For traces, extend centered operators by zero on the orthogonal complement and use $\bR_a$ on the full space. To compute the loss due to sampling, we balance the noise each batch adds against the damping of score fluctuations.

\begin{theorem}[Time-averaged loss under streaming updates]\label{thm:streamfloor}
There is a unique solution $\bSigma$ on the centered subspace to
\[
 \bH\bSigma+\bSigma \bH^\op=\bOmega(\btheta).
\]
For the deployed probabilities $\bp_t=\sm(\bff_t)$ the time average satisfies
\begin{equation}\label{eq:streamfloor}
 \frac1n\sum_{t=0}^{n-1}\mathcal R(\bp_t)
 =\mathcal R(\btheta)+\frac{\eta}{2B_{\rm mb}}
       \operatorname{tr}(\bR_a {\bJ_{\rm sm}}\bSigma {\bJ_{\rm sm}})+o_{\PP}(\delta_b).
\end{equation}
The remainder is also $o(\delta_b)$ in conditional mean absolute value over batches on initialization events of arbitrarily high fixed probability. If $\btheta=\ba$, the trace simplifies to $\operatorname{tr}(\bPi {\bJ_{\rm sm}}\bSigma)$.
\end{theorem}

Doubling the batch size halves the leading sampling cost at the same step size. The equilibrium bias $\sum_g\pi_g\KL(\ba_g\Vert \btheta_g)$ is independent of batch size. Appendix~\ref{app:stream} derives the nonnegative correction from the covariance of one update, allowing labels to depend on inputs within a cell.

\paragraph{One input, two classes.}
Take one fixed input $\bx$ with $\kappa=K(\bx,\bx)>0$ and class-one probability $u\in(0,1)$. Here $\btheta=\ba=(u,1-u)$ and $v=u(1-u)$. In the unit contrast direction $(1,-1)/\sqrt2$, we have ${\bJ_{\rm sm}}=2v$, $\bH=2\kappa v$ and $\bOmega(\btheta)=2\kappa^2v$. Thus $\bSigma=\kappa/2$ and
\[
 \frac1n\sum_{t<n}\mathcal R(\bp_t)-\mathcal R(\btheta)
 =\frac{\eta}{B_{\rm mb}}\frac{\kappa v}{2}
     +o_{\PP}(\eta/B_{\rm mb}).
\]
Replacing $\kappa$ by the initial STE Gram entry would change the predicted excess by the ratio $G^0(\bx,\bx)/K(\bx,\bx)$. For fixed $\kappa$, the leading sampling cost is largest at $u=1/2$.

\section{Large steps at a balanced input}\label{sec:steps}
The scalar response $k_b$ determines when a constant step destabilizes the best prediction. We take the width limit before long time, with $b$ and the step fixed. The conclusions also hold on the joint horizons specified below.
For a single input $b$, use two equally likely classes, the unit ternary grid in Section~\ref{sec:examples} and a fixed step $\eta>0$. Take $S\le m^\gamma$, $0<\gamma<1/18$, with score error $\eps$ from \cref{thm:resp}. Write $z_t$ for the difference of the two predicted scores in \eqref{eq:latent-vi} and $z_t+e_t$ for the observed margin. Then
\[
 z_{t+1}=z_t-\eta k_b\tanh((z_t+e_t)/2),\qquad |e_t|\le2\eps .
\]
The slope at zero margin is $1-\eta k_b/2$ when $e_t=0$. At $\eta k_b=4$ the slope reaches $-1$. The nonlinear terms decide whether successive overshoots shrink or settle into an oscillation.
\begin{proposition}[A change of stability]\label[proposition]{prop:critical}
If $0<\eta k_b<4$, the excess above $\log 2$ is $\mathcal{O}_\afail(e^{-c_\afail S}+\eps^2)$ at any fixed confidence for all sufficiently large widths. At $\eta k_b=4$ the bound becomes $\mathcal{O}_\afail(T^{-1}+\eps^{2/3})$. If $\eta k_b>4$, with probability bounded away from zero the excess stays bounded away from zero for the entire indicated horizon.

For $\eta k_b>4$, let $x_{\eta k_b}$ be the unique positive solution of $2x=\eta k_b\tanh(x/2)$. As $m,S\to\infty$ with $S\le m^\gamma$, the absolute observed margin converges in probability to $x_{\eta k_b}$. For any fixed confidence, after a bounded number of steps the sign alternates through that horizon for all sufficiently large widths. Moreover
\[
 \Lip\xrightarrow{\PP}\log2+\log\cosh(x_{\eta k_b}/2),\qquad
 \log\cosh(x_{\eta k_b}/2)=\tfrac38(\eta k_b-4)+\mathcal{O}((\eta k_b-4)^2)\quad(\eta k_b\downarrow4).
\]
\end{proposition}
For large fixed $b$ the interval $4/g_b<\eta<4/k_b$ is nonempty. Between the curves in Figure~\ref{fig:hero}(b) the Gram model predicts oscillation while the deployed loss converges to $\log 2$ as width and time grow. At $b=10$ the upper critical step is $8.7$ times the lower one.

At $\eta k_b=6$ the limiting magnitude is about $2.576$. At finite width an exact zero margin cancels both signals and is absorbing. Appendix~\ref{app:cycle} gives the proof and Appendix~\ref{app:replication} the finite-width check.

\paragraph{Critical step.}
Take two copies of $b=100$ with opposite labels. Here $k_b=25.51$ and $g_b=2600$ to the precision shown. The threshold kernel puts the critical step at $\eta k_b=4$ and the Gram matrix at $\eta k_b\simeq0.039$. At width 65,536 the median of the mean absolute margin over steps 10--40 stays below $0.25$ for $\eta k_b=2,3,3.5$ and jumps to $1.12,1.69,2.43,3.70$ for $4.5,5,6,8$. \Cref{prop:critical} predicts $1.24,1.78,2.58,3.83$ (Figure~\ref{fig:widths}(c)). The measured change in margin per unit signal divided by $k_b$ is $0.999\pm0.006$, $1.003\pm0.004$ and $1.006\pm0.005$ at widths 4096, 16,384 and 65,536 (Table~\ref{tab:E4}). The Gram prediction is $102$.
\section{Learning a noisy linear rule}\label{sec:spectral}
An increasing number of input cells can make the smallest kernel eigenvalue very small. A bound for the final network can instead use the number of directions required to approximate the starting scores and the cost of the target.
\paragraph{Assumptions.}
Apply Theorem~\ref{thm:resp} with $\sigma$ the identity, fixed $C$, independent Gaussian initialization and binary sign rounding ($Q(z)=\pm1$ according to sign) or nearest rounding on the ternary grid $s_0\{-1,0,1\}$ or the W4A4 grid $s_0\{-7,\ldots,7\}$, with $s_0>0$ fixed. Let $d$ tend to infinity through odd integers with $d\le A\log m$ for a constant $A$. Write $\bx=\bs/\sqrt d$ with $\bs\in\{-1,1\}^d$. Let $\mu$ be any law on these inputs, including the uniform law on a list of $N$ points. The parameter count is $P_{\rm par}=m(d+m+C)$. For true conditional class probabilities $\ba(\bx)$, define the risk of scores $\bv$ and the Bayes risk by
\[
 \risk(\bv)=\E_\mu\left[\log\sum_c e^{v_c(\bX)}-\ba(\bX)^\op \bv(\bX)\right],
 \qquad \risk_*=\E_\mu\left[-\sum_c a_c(\bX)\log a_c(\bX)\right]
\]
with $0\log0=0$. Use population updates or fresh batches of independent draws. On a fixed list one may instead draw one independent label per occurrence from $\ba(\bx)$ and reuse the list, with full batches or independent uniform sampling with replacement. Then $\risk$ evaluates fresh labels at the same inputs. Sampling is independent of initialization.

The kernel operator $\mathcal K$ on $L^2(\mu)$ is symmetric positive semidefinite (Appendix~\ref{app:spectral}). For positive eigenvalues $\lambda_j$ and corresponding orthonormal eigenvectors $\phi_j$, let $\mathcal H$ consist of scores whose coordinates lie in their span, with squared norm
\[
 \|\bv\|_{\mathcal H}^2=\sum_{c,j}\frac{|\langle v_c,\phi_j\rangle_{L^2(\mu)}|^2}{\lambda_j}.
\]
This norm penalizes directions with small eigenvalues. Scores are defined on the support of $\mu$. Set $\kappa^2=\max_{\bx} K(\bx,\bx)$. Take $n$ deterministic steps $0<\eta_t\le 1/(2\kappa^2)$ with $S=\sum_{t<n}\eta_t\ge1$ and $4S\le L$ in Theorem~\ref{thm:resp}. Write $\eps$ for its score error in Euclidean norm at each input, absorbing fixed class factors. For batches of size $B_t$, define the remaining step sum, accumulated variance bound and sampling term by
\[
 U_s=\sum_{t=s}^{n-1}\eta_t,\quad
 V_s=2\kappa^2\sum_{t=s}^{n-1}\eta_t^2/B_t,\quad
 \mathcal N_{\rm batch}=\frac{V_0}{S}+\sum_{s=0}^{n-2}\frac{\eta_s}{U_s}\frac{V_{s+1}}{U_{s+1}} .
\]
Use $1/B_t=0$ for exact updates over the law or list. Write $\eta,B$ for common step and batch sizes when constant. Set $\delta_N=1/N$ for reused labels and zero otherwise. To compare the final network with target scores $\bff^\dagger$, we count products of up to $p_{\rm cut}$ distinct input signs. Counting the empty product, their number $r_{\rm cut}$ bounds the dimension needed to approximate the initial scores.

\begin{theorem}[Last-iterate risk without an eigenvalue gap]\label{thm:spectral}
For $2\le p_{\rm cut}\le d$ set $r_{\rm cut}=\sum_{j=0}^{p_{\rm cut}}\binom{d}{j}$. For any deterministic $\bff^\dagger\in\mathcal H$ the deployed last iterate satisfies
\begin{align}
 \risk(\bff_n)-\risk_*
 = \mathcal{O}_{\PP}\bigg(&\risk(\bff^\dagger)-\risk_*+\frac{\|\bff^\dagger\|_{\mathcal H}^2+r_{\rm cut}}{S}
       + p_{\rm cut}^{-1/4}+(r_{\rm cut}+1)\delta_m \nonumber\\
       &+S(\eps^2+\delta_N)+\mathcal N_{\rm batch}\bigg),\label{eq:spectral}
\end{align}
where $\delta_m=\tO(m^{-1/8})$ bounds the entrywise discrepancy of the initial logit covariance from $\nu\bLambda$. For equal steps and batches, $\mathcal N_{\rm batch}\le 2\kappa^2(\eta/B)(1+\log n)$.
\end{theorem}

The bound charges small eigenvalues only through the target components in those directions. A component much smaller than the square root of its eigenvalue costs little, even when the full kernel is poorly conditioned.

\paragraph{A linear rule.} Let $S\asymp m^\gamma$ and $L=4S$ with $0<\gamma<1/26$, so $S\eps^2=\tO(m^{-1/8+13\gamma/4})=o(1)$. Take $p_{\rm cut}=\lfloor c d\rfloor$ with $c>0$ small and $A c\log(e/c)<\gamma/2$. The binomial expansion of $(1+c)^d$ implies $r_{\rm cut}\le(e/c)^{cd}$. If $\ba=\sm(\bff^\dagger)$ with $\|\bff^\dagger\|_{\mathcal H}^2=o(S)$, excess risk vanishes for population updates or even batch size $B=1$, $\eta\asymp m^{-a}$, $a>0$. For reused labels the extra term $S/N$ vanishes at $N\asymp m$, $N\asymp m^2$ and $N\gg P_{\rm par}$. \par On one representative per opposite pair $\{\bx,-\bx\}$ the kernel has rank $2^{d-1}$. Linear scores $f_c^\dagger(\bx)=\bw_c^\op\bx$ with $\sum_c\|\bw_c\|^2=\mathcal{O}(d)$ meet the norm condition. In particular, on the full cube or on the half cube with last sign fixed, $f_1^\dagger(\bx)=\sqrt d\,x_1$ and $f_c^\dagger(\bx)=0$ for $c>1$ give nonconstant class probabilities and strictly positive entropy independent of $d$. For this example with $d\asymp\log m$, a polynomially decaying step in the sampled case and $N\ge m$ for reused labels, the bound is $\mathcal{O}_{\PP}((\log m)^{-1/4})$.

For binary sign codes with unit weight mask let $\tau=\bx^\op\bsens{\bx}$, independent of $\bx$ by sign symmetry. Cauchy--Schwarz gives $\tau\le1$. Thus $K(\bx,\bx)=\sqrt{2/\pi}(2+\tau)<3$, whereas the same-class diagonal of the initial STE Gram limit in \eqref{gram} is $G^0(\bx,\bx)=3$. Appendix~\ref{app:spectral} projects the initial scores onto leading eigenfunctions and uses low-degree sign products to bound the remaining variance.

The rate uses only $r\le m^{\gamma/2}$ directions. For scale, $(\log m)^{-1/4}\simeq0.52$ at $m=10^6$.
\section{Limits of uniform response and representation}\label{sec:counter}
Three tests separate the effects of dimension, path length and the number of labels that a finite network can represent.
\paragraph{An update chosen after initialization.}
When $d=m$ an update can target one shadow near zero. Take odd $m\ge3$, two classes, $P_{\rm par}=2m^2+2m$, $N=3m+1$, independent standard Gaussian shadows, sign rounding, identity activation and the open mask $\one_{\{|w|<1\}}$. Let $\be_i$ be cyclic input basis vectors. Give $\bx_0=\one/\sqrt m$ either label and include, for every $i\in[m]$,
\[
 \be_i\ \text{with label }1,\qquad (4\be_i\pm3\be_{i+1})/5\ \text{with label }2 .
\]
The inputs are distinct unit vectors. As in \cref{response}, allow nonnegative increments $u_{\bx}$ chosen after initialization. For $\bb=(1,-1)^\op$, the signed signal is $u_{\bx}\bb$ for label one and $-u_{\bx}\bb$ for label two. Write $\mu(\bx)=\bb^\op\bff(\bx)$ and $\mu^+$ for the score difference after one step.
\begin{theorem}[Failure of the simultaneous approximation]\label{thm:adaptive-fail}
There is an absolute constant $c>0$ such that, with probability tending
to one, a single admissible step with $\sum_{\bx} u_{\bx}\le1$ satisfies
\[
 \mu^{+}(\bx_0)-\mu^0(\bx_0)\ge c,\qquad
 \left|\bb^\op\sum_{\bx} J(\bx_0,\bx)\pdrv{\bx}\right|=\mathcal{O}(m^{-1/2})
 \quad\text{for } J=K,\ G^0 .
\]
The conclusion holds after adding arbitrarily many examples with zero
signal.
\end{theorem}

The construction uses the initial shadows to choose the step (Appendix~\ref{app:counter}). The resulting error rules out a simultaneous guarantee at $d=m$ while leaving the behavior of a prescribed gradient trajectory open.
\paragraph{Reversing a signal.}
Let $d=1$, $C=2$, $P_{\rm par}=m^2+3m$, and use the unit ternary grid, identity activation, open mask $\one_{\{|w|<1\}}$ and independent standard Gaussian shadows. Include both labels at both $x=1$ and $x=2$, with any number of repetitions. Set $\bb=(1,-1)^\op$. In the first leg give input $2$ cumulative signal $\tau\sqrt m\,\bb$ and input $1$ its negative, where $\tau>0$ is fixed. In the second leg reverse the two signals. Split each leg into $\lceil2\tau\sqrt m\rceil$ equal simultaneous steps, using the label matching the sign of each signal. The return path tests whether cumulative displacement alone determines the final margin.

\begin{proposition}[A macroscopic error at zero net signal]\label[proposition]{prop:loop}
All net input signals and their first moment vanish at the terminal time. A positive fraction of first shadows cross both thresholds with probability tending to one, and at either input
\[
 \frac{\bb^\op(\bff_{\rm end}-\bff^0)}{\sqrt m}
 \xrightarrow{\PP}c_\tau>0 .
\]
Both initial kernels predict zero change from the net signals.
\end{proposition}
Shadows that reach $|w|\ge1$ freeze. The margin can therefore retain a change of order $\sqrt m$ after the signals cancel. The function $\psi$ in Appendix~\ref{app:loop} tracks these events and their dependence on the backward coefficients.

\subsection{A capacity bound at arbitrary width}
\paragraph{Assumptions.}
Fix $N$ equally weighted inputs independently of the labels. Draw independent fair binary labels. Allow any optimizer, any number of updates, any $d,m$, and a fixed alphabet of $J_0$ levels for all $P_{\rm par}=m^2+m(d+2)$ weights. No other trainable quantities enter the prediction. To bound the improvement over equal guessing, we can count all rounded networks an optimizer could possibly select.
\begin{proposition}[Random-label floor]\label[proposition]{prop:count}
With probability at least $1-\afail$ over the labels, every deployed network simultaneously has empirical cross-entropy at least
\[
 \log 2-\frac{P_{\rm par}\log J_0+\log(1/\afail)}{N}.
\]
\end{proposition}
For fixed $J_0$ and $N/P_{\rm par}\rightarrow\infty$, even the best rounded network can improve on $\log 2$ by only a vanishing amount at fixed confidence.
\begin{proof}
For fixed deployed probabilities the expectation of the product of the probabilities assigned to the labels is $2^{-N}$ by independence. The product equals $\exp(-N\mathcal L)$. The exponential Markov bound and a union over at most $J_0^{P_{\rm par}}$ weight arrays give the claim.
\end{proof}
On the half cube of Section~\ref{sec:spectral} with about $m^3$ points, this lower bound holds despite a positive definite threshold matrix. Equal output columns achieve $\log 2$. Fix such a labeling and sample uniformly from the list. An unrestricted classifier can memorize all labels and attain zero loss, leaving an order-one gap.

\section{Experiments}\label{sec:experiments}
Each finite-time prediction starts from the network's own initial margins. We iterate $\bz_+=\bz+\eta\bP\bw(\bz)$ with $w_{ic}(\bz)=\pi_i e^{-z_{ic}}/(1+\sum_{l\ne y_i}e^{-z_{il}})$, substituting sampled weights on sampled steps. We solve \eqref{lcp} for each long-time constant. A gap is the paired difference between training and the threshold prediction as a percentage of the prediction. We report means $\pm$ one SE. Appendix~\ref{app:wider} reports the wider runs, including endpoints and averages over $\log T$ from $T=64$ to the end.

\subsection{Threshold and Gram predictions}\label{sec:predictions}
We first compare the designs of Table~\ref{tab:designs} at widths 512, 1024, 2048 and 4096 with independent Gaussian initialization, identity $\sigma$ and unit steps through $T=1024$. Here $L=U_k$ measures the cumulative signal.

\begin{figure}[!t]\centering
\includegraphics[width=\linewidth]{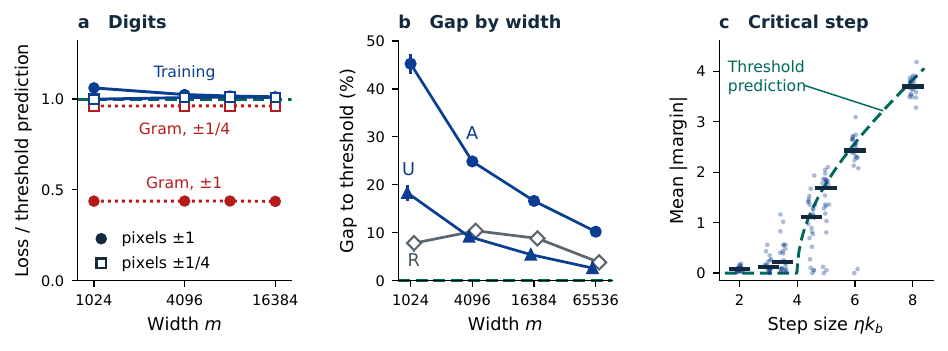}
\caption{\textbf{Testing the threshold prediction as width grows.} (a) For handwritten digits, the average of $T\Lip$ over $\log T$ divided by the threshold prediction for that average. Blue shows training and red the Gram prediction. (b) Percentage gap for the same average on $\mathsf A,\mathsf U,\mathsf R$. On $\mathsf R$ the kernels predict nearly equal loss. (c) Two equal inputs with opposite labels at width 65,536. Points show individual starts, bars mark medians and the dashed curve gives \cref{prop:critical}. Error bars in (a,b) give one SE.}\label{fig:widths}
\end{figure}

\begin{table}[!htb]
\centering\small
\caption{Scaled loss $T\Lip$ at $T=1024$ and $m=4096$. Training and prediction share initial scores. Distances use unrounded means and the measured SE.}\label{tab:main}
\setlength{\tabcolsep}{3pt}
\begin{tabular*}{\linewidth}{@{\extracolsep{\fill}}lrrrrrr@{}}
\toprule Design&$\mathsf O$&$\mathsf R$&$\mathsf W$&$\mathsf B$&$\mathsf U$&$\mathsf A$\\\midrule
Starts&12&10&12&16&16&12\\
Measured&$.529\pm.022$&$3.195\pm.165$&$.544\pm.010$&$.592\pm.033$&$2.291\pm.049$&$9.166\pm.323$\\
Finite $T$, $\bK$&.524&2.890&.541&.549&2.011&6.558\\
$L/\sqrt m$&.070&.280&.071&.073&.230&.628\\\midrule
$\cK$&.528&2.862&.542&.552&1.994&6.463\\
$\cG$&.554&2.977&.292&.251&.896&3.611\\
Distance to $\cK$&.03&2.01&.21&1.23&6.01&8.36\\
Distance to $\cG$&1.17&1.32&24.47&10.47&28.20&17.19\\
\bottomrule\end{tabular*}
\end{table}

In Figure~\ref{fig:hero}(c), a dot on the dashed line means that $T\Lip$ matches $\cK$. The threshold prediction is closer on $\mathsf W,\mathsf B,\mathsf U,\mathsf A$, where the two predictions differ by many SEs (Table~\ref{tab:main}). Both lie within $1.2$ SE on $\mathsf O$, and $\cG$ is closer on $\mathsf R$. On $\mathsf W$ the Gram estimate falls $46.4\%$ below the measured mean.
\paragraph{Dependence on width.}
We extend the comparison to width 65,536. Figure~\ref{fig:widths}(b) shows log-time averages, while Table~\ref{tab:E2} also reports the last step. On $\mathsf W$ the final loss is within $1.1\%$ of the threshold prediction at every tested width from 1024 to 32,768. With one random example per step the gap stays within $1.5\%$ from width 4096 on, consistent with \cref{thm:batch}. For each fourfold increase from 1024 to 65,536, the endpoint excess falls, from $59\%$ to $35\%,23\%,14\%$ on $\mathsf A$ and from $27\%$ to $13\%,6\%,3\%$ on $\mathsf U$. The largest-width Gram predictions fall $52\%$ and $56\%$ below the respective means. On $\mathsf R$ the predictions differ by only $4\%$, too little to distinguish the kernels. The final loss stays $6$--$10\%$ above the threshold prediction. At width 65,536 the gap for the more precise log-time average is $3.8\pm0.9\%$.

To isolate the effect of signal size, we drive all layers in a fixed direction (Appendix~\ref{app:replication}). Figure~\ref{fig:sat}(b) shows the fraction of the predicted response lost. At $L/\sqrt m=1$ the loss of response is about $24\%$ on $\mathsf U$ and $9\%$ on $\mathsf W$, nearly independent of width.
\subsection{Competitor ratios and layer contributions}

Aggregate loss can hide errors in individual comparisons. On $\mathsf R$, \eqref{lcp} gives six active comparisons and two inactive ones. In the order of Section~\ref{sec:compare},
\[
 \bq\simeq(0.386,0.386,0.660,0,0.660,0,0.386,0.386)^\op .
\]
Equation~\eqref{slack} predicts decay exponent $2.329$ for comparisons 4 and 6. We fit the negative slope of each log scaled ratio against $\log T$ from $T=17$ onward. The finite-time threshold recursion gives $2.40$--$2.42$. The mean excess of the two fitted slopes over that prediction drops from $0.37\pm0.06$ to $0.25\pm0.03$, $0.22\pm0.03$ and $0.09\pm0.03$ as width quadruples from 1024 to 65,536 (Table~\ref{tab:E3}). The Gram recursion gives $2.38$ at width 65,536, so these slopes also have little power to distinguish the kernels. \Cref{fig:full} traces all eight ratios.

On $\mathsf O$ each layer contributes a multiple of the identity. To measure each coefficient, we replace initial codes by trained ones in order (middle, first, readout). The three score changes sum to $\bff_i-\bff_i^0$. For each change we sum its inner products with $\pdrv{i}$ over examples and divide by $\sum_i\|\pdrv{i}\|^2$. The last layer replaced receives credit for interactions.

At $m=4096$ and $T=1024$, the measured coefficients for the first layer, middle layer and readout are $1.446$, $1.790$ and $1.820$. Equation~\eqref{kernel} gives $1.408$, $1.778$ and $1.861$, respectively. Together the hidden layers contribute $(64.02\pm0.34)\%$ on average, close to the predicted $63.12\%$ (\cref{fig:sharp}(d)).

\subsection{Optical digits and changes to the training rule}\label{sec:digits}

We average pixel blocks in handwritten digits \citep{AlpaydinKaynak1998} and binarize each of the 16 coordinates at its mean. We train and evaluate on four inputs per class, all distinct up to sign. The sample has $N=40>d=16$ and 360 margins (\cref{sign}).

At W4A4 spacing $1/4$ with pixel codes $\pm1$, the two predictions differ by a factor of $2.2$. At width 16,384 and $T=1025$ we measure $T\Lip=8.37\pm0.06$. The threshold prediction is $8.32$ and the Gram prediction $3.81$. With pixel codes $\pm1/4$ the predictions differ by only $4\%$. Training gives $30.7\pm0.2$ against $30.7$ and $29.5$ (Table~\ref{tab:E1}). Figure~\ref{fig:widths}(a) compares averages over log time. Appendix~\ref{app:digits} tests activation masks, ReLU, sigmoid linear units, minibatches and learned spacings at width 512.
\section{Related work}\label{sec:related}
Shadow weights accumulate small updates \citep{hubara2018,li2017} and can oscillate between codes \citep{nagel2022}. Previous analyses treat critical points in two-layer activation models \citep{yin2019}, recurrence of quantized optima \citep{long2023}, one-bit networks with fixed readouts \citep{daliri2025}, high-dimensional regression \citep{ichikawa2026}, sample size in binary models \citep{jeong2025} and stability for hinge loss \citep{ying2026}. For rounded weights, \citet{xu2026} bound expected one-step loss by conditioning on crossings. \citet{li2026} analyze recovery near a pretrained low-loss point. In \eqref{kernel} we count crossings through two coupled activation layers and derive a many-step loss constant. Surrogate derivatives can already produce asymmetric kernels in smooth dynamics \citep{eilers2024} and admit interpretations through perturbation averages \citep{wang2026}.

Small motion places our response estimate in the lazy training regime \citep{chizat2019}. The NTK of a smooth network is a Gram matrix \citep{jacot2018}. For classification the transition out of a kernel regime can depend on initialization and accuracy \citep{moroshko2020} or on weight decay \citep{lyu2024}. In \cref{thm:long} the width sets the transition. The linear response stays accurate in relative terms up to logarithmic factors below the $\sqrt m$ scale, which also bounds the scores up to a constant.

Margin theory connects separable training to dual optimization and distinguishes separable subsets \citep{ji2019,ji2021,ravi2024}. Large steps on separable data can continue to decrease loss over time \citep{wu2023,wu2024}, and \citet{nacson2019} obtain inverse-time decay for fixed-step stochastic descent under their data and step assumptions. For balanced logistic data, \citet{liu2023} study oscillation and \citet{meng2024} compute the period-two points. Section~\ref{sec:steps} proves attraction from almost every initial margin and transfers the limiting loss to the rounded model.

\section{Discussion and implications}\label{sec:discussion}
\subsection{What the threshold kernel predicts}
The layer contributions in \eqref{kernel} let us compare learning rates before training. On $\mathcal X$, equal steps give the constant $2.0613$. On $\mathcal X'$ equal steps force loss growth through $S_k\le m^\gamma$ (\cref{thm:failure}). Halving the first-layer step restores inverse-time decay with constant about $10.30$, and freezing the first layer reduces the constant to $2.415$.

Diagonal stability suffices for the loss law, while a positive attainable response is necessary. The conditions differ. With sign rounding and a common binary label on $(1,-3,5),(-5,-1,5),(4,3,0)$, $\det\bK<0$ excludes diagonal stability, yet \eqref{lcp} has a unique solution with $\cK\simeq0.856$ (Appendix~\ref{app:failure}). Existence of that solution alone gives no convergence guarantee.

\paragraph{Scope.} The theory covers three dense weight matrices with fixed grids, unit derivatives through activation rounding and weight masks equal to one near thresholds. Learned scales or rotations \citep{wei2025} and input-dependent masks change the crossing or feedback calculation. The experiments measure training loss. Section~\ref{sec:spectral} also treats fresh labels under a specified input law.

For fixed examples, \cref{main,thm:batch} give a pointwise law for $\log T=o(m^\gamma)$, $0<\gamma<1/18$. The longer guarantee for both sampling rules concerns a logarithmic average. We conjecture that under the same stability condition the pointwise law extends to all diverging times with $\log T=o(\sqrt m)$. At $\log T\asymp\sqrt m$, even a scalar kernel can yield a random limit. The bounds do not specify when a finite network enters the predicted regime.
\subsection{Three reusable proof techniques}\label{sec:techniques}
\begingroup\fontsize{9.5}{11}\selectfont\setlength{\parskip}{1pt}
While checking the proofs proposed by OpenAI's 6.3 Astra model, we were struck by three techniques that we had overlooked and rarely seen in low-bit learning theory. Curious about the connections the model had recognized, we traced each argument line by line to see how it used these techniques and how we could reuse the ideas.

\paragraph{1. Lotka--Volterra dynamics in logarithmic time.}
\citet{howell2020} view support vector multipliers as competing populations. In \cref{main} each population is a scaled probability ratio $T\pi_i p_{ic}/p_{i y_i}$. In log time the predicted ratios follow the perturbed Lotka--Volterra recursion \eqref{time} with interaction matrix $\bP$. Surviving populations identify the dominant comparisons and their equilibrium sizes sum to $\cK$.

\emph{How to reuse it.} For $1/T$ decay, take logarithms of the scaled ratios and test diagonal stability. For asymmetric $\bP$, the weighted relative entropy estimate \eqref{entropy} can recover limiting loss shares if the drift dominates the error.

\paragraph{2. Signal-clock inversion and randomness under deterministic training.}
Using the accumulated signal $v=u/\sqrt m$ as a clock in \cref{thm:kink} gives independent ideal row processes. Inverting the clock cancels the order-one initialization fluctuation where the margin curve $G$ has continuous positive slope. At the clipping corner $v=1$, unequal slopes $l>r>0$ preserve part of the fluctuation, giving the scaled loss both an atom and a continuous component.

\emph{How to reuse it.} For a shared drive, prove a law of large numbers and a central limit theorem at fixed signal. Invert the clock last. Compare one-sided slopes to test whether initialization noise survives.

\paragraph{3. Shared-error cancellation at rounding thresholds.}
\citet[Theorem~4.4 and pp.~1721--1722]{kanoria2011} count near ties in majority voting on trees and cancel a common term across path laws of equal mass. In \eqref{eq:quad} the first codes fix a common lattice translate. The shared leading Gaussian approximation error $D_m(\boldsymbol\vartheta)$ contributes $D_m(\boldsymbol\vartheta)\sum_i A^0_{ic}/\sqrt m$ to class $c$. Summing before taking absolute values saves a factor of $\sqrt m$ without exact balance. The following example shows how to apply the same cancellation argument to other models with threshold gates.

\emph{A one-bit example.} We compare a one-bit classifier's mean output with the Gaussian prediction. Take $m=d$ even, fixed $\bx\in\{-1,1\}^d$ and $S_i=\bw_i^\op\bx/\sqrt d$ with independent uniform signs $w_{ij}$. Set weights and shifts $(a_i,v_i)$ to $(1,b)$ on half the gates and $(-1,0)$ on the rest. With standard normal distribution function $\Phi$ and density $\varphi_1$, compare
\[
 f_b=\frac1{\sqrt d}\sum_{i=1}^d a_i\one\{S_i+v_i>0\},
 \qquad f_{{\rm G},b}=\frac{\sqrt d}{2}\bigl[\Phi(b)-\tfrac12\bigr].
\]
$S_i$ hits zero with probability of order $1/\sqrt d$, while a Gaussian assigns zero probability to a tie. Applying the Berry--Esseen bound gate by gate adds $d$ error magnitudes and discards their signs. Even after division by $\sqrt d$, the resulting bound stays of order one.

To isolate the shared error, pair each $+1$ gate with a $-1$ gate. Their firing probabilities subtract, leaving $\PP(-b<S_i\le0)$. For $0<b\le h=2/\sqrt d$, zero is the only grid point in this interval. Stirling's formula gives $\E_{\bw}f_b=(\sqrt d/2)2^{-d}\binom{d}{d/2}=\varphi_1(0)(1-1/(4d)+\mathcal{O}(d^{-2}))$.

At one grid spacing $b=h$, the Gaussian overestimates both probabilities by the same leading amount $\varphi_1(0)/\sqrt d$. Subtraction cancels that common error. Taylor expansion gives $f_{{\rm G},h}=\varphi_1(0)(1-2/(3d)+\mathcal{O}(d^{-2}))$, leaving error $5\varphi_1(0)/(12d)+\mathcal{O}(d^{-2})$. At $b=1/d$, $f_{{\rm G},b}\rightarrow0$ and the error tends to $\varphi_1(0)$.

\emph{How to reuse it.} Group shifts modulo the grid spacing. For fixed threshold $t$ and fixed shifts $|v_i|\le d^{-1/4}$, put $y_i=t-v_i$. If $y_i\in[s,s+h)$ with $s\in h\mathbb Z$, write $r_i=y_i-s-h/2$. Then $\PP(S_i>y_i)-[1-\Phi(y_i)]=r_i\varphi_1(y_i)+\mathcal{O}(h^2)$. At bounded grid sites Stirling's formula matches each atom to the Gaussian mass of its centered cell up to $\mathcal{O}(h^3)$. Summing by symmetry from zero to $y_i-r_i$ (half the central cell) costs $\mathcal{O}(h^2)$. Taylor expansion gives the formula.

Shifts equal modulo $h$ share $r_i$. Balancing signs within each group cancels $r_i\varphi_1(t)$, leaving aggregate error $\mathcal{O}(d^{-1/4})$ by boundedness of $\varphi_1'$, or $\mathcal{O}(d^{-1/2})$ at $t=0$ since $\varphi_1'(0)=0$.

\endgroup
\pdfbookmark[1]{Acknowledgments}{tkthanks}
\section*{Acknowledgments}
OpenAI's 6.3 Astra helped develop the paper, propose the proof techniques discussed in Section~\ref{sec:techniques}, and refine the exposition and figures. The author independently verified all proofs and numerical results line by line and takes full responsibility for the paper.

\paragraph{Code and data.}
Appendix~\ref{app:experiments} gives the experimental protocol. Code is available at \url{https://github.com/eamaz/threshold-kernels}. Digit data are from \citet{AlpaydinKaynak1998}.

\begingroup
\pdfbookmark[1]{References}{tkreferences}
\fontsize{8.6}{9.6}\selectfont\setlength{\bibsep}{1pt}\interlinepenalty=10000\setlength{\parskip}{0pt}\bibliographystyle{plainnat}
\bibliography{references}
\par\medskip
\endgroup

\appendix
\linespread{1}\fontsize{9}{10.1}\selectfont\setlength{\parskip}{1.5pt plus .25pt}
\setlength{\abovedisplayskip}{3pt plus 1pt minus 1pt}
\setlength{\belowdisplayskip}{3pt plus 1pt minus 1pt}
\setlength{\abovedisplayshortskip}{2pt}
\setlength{\belowdisplayshortskip}{3pt}
\setlength{\jot}{2pt}
\crefalias{section}{appendix}
\crefalias{subsection}{appendix}

\section{Proof of the uniform threshold response}\label{sec:path}\suppressfloats[t]
For \cref{thm:resp} we count possible displacements before selecting a path. Readout errors feed back into the first layer and require finer approximation than middle-layer shifts, which average across rows.

\begin{center}\small
\begin{tabular*}{.97\linewidth}{@{\extracolsep{\fill}}lll@{}}
\toprule Quantity&Size up to logs&Use in the error estimate\\\midrule
Candidate first rows&$\sqrt m L^2$ ($\sqrt m L$ for fixed data)&Columns exposed before conditioning\\
Largest predicted shift before scaling&$D_0=m^{1/4}L$&$m^{-1/16}\sqrt L$\\
Missed first codes&$k_0=m^{1/4}L^{3/2}$&$(k_0^3/m)^{1/4}=m^{-1/16}L^{9/8}$\\
Middle approximation&$\delta_V=m^{-1/16}L$&$\delta_V$\\
Readout differences&$m^{3/8}L+L(D_0+k_0)$&Divide by $\sqrt m$\\
\bottomrule\end{tabular*}
\end{center}
\subsection{Probability estimates and partial observation}
Here $\tok$ absorbs powers of $d,\log(2G)$ and inverse positive type masses. We use Bernstein's inequality, subgaussian tails and $1/4$-nets \citep[Sections~2.6, 2.8 and 4.4]{vershynin2018}. For $M$ tests put $u=\log M+C_0\log m$, choosing $C_0$ for total failure $\mathcal{O}(m^{-10})$. Independent centered summands bounded by $b$ with total variance $v$ have a sum of magnitude at most $2(\sqrt{vu}+bu)$ except with probability $2e^{-u}$. Thus $n$ independent standard normals hit prescribed unions of boundedly many intervals of width $w$ at most $\mathcal{O}(nw+u)$ times. Conditional tests fix centers before sampling. For a vector $\bv$ of independent centered bounded codes, $\PP(|\bw^\op\bv|>t)\le2e^{-ct^2/\|\bw\|^2}$ for fixed $\bw\ne\bzero$, $t>0$. Unit-sphere nets over at most $m^{|T|+|J|}$ supports of each size give, for all nonempty $T,J\subseteq[m]$,
\begin{equation}\label{eq:submat}
 \|\bV^0_{T,J}\|_{\rm op}\lesssim\sqrt{(|T|+|J|)\log m},\qquad \|\bV^0\|_{\rm op}=\mathcal{O}(\sqrt m)
\end{equation}
using one support for the full matrix.

\begin{lemma}[Candidate sets]
On a common event of high probability all possible readout, middle and first code changes occur among respectively $\tO(\sqrt m L)$ rows, $\tO(L)$ entries per row and column, and $\tO(\sqrt m L^2)$ rows.
\end{lemma}
\begin{proof}
By \eqref{eq:steps}, readout and middle shadows move at most $cL/\sqrt m$ and $cL/m$ per entry. Choose $c$ to cover the approximations below. Let $\mathcal A_{\rm out}$ collect readout rows and $\mathcal I$ middle entries initially within the respective radii of a threshold. Gaussian counts give $|\mathcal A_{\rm out}|\tok\sqrt m L$ and degree $\tO(L)$ in every row and column of $\mathcal I$. Conditioning on $\bA^0$ gives $\|\bB^0\|_\infty\tok1$. At most $|\mathcal A_{\rm out}|$ terms plus the column degree can change in each backward sum, so $\|\bB\|_\infty\tok L$. First shadows therefore move within a deterministic radius $\tO(L^2/\sqrt m)$. First rows initially this close to a threshold form $\mathcal J$, with $|\mathcal J|\tok\sqrt m L^2$. All radii vanish, so candidate masks stay one and other codes stay fixed.
\end{proof}
\subsection{Conditional local probabilities at rounding thresholds}\label{sec:lattice}
Fix a nonzero cell $g$ and write $\Xf=\Xf_g^0$. Reveal $\bU^0,\bA_{\rm sh}^0$, membership in $\mathcal I$, and middle shadows on $\mathcal I$ and in columns $\mathcal J$ (see the conditioning diagram on page~\pageref{diag:conditioning}). The first shadows determine $\mathcal J$ and membership in $\mathcal I$ restricts entries separately. Conditional on this information (subscript $*$), hidden entries remain independent and symmetrically truncated, with code probabilities changed by $\mathcal{O}(L/m)$.

For $\mathcal V_g=\operatorname{supp}(\xi_g)$ choose a $\mathbb Z$-basis $\bell=(\ell_1,\ldots,\ell_r)^\op$ of the group generated by $x(v-v')$, $x\in\mathcal V_g$, $v,v'\in\mathcal V$. Clearing denominators in a rational basis embeds the group in an integer lattice. Lift the least positive generator of a nonzero coordinate projection and recurse on its kernel. Subtracting multiples of the lift gives unique coordinates. Write $z=\bell^\op n(z)$ for sums of products. Since $2xv=x(v-(-v))$, each $n(xv)$ is half-integral with residue modulo $\mathbb Z^r$ depending only on $x$. Finitely many supports give bounded single-product coordinates.

\begin{figure}[t]\centering\phantomsection\label{diag:conditioning}\includegraphics[width=.81\linewidth]{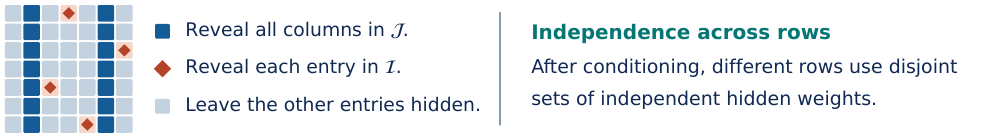}\end{figure}

\begin{lemma}[Conditional local limit]
Split $n((\bV^0\Xf)_i)=\ba_i+\bY_i$ into revealed and hidden sums. Put $\bSigma_i=m^{-1}\Cov_*(\bY_i)$ and $\bSigma=\E[n(\xi_g v)n(\xi_g v)^\op]$ for an independent middle code $v$. Simultaneously with high probability, for every site $\bz$ in the translate of $\mathbb Z^r$ fixed by the hidden residues,
\begin{equation}\label{eq:local}
\|\ba_i\|\tok m^{1/4}L,\quad
\|\bSigma_i-\bSigma\|_{\rm op}\tok m^{-1/2}L^2,\quad
\PP_*(\bY_i=\bz)=m^{-r/2}\phi_{\bSigma_i}(\bz/\sqrt m)+\tO(m^{-1-r/2}),
\end{equation}
where $\phi_{\bSigma_i}$ is the centered Gaussian density with covariance $\bSigma_i$. The projection $\bell^\op\bY_i$ puts probability $\tO((1+w)/\sqrt m)$ in any interval of length $w$. The probability bounds also hold given just $\bU^0,\bA_{\rm sh}^0$ with at most one fixed column removed.
\end{lemma}
\begin{proof}
Given $\bU^0$, terms on $\mathcal J$ are independent, centered and bounded. Other revealed terms cost at most a row degree. Type frequencies differ from their probabilities by $\tO(m^{-1/2})$, so deleting $\tO(\sqrt m L^2)$ terms and truncating gives the covariance bound. Each type retains at least $m/(2\log^b(2m))$ occurrences, with middle masses bounded below. Within-type differences generate $\mathbb Z^r$, making the sum of type covariances positive definite. Finitely many supports thus bound inverse covariances by a polylogarithm.

Since $\bY_i-\bz$ is integral, orthogonality of integer exponentials gives Fourier inversion on $[-\pi,\pi]^r$. For the classical expansion for independent, identically distributed lattice summands, see \citet[Thm.~22.1]{bhattacharya1976}. Outside a small ball about zero, at least one type's characteristic function has modulus $\le1-c$ uniformly by compactness. Otherwise constant phases within each type force a frequency in $2\pi\mathbb Z^r$. The product therefore decays exponentially in $m/\log^b(2m)$. Near zero the factors are positive and real. Put $a=\boldsymbol\vartheta^\op\bSigma_i\boldsymbol\vartheta$ at frequency $\boldsymbol\vartheta$. Symmetry gives log product $-ma/2+\mathcal{O}(m\|\boldsymbol\vartheta\|^2a)$ since directional fourth moments are at most $\mathcal{O}(\|\boldsymbol\vartheta\|^2)$ times second moments. Shrink the ball to bound the remainder by $ma/4$. The difference from the Gaussian is bounded by $C_0m\|\boldsymbol\vartheta\|^4e^{-cma}$, integrating to $\tO(m^{-1-r/2})$ by rescaling, with negligible Gaussian tail. Fixed positive type masses remove the logarithms. Outside radius $\sqrt m\log m$ coordinate tails are superpolynomially small. Inside, fixing all but one coordinate with nonzero projection leaves $\mathcal{O}(1+w)$ choices, giving the interval bound. The argument also permits one deletion without truncation.
\end{proof}
\subsection{Two finite approximations and one exact moment}
At an endpoint write $\bM=\bM_k$ and stack $\pdrv{g}$ in $\pdrv{}$. For a trial signed signal $\bu=(\bu_g)$ with $\sum_g\|\bu_g\|_1\le L$, freeze backward coefficients and evaluate $\Xf_g(\cdot)$ at the indicated shadows to obtain
\begin{equation}\label{star}\begin{aligned}
 \bA^*(\bu)&=Q\left(\bA_{\rm sh}^0+m^{-1/2}\sum_g\Hf_g^0\bu_g^\op\right),&
 \Xf_g^*(\bM)&=\Xf_g\left(\bU^0+\bB^0\bM^\op/\sqrt m\right),\\
 \bV^*(\bu)&=Q\left(\bV_{\rm sh}^0+m^{-1}\sum_g(\bA^0\bu_g)(\Xf_g^0)^\op\right).
\end{aligned}\end{equation}

\begin{lemma}[Finite dictionaries]
The two signal approximations below exist simultaneously for every endpoint, with log cardinalities $\tO(m^{1/4}),\tO(m^{1/8})$, respectively. A moment mesh of log size $\mathcal{O}(dC\log m)$ changes only $\tO(1)$ predicted first rows.
\end{lemma}
\begin{proof}
Reset noncandidate entries to initialization, harmless on the common event. For Maurey's approximation \citep[Sec.~9.7]{tropp}, sample signed coordinate vectors of length $L$ with probabilities $|p^{\rm sig}_{gc}|/L$ and matching signs, taking zero otherwise. The mean is $\pdrv{}$. By subgaussian tails, some average of $s$ draws matches all tests below to $\tO(L/\sqrt s)$, since their coefficients are bounded and their number polynomial in $m+G$. All averages form a dictionary of log size $\le s\log(1+2CG)$. We prove uniform bounds before selecting averages.
\[
\begin{array}{c|c|c|l}
 &s\text{ (round up)}&\text{error up to logs}&\text{tests, entrywise}\\\hline
 \bu_A&m^{1/4}&\delta_A=Lm^{-1/8}&\sum_g\Hf_g^0\bu_g^\op,\quad\sum_g\Lambda_{ig}\bu_g\\
 \bu_V&m^{1/8}&\delta_V=Lm^{-1/16}&\sum_g\Xf_g^0\bu_g^\op,\quad\sum_g\Gamma_{ig}\bu_g
\end{array}
\]
An $m^{-5}$ mesh of $\|\bM\|_F\le L$ has log size $\mathcal{O}(dC\log m)$. Since $\|\bB^0\|_\infty=\mathcal{O}(\sqrt m)$ deterministically, the mesh perturbs first shadows by $\tO(m^{-5})$, changing $\tO(1)$ rows by Gaussian counts conditional on the other matrices. For later conditional tests count patterns on revealed columns in $dC$ variables. By induction, $H$ affine tests in $p$ dimensions give at most $\sum_{j=0}^p2^j\binom Hj$ faces including ties, since a new plane adds at most two faces per face on the plane.
\end{proof}

\begin{lemma}[Shift after deleting one row]
The unnormalized shift before second rounding is $\bs=\bV^*(\bu_V)\Xf_g^*(\bM)-\bV^0\Xf_g^0$. The shift satisfies
\begin{equation}\label{eq:pre}
 \max_i(|s_i|+\|n(s_i)\|)\tok D_0,\qquad D_0=m^{1/4}L .
\end{equation}
\end{lemma}
\begin{proof}
Deleting row $i$ in $\bB^0$ shifts first shadows by $\mathcal{O}(L/m)$, affecting $\tO(L)$ rows by the mesh test. The resulting first changes at fixed $\bM$ are independent of row $i$ of $\bV^0$. Given those changes and $\bU^0,\bA_{\rm sh}^0$, their lifted contribution is a sum of independent terms centered by symmetry, supported on $\mathcal J$, hence of norm $\tO(\sqrt{|\mathcal J|})$ uniformly on the mesh. Restoring the row, leaving the mesh and inserting middle changes cost $\tO(L)$ terms by the counts and row degree, uniformly over the dictionary.
\end{proof}
\subsection{Feedback on the rows that disagree}
On a training prefix within budget let $k$ be the maximum, over endpoints, of the number of rows where $\Xf_g^*(\bM)$ differs from $\Xf_g$ for some $g$. We first bound the feedback from the readout.

\begin{lemma}[Readout discrepancies and projections]
The discrepancy count obeys \eqref{eq:read} and every sparse projection obeys \eqref{eq:project}, simultaneously on all prefixes and all tested columns.
\end{lemma}
\begin{proof}
For each $0\le k\le m$ let $E_g$ collect rows whose initial normalized second preactivation lies within a deterministic tolerance $\tO((D_0+k)/\sqrt m)$ of a threshold, taking $E_g=\varnothing$ for zero cells. By \eqref{eq:pre}, the degree bound and the definition of $k$, $E_g$ covers every change of $\Hf_g$ on the prefix. Conditional row independence given $\bU^0$ and the interval bound give $|E_g|\tok\sqrt m(D_0+k)$.

Let $\alpha_g=L^{-1}\sum_t\|\Delta\pdrv{g,t}\|_1$, so $\sum_g\alpha_g\le1$, and put $r_i=\sum_g\alpha_g\one_{\{i\in E_g\}}$. Summing increments shows that disagreement with $\bA^*(\bu_A)$ requires a predicted shadow within $\tO((\delta_A+Lr_i)/\sqrt m)$ of a threshold. Given $\bU^0,\bV_{\rm sh}^0$, the sets $E_g$ and dictionary shifts are fixed. At $r_i\le m^{-1/8}$ count all hits at the cutoff tolerance, costing $\tO(\sqrt m\delta_A+m^{1/4})$. On higher dyadic ranges $r/2<r_i\le r$ count hits within $\tO(Lr/\sqrt m)$ separately on each $E_g$, at most $\tO(Lr(D_0+k)+m^{1/4})$ uniformly over the dictionary. Weight by $\alpha_g$, sum and divide by $r/2$. Simultaneity permits adaptive weights. Summing ranges gives
\begin{equation}\label{eq:read}
 \#\{i:\bA_{i,:}\ne\bA^*(\bu_A)_{i,:}\}\tok D_A,\qquad D_A=m^{3/8}L+L(D_0+k).
\end{equation}

\paragraph{Readout feedback on sparse sets.}
For every set $J$ of $j\ge1$ middle columns and every readout approximation,
\begin{equation}\label{eq:project}
 \|(\bV^0_{:,J})^\op(\bA^*(\bu_A)-\bA^0)/\sqrt m\|^2
 \tok (j+m^{1/4})L/\sqrt m+(j+m^{1/4})^2/m+jL^4/m .
\end{equation}
Given $\bU^0,\bV_{\rm sh}^0$, integrating across jumps gives mean code change $\rho a+\mathcal{O}(a^2)$ for a readout shift $a$. Uniformly, $m^{-1}(\bV^0_{:,l})^\op\Hf_g^0=\tO(m^{-1/2})$. Deleting column $l$ inside the activation centers the product. Restoration costs $\tO(m^{-1/2})$ in mean by the interval bound, and rows concentrate independently given $\bU^0$. Contracting with the $\ell_1$ budget and adding $\mathcal{O}(L^2/\sqrt m)$ for the quadratic remainder bounds each projected mean by $\tO((L+L^2)/\sqrt m)$.

For a unit vector $\bv$ on $J$ put $\bw=\bV^0_{:,J}\bv$. On $T=\{i:|w_i|>\log^2m\}$, \eqref{eq:submat} gives $|T|\log^4m\le C_0(|T|+j)\log m$, so $|T|\tok j$ and $\sum_T|w_i|\tok j$ by Cauchy--Schwarz. Discarding $T$ costs $\tO(j/\sqrt m)$. For each output column the remaining normalized centered terms are conditionally independent, bounded by $\tO(m^{-1/2})$ with total variance $\mathcal{O}(L/\sqrt m)$ since $\|\bw\|^2=\mathcal{O}(m)$ and readout changes have probability $\mathcal{O}(L/\sqrt m)$. Apply Bernstein on a $1/4$-net over all supports, columns and approximations, of log size $\tO(j+m^{1/4})$. Restore $T$ before extending from the net, then include the mean and square to get \eqref{eq:project}.
\end{proof}

\begin{lemma}[Disagreement count]
The maximum number of disagreeing rows satisfies
\begin{equation}\label{eq:feedback}
 k\tok k_0,\qquad k_0=m^{1/4}L^{3/2}.
\end{equation}
\end{lemma}
\begin{proof}
Take the $k\ge1$ disagreeing rows at a maximizing endpoint as $J$. At every earlier endpoint $(\bB-\bB^0)_{J,:}$ comprises the projection in \eqref{eq:project}, a middle-code term of entrywise size $\tO(L/\sqrt m)$ by column degrees, and $(\bV^0_{:,J})^\op(\bA-\bA^*)/\sqrt m$ of squared norm $\tO((D_A+k)D_A/m)$ by \eqref{eq:submat} and \eqref{eq:read}. All bounds hold on every support. Sum against moment increments of total norm $\le L$ on candidate first coordinates, where masks stay one. Each disagreement requires such a coordinate. The first-shadow error scaled by $\sqrt m$ thus has squared norm at most
\[
 \tO\left(L^2\left[\frac{(k+m^{1/4})L}{\sqrt m}
 +\frac{(k+m^{1/4})^2+kL^4+(D_A+k)D_A}{m}\right]\right).
\]
Above a polylogarithmic cutoff on $k$, Gaussian mesh counts on $md$ entries put at most $k/2$ rows within $k/(m\log^b m)$ of a predicted crossing, choosing $b$ and the cutoff to dominate $d$ and mesh log size. Each remaining discrepancy costs at least $k^2/(m\log^{2b}m)$ in squared scaled error. Substitution using $LD_0\le m^{3/8}L$ gives
\[
 k^3\tok\sqrt m(k+m^{1/4})L^3+(k+m^{1/4})^2L^2+kL^6+m^{3/4}L^4+k^2L^4 .
\]
Each term has degree at most two in $k$ and is $\mathcal{O}(k_0^3)$ at $k_0$ since $L^4\le k_0$. Divide by $k^2$ for $k\ge k_0$ to obtain \eqref{eq:feedback}.
\end{proof}
\subsection{From the row count to the signed response}
For nonzero $g$ consider $\Xf'=\Xf^*+\bv$ in $\operatorname{supp}(\xi_g)^m$, with $\Xf^*=\Xf_g^*(\bM)$ and $\bv$ supported on $\tO(k_0)$ positions of $\mathcal J$, allowing the log factor in \eqref{eq:feedback}. Every attainable code, including ties, is covered. Conditioning as in \eqref{eq:local} reveals $\bs$ of \eqref{eq:pre} and $\bs'=\bV^0\bv$ for each candidate. After reset, $\Xf^*$ uses $\bB^0$ only on $\mathcal J$ and middle changes use only $\mathcal I$. The log count for $\bs$ is $\tO(m^{1/8})$ by the middle dictionary and first pattern count. Listing positions and values of $\bv$ adds $\tO(k_0)$.

\paragraph{Uncertain middle entries.}
Mark predicted middle shadows within $\tO(\delta_V/m)$ of a threshold. Given $\bA_{\rm sh}^0,\bU^0$, Gaussian counts give $\tO(m\delta_V+m^{1/8})$ marks uniformly over the dictionary. Marks lie in $\mathcal I$, revealing their row counts $n_i$. By column degrees, $\mathcal E=\mathcal A_{\rm out}\cup\{i:(i,j)\in\mathcal I\text{ for some }j\in\mathcal J\}$ has size $\tok\sqrt mL^3$. Outside $\mathcal E$ both factors $\bA_{i,:},(\Xf_g)_j$ of each candidate update stayed fixed, so only marks can disagree and $(\bV^*-\bV^0)\bv$ vanishes. For $\Xf'=\Xf_g$ the unnormalized shift thus differs from $\bs+\bs'$ by at most $2W_{\max}^2 n_i$. For $n_i>0$ the conditional crossing probability around a shifted threshold is $\tO(n_i/\sqrt m)$. Independent row counts over all candidates give normalized error $\tO(\sum_i n_i/m+(k_0+m^{1/8})/\sqrt m)$.

On $\mathcal E$ all shifts are $\tO(k_0)$ by \eqref{eq:pre}, \eqref{eq:feedback} and row degrees. Counting initial preactivations within this tolerance via \eqref{eq:local} gives $\tO(1+L^3k_0)$ possible crossings. This count also covers products of readout and second-code changes since $\mathcal A_{\rm out}\subseteq\mathcal E$. Replacing the readout via \eqref{eq:read} gives
\begin{align}
 \bff_g-\bff_g^0
 &=\frac{(\bA^*(\bu_A)-\bA^0)^\op\Hf_g^0}{\sqrt m}
 +\frac{(\bA^0)^\op}{\sqrt m}
 \left[Q\left(\frac{\bV^0\Xf_g^0+\bs+\bs'}{\sqrt m}\right)-\Hf_g^0\right]
 +\tO\left(\delta_V+\frac{D_A+L^3k_0}{\sqrt m}\right).\label{eq:replace}
\end{align}
All conditional union bounds precede path selection and intersection with the path events.

\begin{lemma}[Conditional means at lattice atoms]
For each $\bw=\bzero,\bs,\bs+\bs'$ the lifted endpoint $\bY_i+\ba_i+n(w_i)$ lies on a common translate $\boldsymbol\vartheta+\mathbb Z^r$ across rows because product residues depend only on first codes. At the last endpoint $\bV^*\Xf^*$ and $\bV^0(\Xf'-\Xf^*)$ together give the residue of $\Xf'$. Put $\bupsilon_i=(\ba_i+n(w_i))/\sqrt m$, of norm $\tO(k_0/\sqrt m)$ by \eqref{eq:pre} and sparsity. For $Q_{\bell}(y)=Q(\bell^\op y)$,
\begin{equation}\label{eq:quad}
 \E_* Q_{\bell}(\bY_i/\sqrt m+\bupsilon_i)
 =\int Q_{\bell}(y)\phi_{\bSigma_i}(y-\bupsilon_i)\,dy
      +D_m(\boldsymbol\vartheta)+\tO(k_0/m),
\end{equation}
where the common quadrature term is independent of the row.
\end{lemma}
\begin{proof}
Let $D_m$ equal the sum of $Q_{\bell}\phi_{\bSigma}$ on the translate scaled by $m^{-1/2}$ with volume $m^{-r/2}$ per site, minus its integral. Summing the local remainder on a normalized ball of radius $\log^b m$ costs $\tO(m^{-1})$ with negligible tails for large $b$. For $Q_{\bell}a$, cells touching threshold planes or the boundary have total volume $\tO(m^{-1/2})$, and the gradient controls the rest. Thus the quadrature error is $\tO(m^{-1/2})$ times $\sup(|a|+\|\nabla a\|)$ on a unit enlargement, giving $\sup|D_m|\tok m^{-1/2}$. For $a=\phi_{\bSigma_i}(\cdot-\bupsilon_i)-\phi_{\bSigma}$, differentiation in Gaussian parameters bounds the supremum by $\tO(\|\bupsilon_i\|+\|\bSigma_i-\bSigma\|_{\rm op})$ since inverse covariances stay polylogarithmic on the segment. The estimate proves \eqref{eq:quad} as $L^2\le k_0$. The common term costs $\tO(m^{-1/2})$ after readout since $\|(\bA^0)^\op\one/\sqrt m\|\tok1$.

The projected Gaussian has mean $\bell^\op\bupsilon_i$ and variance $\bell^\op\bSigma_i\bell$. At zero mean the average has first derivative $\chi_g+\tO(m^{-1/2}L^2)$ by \eqref{eq:local} and second derivative zero by symmetry. Differentiating densities at jumps bounds the third derivative by a polylogarithm. Subtract the initial endpoint and apply the readout. The second term in \eqref{eq:replace} has conditional mean $\chi_g(\bA^0)^\op\bs/m+\tO((k_0+k_0L^2)/\sqrt m+k_0^3/m)$ since $(\bA^0)^\op\bs'/m=(\bB^0)^\op\bv/\sqrt m$ costs $\tO(k_0/\sqrt m)$ on the revealed columns.
\end{proof}
\paragraph{Two fluctuations.}
Compare $\bs$ with zero, then $\bs+\bs^\prime$ with $\bs$. Only the lower-variance difference uses the larger family of sparse corrections. For $\bs$, normalized row terms are $\mathcal{O}(m^{-1/2})$ with total variance $\tO(D_0/\sqrt m)$ by the interval estimate. Log count $\tO(m^{1/8})$ costs $\tO(m^{-1/16}\sqrt L+m^{-3/8})$. For $\bs'$,
$\sum_i|s'_i|\le\sqrt m\|\bV^0_{:,\mathcal J}\|_{\rm op}\|\bv\|\tok m\sqrt{k_0}$.
Crossing probabilities $\tO((1+|s'_i|)/\sqrt m)$ at shifted cuts give normalized variance sum $\tO(\sqrt{k_0/m})$. Log count $\tO(k_0)$ then costs $\tO((k_0^3/m)^{1/4}+k_0/\sqrt m)$. The restricted matrix and size tests are revealed, so candidates violating the deterministic bounds can be excluded before concentration.

\begin{lemma}[Initial moments]
The needed moment estimates, simultaneous entrywise, are
\begin{align}
 (\Xf_g^0)^\op \Xf_j^0/m&=\Gamma_{gj}+\tO(m^{-1/2}),&
 (\Hf_g^0)^\op \Hf_j^0/m&=\Lambda_{gj}+\tO(m^{-1/8}),\nonumber\\
 (\bA^0)^\op \bA^0/m&=\nu \bI+\tO(m^{-1/2}),&
 (\bB^0)^\op \bB^0/m&=\nu^2 \bI+\tO(m^{-1/2}).\label{eq:moms}
\end{align}
\end{lemma}
\begin{proof}
Bounded-sum concentration gives the first and third estimates. Given $\bA^0$, rows of $\bB^0$ are independent with second moments $\nu(\bA^0)^\op \bA^0/m$ and subgaussian tails. Truncate at $\log m$ at superpolynomially small cost and concentrate products for the fourth.

For the second, concentrate across independent middle rows given $\bU^0$. Omit zero cells, which are exact. To evaluate the conditional mean, convolve each staircase with a smooth probability density scaled to $[-w,w]$, $w=m^{-1/8}$. The interval bound gives error $\tO(w+m^{-1/2})$. Replace each independent column contribution to the preactivation pair by a Gaussian matching its covariance. The Taylor terms of the smoothed product $f$ cancel through degree two, leaving $\mathcal{O}(m^{-1/2}w^{-3})$ by summing third absolute moments. For independent centered Gaussians $\bZ_1,\bZ_2$ with empirical and limiting covariances $\bC_1,\bC_2$, differentiate the expectation at $\sqrt t\bZ_1+\sqrt{1-t}\bZ_2$. Integration by parts in standard normal coordinates using $\varphi_1'(x)=-x\varphi_1(x)$ gives $\tfrac12\sum_{ij}(\bC_1-\bC_2)_{ij}\E[\partial_{ij}f]$. Integrating costs $\tO(m^{-1/2}w^{-2})$ even for singular pairs. Removing the convolution costs $\tO(w)$ by the marginal Gaussian densities, proving \eqref{eq:moms}. Integrating out the readout codes and using bounded hidden codes on the failure event gives unconditional initial logit covariance $\nu\bLambda+\tO(m^{-1/8})$ entrywise.
\end{proof}
\paragraph{Readout, middle and first-layer contributions.}

The product $(\bV^*-\bV^0)(\Xf_g^*-\Xf_g^0)$ in $\bs$ costs $\tO(|\mathcal J|L/m)$ after multiplication by $(\bA^0)^\op/m$, by column degrees. For a bounded measurable function $\psi$ and standard normal $\bZ$, translating the Gaussian density gives
\[
 \E[\psi(\bZ+\by)-\psi(\bZ)]=\E[\bZ\psi(\bZ)]^\op \by+\mathcal{O}(\|\psi\|_\infty\|\by\|^2).
\]
The integrated absolute second directional derivative in direction $\bv$ of unit length equals $\E|(\bv^\op \bZ)^2-1|$. In one dimension the coefficient for $Q$ equals $\rho$ by integration over its cells. For fixed dictionary and moment values, integrate each unreset prediction over its own independent shadow block with the other two fixed. The three conditional means are
\begin{align*}
 \E_{\bA_{\rm sh}^0}\frac{(\bA^*-\bA^0)^\op \Hf_g^0}{\sqrt m}
 &=\rho\sum_j \frac{(\Hf_g^0)^\op \Hf_j^0}{m}(\bu_A)_j+\tO(L^2/\sqrt m),\\
 \E_{\bV_{\rm sh}^0}\frac{(\bA^0)^\op(\bV^*-\bV^0)\Xf_g^0}{m}
 &=\rho\frac{(\bA^0)^\op \bA^0}{m}\sum_j\frac{(\Xf_g^0)^\op \Xf_j^0}{m}(\bu_V)_j
     +\tO(L^2/m),\\
 \E_{\bU^0}\frac{(\bB^0)^\op(\Xf_g^*-\Xf_g^0)}{\sqrt m}
 &=\frac{(\bB^0)^\op \bB^0}{m}\bM^\op \bsens{g}+\tO(L^2/\sqrt m).
\end{align*}
The last line uses $\by=\bM(\bB^0_{i,:})^\op/\sqrt m$ rowwise. In the first and third lines independent row terms are $\tO(m^{-1/2})$, nonzero with probability $\tO(L/\sqrt m)$ by Gaussian counts. The middle line has independent entries of size $\mathcal{O}(m^{-1})$ and probability $\mathcal{O}(L/m)$. Bernstein therefore costs $\tO(m^{-1/8}\sqrt L+m^{-1/4})$ on the readout dictionary, $\tO(m^{-7/16}\sqrt L+m^{-7/8})$ on the middle dictionary and $\tO(m^{-1/4}\sqrt L)$ on the first mesh. Leaving the mesh costs $\tO(m^{-1/2})$. Resets agree on the common event. Substituting \eqref{eq:moms} costs $\tO(m^{-1/8}L)$, and replacing dictionary averages by actual signals costs $\tO(\delta_A+\delta_V)$ by the $\bLambda,\Gamma$ tests.

Multiply the last two means by $\chi_g$ from \eqref{eq:quad}. Since $L^3 k_0/\sqrt m=k_0^3/m=m^{-1/4}L^{9/2}\le1$ and $k_0L^2/\sqrt m\le k_0^3/m$, all errors are $\tO((k_0^3/m)^{1/4})$ for $1\le L\le m^{1/18}$. Combining the estimates proves \eqref{eq:resp}.

\subsection{Relative accuracy for fixed data}\label{app:longresp}
\begin{proof}[Proof of Theorem~\ref{thm:long}(i)]
Allow Frobenius variation in \eqref{eq:budget}. Nonnegative increments cost a fixed multiple of $\one^\op\bu$ by the proof of \cref{response}. Round budgets up on a geometric grid including $m^{1/18}$ and allow this multiple at the upper end. Use \cref{thm:resp} through $m^{1/18}$. Above this cutoff put
$\vartheta=L/\sqrt m$, $k_0=m\vartheta^{3/2}$. The target $L\vartheta^{1/8}$ exceeds one. All tests together cost $\mathcal{O}(m^{-8})$ failure per budget. Choose $\beta_1$ last so each log factor below times its positive power of $\vartheta$ vanishes.

\paragraph{Predicted codes.}
Use \eqref{star} at the exact $\pdrv{},\bM$. Fixed dimensions give polynomially many hyperplane patterns. For concentration over each array's own shadows use deterministic $m^{-5}$ meshes in both arguments. Given the other two blocks, independent Gaussian offsets put $\tO(nw+1)$ of the $n$ predicted shadows within $w$ of any threshold uniformly, by doubling widths from $m^{-4}$ and allowing $\mathcal{O}(m^{-5})$ mesh error. Leaving the mesh changes $\tO(1)$ entries. Keep $\mathcal I$ and $\mathcal N=\mathcal A_{\rm out}$, $|\mathcal N|\tok m\vartheta$. Redefine $\mathcal J$ by initial first-shadow distance $\le\lambda_0\vartheta$ from a threshold, with $\lambda_0$ a sufficiently large power of $\log m$. Then $|\mathcal J|\tok m\vartheta$ and predicted first shifts are $\le\lambda_0\vartheta/2$ since $\|\bB^0\|_\infty\tok1$.

\paragraph{Feedback.}
On a prefix let $k$ count rows with any $\Xf_g\ne\Xf_g^*$ and $X$ count rows in $\mathcal N$ with any $\Hf_g\ne\Hf_g^0$, each maximized over endpoints. Row deletion as in \eqref{eq:pre} gives $\bV^0(\Xf_g^*-\Xf_g^0)/\sqrt m=\tO(\sqrt\vartheta)$ entrywise, costing $\tO(\sqrt{|\mathcal J|})$ before restoration and $\tO(L)$ on restoration in unnormalized units. Middle changes cost $\tO(\vartheta)$ by degrees. By \eqref{eq:submat} on all supports the remaining shift on $\mathcal N$ has squared norm $\tok(|\mathcal N|+k)k/m$. Given $\bU^0,\bA_{\rm sh}^0$, $\mathcal N$ is fixed independently of $\bV^0$, so $\tO(|\mathcal N|w+1)$ initial preactivations there lie within $w\ge m^{-1/2}$ of a threshold by \eqref{eq:local}. For $k\le|\mathcal N|$ count within $\tO(a)$ for $a=\max\{\sqrt\vartheta,(k/m)^{1/3}\}$, then bound shifts exceeding $a$ by squared norm over $a^2$. Thus
$X\tok k_0+\vartheta m^{2/3}k^{1/3}\lesssim k_0+k$ by the weighted arithmetic--geometric mean inequality. Otherwise $X\le k$.

Let $D_A'$ be the maximum count of rows with $\bA\ne\bA^*$. Summing readout increments on the potentially crossing coordinates of $\mathcal N$, where the mask stays one, gives total absolute shadow error $\mathcal{O}(\vartheta X)$. Outside $\mathcal N$ neither code moves. Minimizing $\tO(mw+1)+\mathcal{O}(\vartheta X/w)$ yields $(D_A')^2\tok1+m\vartheta X$. Simultaneously for every $j$-element set $J$,
\begin{equation}\label{eq:longB}
 \sup_{\rm prefix}\|(\bB-\bB^0)_{J,:}\|_F^2
 \tok (j+1)\vartheta+j^2/m+(D_A')^2/m .
\end{equation}
Indeed $(\bV-\bV^0)^\op\bA/\sqrt m$ costs $\tO(j\vartheta^2)$ in squared norm by degrees and $(\bV^0)^\op(\bA-\bA^*)/\sqrt m$ costs $\tO((j+D_A')D_A'/m)$ by \eqref{eq:submat}. For $\bA^*-\bA^0$ repeat \eqref{eq:project} with mesh log size $\mathcal{O}(\log m)$, variance $\mathcal{O}(\vartheta)$ and the same truncation. The conditional row mean is $\mathcal{O}(\vartheta)$ and depends only on the finite pattern $\tau=(t^0_{g,i})_g$. Deleting column $l$ in every cell as in \eqref{eq:project} gives $|\sum_i V^0_{il}\one_{\{(t^0_{g,i})_g=\tau\}}|\tok\sqrt m$. Hence the projected mean costs $\tO(j\vartheta^2)$. The constants and log powers in \eqref{eq:longB} are independent of $\lambda_0$.

Put $r_l=m^{-1/2}\sum_t\|(\bB_t-\bB^0)_{l,:}\|\,\|\Delta\bM_t\|_F$. Minkowski bounds $\sum_{l\in J}r_l^2$ by $\vartheta^2$ times \eqref{eq:longB}. Total movement is at most the mask bound times $(\lambda_0\vartheta/2+r_l)$. For $r_l$ below a small constant, every coordinate that can change stays where the mask equals one, so disagreement requires predicted distance $\le r_l$. Each row outside $\mathcal J$ ever changing a first code thus requires $r_l\ge\lambda_0\vartheta/2$. Take these rows as $J=\mathcal E$. Using $j^2/m\le j$ and choosing $\lambda_0$ large absorbs the $j$ terms, giving $|\mathcal E|\tok1+\vartheta(k_0+k)$ and $k\le|\mathcal J|+|\mathcal E|\tok m\vartheta$. On a maximizing disagreement set the mesh count forces $\sum r_l^2\gtrsim_* k^3/m^2$ above a polylogarithmic cutoff as in \eqref{eq:feedback}. Hence $k^3\tok m^2\vartheta^3(k+k_0)$, giving
$k+X\tok k_0$, $D_A'\tok m\vartheta^{5/4}$ and $|\mathcal E|\tok1+m\vartheta^{5/2}$.

\paragraph{Conditioning with extra columns.}
Replacing the readout increment by $(\bA^*-\bA^0)^\op\Hf_g^0/\sqrt m$ costs $\mathcal{O}((D_A'+X)/\sqrt m)$. For the remaining term use $\bs,\bs'$ from \eqref{eq:replace}, with $\bv=\Xf_g-\Xf_g^*$ supported on $\mathcal J\cup\mathcal E$. Reveal as in \eqref{eq:local} with the new $\mathcal J$ and reset predicted changes outside candidate sets. The base shift $\bs$ has polynomially many revealed patterns. For the correction reveal each possible extra column set $\mathcal E$ in turn and enumerate sparse $\bv$, adding $\tO(k_0)$ to the log count. Apply conditional bounds for each fixed set before path selection. Removing $\tO(m\vartheta)$ summands per row changes covariance by $\tO(\vartheta)$ and keeps positive type frequencies bounded below. Thus the Fourier proof of \eqref{eq:local} applies. For arbitrary centers sum on the hidden ball of radius $\sqrt m\log m$ as in \eqref{eq:quad}, moving only the threshold planes. The uniform quadrature error $\tO(m^{-1/2})$ costs $\tO(1)$ after readout.

Outside $\mathcal N$ the unnormalized shift differs from $\bs+\bs'$ by $\mathcal{O}(n_i)$ where $n_i$ counts $\mathcal I$ entries in columns $\mathcal J\cup\mathcal E$ of row $i$. All other candidate updates retain both factors. For $n_i>0$ a discrepancy requires an interval hit of conditional probability $\tO(n_i/\sqrt m)$. Since $\sum n_i\tok m\vartheta L$, Bernstein over the list costs $\tO(\vartheta L+k_0/\sqrt m)$ after normalization. On $\mathcal N$ both actual and proposed changes cost $\tO(k_0/\sqrt m)$ by the bound for $X$, which extends to proposed shifts by the same sparse norm estimate.

At each endpoint $0,\bs,\bs+\bs'$ write the normalized revealed scalar sum as $a_i+c_i$. Columns $\mathcal J$, entries $\mathcal I$ and the predicted shift give $\max|a_i|\tok\sqrt\vartheta$ by concentration given $\bU^0$ on $\mathcal J$ and row deletion. Extra columns and $\bs'$ give $\sum c_i^2\tok k_0$ by \eqref{eq:submat}, subtracting overlaps with $\mathcal I$ at cost $\tO(m\vartheta^2)$. By oddness the Gaussian code mean at $z=a_i+c_i$ is $\chi_g z+\mathcal{O}(\min(|z|^3,|z|))+\tO(\vartheta|z|)$. Since $\min(|z|^3,|z|)\lesssim |a_i|^3+c_i^2$, all remainders sum to $\tO(k_0)$. The linear correction $(\bB^0)^\op\bv/\sqrt m$ costs $\tO(k_0/\sqrt m)$. Concentrate the base without extra columns at cost $\tO(1)$, then the difference with extra columns. As above, variance sum $\tO(\sqrt{k_0/m})$ gives cost $\tO((k_0^3/m)^{1/4}+k_0/\sqrt m)$.

Finally the product of middle and first changes costs $\tO(|\mathcal J|L/m)$. Apply the three Gaussian translations following \eqref{eq:moms} on the deterministic meshes. Bernstein costs $\tO(1)$ for polynomially many tests with bounded variance. Moment and translation errors cost $\tO(Lm^{-1/8}+L\vartheta)$. Inserting the three means yields \eqref{eq:resp}, since every cost is $\tO(L\vartheta^{1/8})$.
\end{proof}

\section{From the logit response to the loss and competitor laws}\label{sec:rate}
\paragraph{Existence and uniqueness.}
For $0<\theta<2\lambda/\|\hat{\bD}\bP\|_{\rm op}^2$ the map $\bz\mapsto[\bz-\theta\hat{\bD}(\bP\bz-\one)]_+$ contracts. Expanding squared distances gives a factor at most $1-2\theta\lambda+\theta^2\|\hat{\bD}\bP\|_{\rm op}^2<1$ before projection, and taking positive parts cannot increase distances. By contraction there is a unique fixed point. Its coordinate conditions are exactly \eqref{lcp} since positive scaling preserves signs and zeros. Zero is infeasible, so $\cK>0$. For symmetric $\bP$, testing its eigenvectors against $\hat{\bD}\bP$ gives $\bP\succ0$. Then $\bq$ uniquely minimizes $\bz^\op\bP\bz/2-\one^\op\bz$ on $\bz\ge\bzero$ since the gap equals $\br^\op\bz+(\bz-\bq)^\op\bP(\bz-\bq)/2$.

\begin{proof}[Proof of \cref{main}]
Normalize $\min_i s_i\ge1$ as in Section~\ref{sec:law}. Set $s_{\max}=\max_i s_i$, $\lambda=\lambda_{\min}(\sym(\hat{\bD}\bP))>0$, $\mathfrak a_i(\bz)=\sum_{c\ne y_i}e^{-z_{ic}}$, and
\[
 F(\bz)=\sum_i\pi_i\log(1+\mathfrak a_i),\quad
 F_{\bD}(\bz)=\sum_i s_i\pi_i\log(1+\mathfrak a_i),\quad
 \bw=-\nabla F,\quad w_{ic}=\pi_i e^{-z_{ic}}/(1+\mathfrak a_i).
\]
Then $F\le F_{\bD}\le s_{\max}F$ and $-\nabla F_{\bD}=\hat{\bD}\bw$. Write $T=T_k$, $\eta=\eta_k$ and $+$ for the next step. Taking contrasts in \eqref{linear} gives predicted margins $\bz$ and observed margins $\bmu$ for $\one^\op\bu\le L=m^\gamma$,
\begin{equation}\label{rec}
\begin{aligned}
 \bz&=\bmu^0+\bP\bu,& \bmu&=\bz+\be,& \|\be\|_\infty&\le\eps=\mathcal{O}(E_m(\log m)^{\beta_1}),\\
 \widetilde{\bw}&=\bw(\bz+\be),& \bu_+&=\bu+\eta\widetilde{\bw},& \bz_+&=\bz+\eta\bP\widetilde{\bw}.
\end{aligned}
\end{equation}
Conditional on the hidden codes, each initial margin is a sum of $2m$ independent centered terms of size at most $W_{\max}^2/\sqrt m$. Hoeffding's inequality \citep[Section~2.2]{vershynin2018} and a union bound over the $N(C-1)$ comparisons give \eqref{eq:init-margin}. Put $B_0=2W_{\max}^2\sqrt{\log(4N(C-1)/\afail)}$, so that $\PP(\|\bmu^0\|_\infty>B_0)\le\afail/2$.

\subsection{Entry at arbitrary bounded step sizes}\label{app:entry}
\paragraph{Local descent.}
Numerator and denominator perturbations give $e^{-2\eps}\le\tilde w_\alpha/w_\alpha(\bz)\le e^{2\eps}$. Thus
$\bw^\op\hat{\bD}\bP\widetilde{\bw}\ge(\lambda-\|\hat{\bD}\bP\|_{\rm op}(e^{2\eps}-1))\|\bw\|^2\ge(3\lambda/4)\|\bw\|^2$
for large $m$. The $i$th Hessian block of $F_{\bD}$ is $s_i\pi_i(\diag(\btheta_i)-\btheta_i\btheta_i^\op)$ with $\theta_{ic}=w_{ic}/\pi_i$. The covariance trace gives $\|\nabla^2F_{\bD}\|_{\rm op}\le\sum_i s_i\pi_i\mathfrak a_i/(1+\mathfrak a_i)\le\min(s_{\max},F_{\bD})$, and $\|\bw\|_1\le\min(1,F)$. Along the step of length $\le\bar\eta\|\bP\|_{\rm op}$, each $\mathfrak a_i$ and hence, by concavity, $F_{\bD}$ grow by a factor at most $\exp(\bar\eta\|\bP\|_{\rm op})$. The Taylor remainder is at most $C_0\eta^2F_{\bD}\|\bw\|^2$. Choosing $\tau_0>0$ with $C_0\bar\eta\tau_0\le\lambda/4$ gives
\begin{equation}\label{descent}
 F_{\bD}(\bz)\le\tau_0\quad\Longrightarrow\quad
 F_{\bD}(\bz_+)\le F_{\bD}(\bz)-(\lambda/2)\eta\|\bw(\bz)\|^2 .
\end{equation}

\paragraph{Uniform entry.}
The signal rate $\widetilde{\bw}$ lies in $\mathcal W=\{\bv\ge\bzero:\sum_{c\ne y_i}v_{ic}\le\pi_i\ \forall i\}$. For $\Psi_{\bD}(\bx)=\max_{\bv\in\mathcal W}-\bv^\op\hat{\bD}\bP\bx$,
\begin{equation}\label{supportgap}
 0\le\Psi_{\bD}(\bu)+\widetilde{\bw}^\op\hat{\bD}\bP\bu
 \le s_{\max}(\log C+2\|\bmu^0+\be\|_\infty).
\end{equation}
Indeed, on scores $0,-\mu_{ic}$ the gap between the maximum and softmax mean is bounded by the entropy, at most $\log C$. Replacing $\bmu$ by $\bP\bu$ changes each value by at most $\|\bmu^0+\be\|_\infty$ at fixed weights. Sum with weights $s_i\pi_i$, assigning unused mass to zero.

Since $\|\bu_k\|_1\le S_k$, \eqref{rec} holds through $S_k\le L$. If entry were unbounded in cumulative time, take prefixes of lengths $\mathfrak t_n=S_{k_n}\le m_n^\gamma$ tending to infinity with $F_{\bD}(\bz_j)>\tau_0$ for $j<k_n$. Allow all schedules $0\le\eta_j\le\bar\eta$, initializations $\|\bmu^0\|_\infty\le B_0$ and errors $\sup_{j<k_n}\|\be_j\|_\infty\le1$. Interpolate $\bu^{(n)}$ linearly in cumulative time, omitting zero steps. The curves $\bx_n(t)=\bu^{(n)}(\mathfrak t_n t)/\mathfrak t_n$ on $[0,1]$ start at zero and are $1$-Lipschitz. By Arzelà--Ascoli \citep[Thm.~7.25]{rudin1976}, a subsequence converges uniformly to $\bx$. At each step some $\log(1+\mathfrak a_i)>\tau_0/s_{\max}$, so $\|\widetilde{\bw}\|_1\ge e^{-2}\min_i\pi_i(1-e^{-\tau_0/s_{\max}})>0$. Nonnegative slopes give the same lower bound on $\|\bx(1)\|_1$.

By homogeneity, Lipschitz continuity and segment lengths $\le\bar\eta/\mathfrak t_n$, \eqref{supportgap} gives
$0\le\Psi_{\bD}(\bx_n(t))+\bx_n'(t)^\op\hat{\bD}\bP\bx_n(t)\le C_0/\mathfrak t_n$
inside segments. Average over $[t,t+\ell]$, freezing $\bx_n$ at $t$ at cost $\mathcal{O}(\ell)$. Average slopes lie in the closed convex set $\mathcal W$. Letting $n\rightarrow\infty$ then $\ell\rightarrow0$ makes $\bx'(t)$ a maximizer wherever defined. Both $\bx$ and $\Psi_{\bD}\circ\bx$ are Lipschitz, hence differentiable almost everywhere and absolutely continuous \citep[Chap.~3, Thm.~3.11]{stein2005}. At a common differentiability point $t$, $\Psi_{\bD}(\bx(s))+\bx'(t)^\op\hat{\bD}\bP\bx(s)$ attains its minimum zero at $s=t$, so
$(\Psi_{\bD}\circ\bx)'(t)=-\bx'(t)^\op\hat{\bD}\bP\bx'(t)\le-\lambda\|\bx'(t)\|^2$.
Since $\Psi_{\bD}\ge0$ starts at zero, integration forces $\bx\equiv\bzero$, a contradiction. Thus entry occurs by a fixed cumulative time if reached. For large $m$, even a crossing step of size $\bar\eta$ fits within $L$.

\paragraph{Closing the budget.}
After entry $\mathfrak a_i\le \exp(\tau_0/(s_i\pi_i))-1$. Hence $\|\bw\|_1=\sum_i\pi_i\mathfrak a_i/(1+\mathfrak a_i)\asymp F\asymp F_{\bD}$. By \eqref{descent} the decrease is at least $c_0\eta F_{\bD}^2$, so $1/F_{\bD}$ gains at least $c_0\eta$. On the bounded prefix $\|\bu_k\|_1\le S_k$ controls $\bz$. Thus
\begin{equation}\label{close}
 F(\bz)\le C_0/T,\qquad \Lip=F(\bz+\be)\le e^\eps F(\bz),\qquad
 \|\bu\|_1\le C_0(1+\log T).
\end{equation}
The last two bounds use concavity and $\eta\|\widetilde{\bw}\|_1\le\eta\Lip$ with $\sum_{t<k}\eta_t/T_t\le(1+\bar\eta)\log T_k$. These estimates apply within budget even for $S_k>L$. If $\log T_k\le h_m=o(L)$ a first crossing would add at most $\bar\eta$ to $o(L)$, a contradiction.

\subsection{The full complementarity vector}
Put $\tilde d_{ic}=T\pi_i e^{-z_{ic}}$ and $h=\eta/T$. By \eqref{close}, $\mathfrak a_i\le\exp(C_0/(\pi_iT))-1=\mathcal{O}(T^{-1})$, so $\widetilde{\bd}$ is bounded. Thus $d^\obs_{ic}=\tilde d_{ic}e^{-e_{ic}}=\tilde d_{ic}+\mathcal{O}(\eps)$ and $T\tilde w_{ic}=d^\obs_{ic}/(1+\mathfrak a_i(\bz+\be))=\tilde d_{ic}+\mathcal{O}(\eps+T^{-1})$. Expanding the loss and $\log(1+h)$ in \eqref{rec} gives
\begin{equation}\label{time}
 T\Lip=\one^\op\widetilde{\bd}+\mathcal{O}(\eps+T^{-1}),\qquad
 \Delta\log\widetilde{\bd}
 =h(\one-\bP\widetilde{\bd})+\mathcal{O}(h(\eps+T^{-1})).
\end{equation}

\paragraph{Weighted entropy.}
For $\hat s_{\alpha\alpha}=(\hat{\bD})_{\alpha\alpha}$, $\mathcal A=\{\alpha:q_\alpha>0\}$, $\mathcal Z=\mathcal A^c$ and $\by=\widetilde{\bd}-\bq$, define
\[
 V_{\bq}=\sum_{\alpha\in\mathcal A}\hat s_{\alpha\alpha}
 (\tilde d_\alpha-q_\alpha-q_\alpha\log(\tilde d_\alpha/q_\alpha))
 +\sum_{\alpha\in\mathcal Z}\hat s_{\alpha\alpha}\tilde d_\alpha .
\]
In log coordinates its gradient is $\hat{\bD}\by$ and Hessian $\hat{\bD}\diag(\widetilde{\bd})$, bounded between endpoints. Since $\bq^\op\hat{\bD}\br=0$, $\by^\op\hat{\bD}(\one-\bP\widetilde{\bd})=-\by^\op\hat{\bD}\bP\by-\widetilde{\bd}^\op\hat{\bD}\br$. Taylor expansion along \eqref{time}, absorbing the linear error by Young's inequality and using $h^2=\mathcal{O}(h/T)$, gives
\begin{equation}\label{entropy}
 \Delta V_{\bq}\le h[-(\lambda/2)\|\by\|^2-\widetilde{\bd}^\op\hat{\bD}\br+C_0(\eps^2+T^{-1})].
\end{equation}
Outside a small fixed ball about $\bq$ the drift is nonpositive for large $T$ and small $\eps$. Inside, active coordinates stay away from zero, bounding the potential and its upward increment. Margins on the bounded prefix are bounded by \eqref{rec}. Thus $V_{\bq}\le M_*$ uniformly, so logarithmic divergence excludes zero on all active coordinates. Their summands vanish to second order at $\bq$ with second derivatives $\hat s_{\alpha\alpha}q_\alpha/\tilde d_\alpha^2\asymp1$. Hence $V_{\bq}\asymp\|\by_{\mathcal A}\|^2+\|\widetilde{\bd}_{\mathcal Z}\|_1$ and $\|\by\|^2\ge c_0V_{\bq}^2$ by boundedness and fixed dimension.

\paragraph{Comparison.}
Write $\ell=1+\log T$. We have
\begin{equation}\label{potential}
 V_{\bq}\le C_0\mathcal E(T),\qquad\mathcal E(T)=\eps+1/\ell .
\end{equation}
For $b_*(T)=a_0\mathcal E(T)$, $T_+=T(1+h)$ gives $\Delta b_*\ge-a_0h/\ell^2$. Since $\ell^2/T\le4/\exp(1)$, large $a_0$ ensures $-c_0b_*^2+C_0(\eps^2+T^{-1})\le-a_0/\ell^2$. Thus the upper map $v\mapsto v-c_0hv^2+C_0h(\eps^2+T^{-1})$ in \eqref{entropy} sends $b_*(T)$ below $b_*(T_+)$. Choose large $T_*$ and $a_0\ge M_*(1+\log(T_*+\bar\eta))$ of order $1+\log T_*$ to cover the prefix through first crossing. Then $2c_0\bar\eta b_*(T_*)/T_*<1$ for $\eps\le1$, making the map increasing on $[0,b_*(T)]$ thereafter. Induct to obtain \eqref{potential}.

\paragraph{Contraction on positive coordinates.}
Put $\bQ_*=\diag(\bq_{\mathcal A})$ and $\boldsymbol\vartheta=\log\widetilde{\bd}_{\mathcal A}-\log\bq_{\mathcal A}$. Then $\|\boldsymbol\vartheta\|^2+\|\widetilde{\bd}_{\mathcal Z}\|_1=\mathcal{O}(\mathcal E(T))$ and $\by_{\mathcal A}=\bQ_*\boldsymbol\vartheta+\mathcal{O}(\mathcal E(T))$. Since $(\bP\bq)_{\mathcal A}=\one_{\mathcal A}$, \eqref{time} yields
$\boldsymbol\vartheta_+=(\bI-h\bP_{\mathcal A\mathcal A}\bQ_*)\boldsymbol\vartheta+\mathcal{O}(h\mathcal E(T))$.
For $\bH_*=\hat{\bD}_{\mathcal A\mathcal A}\bQ_*$, $\sym(\bH_*\bP_{\mathcal A\mathcal A}\bQ_*)=\bQ_*\sym((\hat{\bD}\bP)_{\mathcal A\mathcal A})\bQ_*\succ0$. Hence $\bA_*=\bH_*^{1/2}\bP_{\mathcal A\mathcal A}\bQ_*\bH_*^{-1/2}$ has positive symmetric part. Expanding gives $\|\bI-h\bA_*\|_{\rm op}^2\le1-2h\lambda_{\min}(\sym\bA_*)+h^2\|\bA_*\|_{\rm op}^2$. Thus for $\|\bv\|_{\bH_*}=\|\bH_*^{1/2}\bv\|$ and large $T$,
$\|\boldsymbol\vartheta_+\|_{\bH_*}\le(1-c_0h)\|\boldsymbol\vartheta\|_{\bH_*}+C_0h\mathcal E(T)$.
Since $\mathcal E(T)-\mathcal E(T_+)\le h/\ell^2$, the recursion preserves $a_0\mathcal E(T)$ for $a_0c_0\ge2C_0$, $\ell\ge2/c_0$. Enlarge $a_0$ for the prefix. Thus $\|\widetilde{\bd}-\bq\|=\mathcal{O}(\mathcal E(T))$ even if some $q_\alpha=r_\alpha=0$. Equation~\eqref{time} and the estimates for $\bd^\obs$ and $T\widetilde{\bw}$ give \eqref{sharploss} and both limits, including those for scaled probabilities.
\end{proof}

\subsection{Polynomial times and rates for inactive comparisons}

A positive slack adds a linear decrease in \eqref{entropy}. Under strict complementarity that decrease controls every inactive coordinate.

\begin{corollary}[Polynomial training times]\label[corollary]{strict}
Under the hypotheses of \cref{main}, suppose $q_\alpha+r_\alpha>0$ for every $\alpha$. For any fixed $\kappa>0$ there exist $a,\beta_1>0$ such that, with probability at least $1-\afail$ for sufficiently large $m$,
\[
 \|\bd^\obs_k-\bq\|+|T_k\Lip_k-\cK|\le C_\afail\left(T_k^{-a}+m^{-1/16}(\log m)^{\beta_1}\right)
 \qquad\text{for all }T_k\le m^\kappa .
\]
\end{corollary}
The width exponent $-1/16$ holds on every fixed polynomial horizon.

\begin{proof}
Use $L=(\log m)^2$ in \cref{response} with auxiliary exponent $1/36$. Eventually $1\le L\le m^{1/36}$ and $\kappa\log m=o(L)$, so \eqref{close} closes the budget with $\eps=\tO(m^{-1/16})$. After a fixed cumulative time, \eqref{potential} gives $q_\alpha/2\le\tilde d_\alpha\le2q_\alpha$ on $\mathcal A$. Strict positivity of the inactive slacks gives $\widetilde{\bd}^\op\hat{\bD}\br\gtrsim\|\widetilde{\bd}_{\mathcal Z}\|_1$ (both zero for empty $\mathcal Z$). Thus \eqref{entropy} yields
$\Delta V_{\bq}\le h[-c_0V_{\bq}+C_0(\eps^2+T^{-1})]$ for a fixed $c_0>0$.
Choose $0<b_0<\min(c_0,1)$ and $a_0(c_0-b_0)\ge C_0$.
Once $c_0 h\le1$, substituting $a_0(\eps^2+T^{-b_0})$ for $V_{\bq}$ in the upper recursion subtracts at least $h(a_0c_0-C_0)(\eps^2+T^{-b_0})\ge a_0 b_0 h T^{-b_0}$, since $T^{-1}\le T^{-b_0}$. The comparison follows from $(1+h)^{-b_0}\ge1-b_0h$. Enlarge $a_0$ for the initial interval. Then $\|\widetilde{\bd}-\bq\|=\mathcal{O}(\eps+T^{-b_0/2})$ and \eqref{time} gives the observed rate with $a=b_0/2$.
\end{proof}

\begin{proof}[Proof of the comparison rates following \cref{main}]
Write $\omega_t=\eta_t/T_t$. Since $T_{t+1}/T_t\le1+\bar\eta$,
$\sum_{t<k}\omega_t^2\le\bar\eta\sum_{t<k}\eta_t/T_t^2\le\bar\eta(1+\bar\eta)\int_1^\infty s^{-2}\,ds$.
Expanding $\log(1+\omega_t)$ gives $\sum_{t<k}\omega_t=\log T_k+\mathcal{O}_{\bar\eta}(1)$. Comparison with the integral of $1/(s(1+\log s))$ likewise bounds $\sum_{t<k}\omega_t/(1+\log T_t)$ by $\mathcal{O}_{\bar\eta}(1+\log(1+\log T_k))$. Summing $\Delta\bu_t=\omega_tT_t\widetilde{\bw}_t$ and substituting in \eqref{rec} using $\bP\bq=\one+\br$ gives
\[
 \bu_k=\bq\log T_k+\mathcal{O}_\afail(R_k),\quad
 \bmu_k=(\one+\br)\log T_k+\mathcal{O}_\afail(R_k),\quad
 R_k=1+\log(1+\log T_k)+\eps\log T_k.
\]
Since $\log d^\obs_{\alpha,k}=\log T_k+\log\pi_i-\mu_{\alpha,k}$, we obtain $\log d^\obs_{\alpha,k}/\log T_k\xrightarrow{\PP}-r_\alpha$ as $\eps\rightarrow0$ and $T_k\rightarrow\infty$ in the stated range.

Under strict complementarity on polynomial horizons, \cref{strict} gives $T\widetilde{\bw}=\bq+\mathcal{O}_\afail(T^{-a}+m^{-1/16}(\log m)^{\beta_1})$ with $a$ reduced to $\min(a,1)$ if necessary. Thus $R_k$ can be replaced in both estimates by $\mathcal{O}(1)$, since $\sum_{t<k}\omega_t T_t^{-a}=\mathcal{O}_{\bar\eta,a}(1)$ by the same comparison and $\tO(m^{-1/16})\log T_k=o(1)$. Exponentiating yields \eqref{slack}.

\paragraph{Strict complementarity on the full horizon.}
Even when $\eps\log T_k$ does not vanish, every $r_\alpha>0$ gives $\mu_{\alpha,k}\ge(1+r_\alpha/2)\log T_k-C_\afail$ for large $m$. Indeed the iterated logarithm costs at most $(r_\alpha/4)\log T_k$ plus a constant, and the coefficient of $\eps\log T_k$ is uniform. By \eqref{signal}, $\Delta u_{\alpha,k}\le C_\afail\eta_k T_k^{-1-r_\alpha/2}$, summable by integral comparison. Thus strict complementarity gives $\bu_{\mathcal Z}=\mathcal{O}_\afail(1)$, vacuously for empty $\mathcal Z$.

On $\mathcal A$, \eqref{sharploss} eventually bounds observed ratios above and away from zero. Hence $\bmu_{\mathcal A}=\one_{\mathcal A}\log T+\mathcal{O}_\afail(1)$, including the bounded prefix by \eqref{signal} and the initialization bound. Positive definiteness of the scaled symmetric part makes $\bP_{\mathcal A\mathcal A}$ invertible. Since $\bP_{\mathcal A\mathcal A}\bq_{\mathcal A}=\one_{\mathcal A}$, solving
\[
 \bP_{\mathcal A\mathcal A}\bu_{\mathcal A}
 =\bmu_{\mathcal A}-\bmu^0_{\mathcal A}
  -\bP_{\mathcal A\mathcal Z}\bu_{\mathcal Z}-\be_{\mathcal A}
\]
gives $\bu_{\mathcal A}=\bq_{\mathcal A}\log T+\mathcal{O}_\afail(1)$. Substitution in \eqref{rec} proves \eqref{slack} throughout the range of \cref{main}.
\end{proof}

\subsection{Unbiased minibatches}\label{app:minibatch}
\begin{proof}[Proof of \cref{thm:batch}]
Use \eqref{rec} with $\Delta\bu=\eta\widehat{\bw}$, $\hat w_{ic}=\beta_i p_{ic}$. Then $\bxi=\widehat{\bw}-\widetilde{\bw}$ is conditionally centered given $\mathcal F_k$. Since $\pi_{\min}>0$, the perturbation bound gives $|\xi_\alpha|+\hat w_\alpha\le C_0\tilde w_\alpha\le C_0 F(\bz)$ within budget. Enlarge $B_0$ to keep the combined initialization and response failure probability below $\afail/2$. We use the compactness argument of Appendix~\ref{app:entry} and Doob's maximal inequality \citep[Thm.~4.4.2]{durrett2019}. Stop each martingale before any required bound fails, using only past draws and initialization. We apply the probability bounds before intersecting events.

\paragraph{Entry.}
The martingale $\bM_k^{\rm noise}=\sum_{t<k}\eta_t\bxi_t$ has bounded increments and cumulative conditional variance $\mathcal{O}(S_k)$ by $\eta_t^2\le\bar\eta\eta_t$. Through $1+S\le2^{j+1}$, Doob's bound at $A2^{2j/3}$ is $\mathcal{O}(A^{-2}2^{-j/3})$. Summing gives $\|\bM_k^{\rm noise}\|\le C_0(1+S_k)^{2/3}$ simultaneously at cost $\afail/8$. For any fixed $\tau>0$, suppose prefixes before entry into $F_{\bD}\le\tau$ have lengths $t_n\to\infty$ within budget. Interpolate $\sum\eta\widetilde{\bw}/t_n$ in $S/t_n$. The uniform distance to $\bu/t_n$ is $\mathcal{O}(t_n^{-1/3})$, so \eqref{supportgap} gives the same order for the interpolant's support gap. The averaging argument there forces $(\Psi_{\bD}\circ\bx)'\le-\lambda\|\bx'\|^2$ and $\bx=0$, contradicting the positive endpoint bound from $F_{\bD}>\tau$. Since $\|\bu\|_1\le C_0S$ permits every fixed prefix at large $m$, entry occurs in bounded cumulative time whenever reached.

\paragraph{Reciprocal loss.}
From the entry step $\sigma$ stop on leaving $F_{\bD}\le2\tau$ or the valid response range. With $F_{\bD}=F_{\bD}(\bz)$, Taylor's inequality as in \eqref{descent} and $\|\bw\|\asymp F_{\bD}$ give
\[
 F_{\bD}^+\le F_{\bD}+\eta F_{\bD}^2(-c+\zeta_k)+\mathcal{O}(\eta F_{\bD}^3),\qquad
 \zeta_k=-\bw^\op\hat{\bD}\bP\bxi_k/F_{\bD}^2 .
\]
Here $|\zeta_k|\le C_1$ and $c,C_1>0$ are uniform for small $\tau$. Since $F_{\bD}^+/F_{\bD}=1+\mathcal{O}(\eta F_{\bD})$, for sufficiently small $\tau$,
$\Delta(1/F_{\bD})\ge\eta(c/2-\zeta_k)$. For $\bar\eta>0$, Hoeffding's bound \citep[Sec.~2.2]{vershynin2018} makes
$\exp\{\theta\sum_{\sigma\le t<k}\eta_t\zeta_t-\theta^2 C_1^2\bar\eta(S_k-S_\sigma)/2\}$
a nonnegative supermartingale, one before entry and constant after stopping. With $\theta=c/(2C_1^2\bar\eta)$, Ville's inequality (stop at the first crossing and apply \citealt[Thm.~4.8.4]{durrett2019}) bounds the probability of ever exceeding $e^{\theta/(2\tau)}$ by $e^{-\theta/(2\tau)}\le\afail/8$ for small $\tau$. Thus $1/F_{\bD}\ge1/(2\tau)+c(S_k-S_\sigma)/4$ through any exit step, ruling out loss exit. Since $\hat w_\alpha\le C_0\tilde w_\alpha$, the same summation as in \eqref{close} yields those bounds with changed constants and precludes a first budget crossing of size $\mathcal{O}(1)$.

\paragraph{Ratios.}
Write $h_k=\eta_k/T_k$. In \eqref{time} the log increment gains $-h_k\bP(T_k\bxi_k)$. In \eqref{entropy} the extra term is $h_k\nu_k$ with $\nu_k=-\by_k^\op\hat{\bD}\bP(T_k\bxi_k)$, since \eqref{close} bounds $T_k\bxi_k$ and keeps the Taylor remainder $\mathcal{O}(h_k/T_k)$. Let $\bchi_k=-(\bP(T_k\bxi_k))_{\mathcal A}$. Stop when $T_k F(\bz_k)$ or $\|\widetilde{\bd}_k\|$ exceeds its deterministic bound. For either centered sequence $Z=\nu,\bchi$, integral comparison gives $\sum_{t\ge j}h_t^2\le C_0/T_j$. From the first $T\ge2^i$, Doob's bound at $A2^{-i/3}$ is $\mathcal{O}(A^{-2}2^{-i/3})$. Summing over $i\ge0$ and both sequences costs $\afail/4$. Subtraction gives $R_j(Z)=\sum_{t\ge j}h_t Z_t=\mathcal{O}(T_j^{-1/3})$ for all tails through the horizon, using the $L^2$ martingale limit on infinite horizons.

Adding $R_k(\nu)$ to $V_{\bq}$ cancels the noise in its drift. As in \eqref{entropy}, the drift is nonpositive outside a small fixed ball at large times. Inside, the potential and next increment are bounded. Bounded tails therefore bound $V_{\bq}$ and keep active coordinates away from zero. Writing $V'=V_{\bq}+R_k(\nu)$ gives $\|\by\|^2\ge c V_{\bq}^2\ge c(V')^2/2-C_0T^{-2/3}$. Since $T^{-2/3}=\mathcal{O}((1+\log T)^{-2})$ and the upper map is increasing even for negative arguments below the barrier at large $T$, \eqref{potential} gives $V_{\bq}=\mathcal{O}(\mathcal E(T))$. Replacing $\boldsymbol\vartheta$ by $\boldsymbol\vartheta+R_k(\bchi)$ likewise cancels the active noise, leaving $h\bP_{\mathcal A\mathcal A}\bQ_*R_k(\bchi)=\mathcal{O}(h\mathcal E(T))$. The same contraction and observation identities give \eqref{sharploss}.
\end{proof}

\subsection{Rates for the symmetric loss and the active coordinates}
\begin{proof}[Proof of \cref{thm:approach}]
Write $e=\one^\op\widetilde{\bd}-\cK$. For symmetric $\bP$, $\bq^\op\bP\by=(\one+\br)^\op\by$. Expanding about $\bq$ gives $\one^\op\widetilde{\bd}-\widetilde{\bd}^\op\bP\widetilde{\bd}=-e-2\br^\op\widetilde{\bd}-\by^\op\bP\by$. Exponentiating \eqref{time} yields
\[
 e_+=(1-h)e-h(2\br^\op\widetilde{\bd}+\by^\op\bP\by)+\mathcal{O}(h(\eps+T^{-1})).
\]
Both subtracted terms are nonnegative and their sum is $\mathcal{O}(\eps^2+\ell^{-2})$ by \eqref{sharploss} and $\tilde d_\alpha\lesssim T^{-r_\alpha/2}$ for each $r_\alpha>0$ at large $m$. Multiplying by $T_+=T(1+h)$ costs $Th^2|e|\lesssim\eta/T$. Summing with $\sum\eta/T=\mathcal{O}(\log T)$ bounds $Te$ above by $\mathcal{O}(1+\eps T+\log T)$ and below by $-\mathcal{O}(1+\eps T+\log T+T/\ell^2)$. The final term follows by integrating $(1+\log t)^{-2}$, splitting at $\sqrt T$. Divide by $T$ and use \eqref{time}.

Under strict complementarity put $\bJ_*=\bP_{\mathcal A\mathcal A}\bQ_*$. Then $\bJ_*\one=\one$ and the similarity used in Appendix~\ref{sec:rate} gives $\rho_*>0$. Choose $a<a_1<a_2<\rho_*$ with $a<r_*$. For $\bM=\bJ_*-a_2\bI$, $\bH=\int_0^\infty e^{-t\bM^\op}e^{-t\bM}\,dt$ converges by exponential decay and $\bM^\op\bH+\bH\bM=\bI$ by differentiation. Hence $\|\bI-h\bJ_*\|_{\bH}\le1-a_1 h$ for small $h$. In the polynomial range put $\hat\eps=m^{-1/16}(\log m)^{\beta_1}$ as in \cref{strict}. Linearizing \eqref{time} leaves a remainder $\mathcal{O}(h(\|\boldsymbol\vartheta\|^2+T^{-r_*}+\hat\eps+T^{-1}))$ by \eqref{slack}, taking $T^{-\infty}=0$. After a fixed prefix \cref{strict} makes the quadratic term absorbable with contraction rate still above $a$. Comparison with a large multiple of $T^{-a}+\hat\eps$ uses $(1+h)^{-a}\ge1-ah$. The comparison gives the ratio rate. For symmetric $\bP$ choose $a>a'/2$ also. The scalar recursion now has forcing $\mathcal{O}(h(T^{-2a}+T^{-r_*}+\hat\eps+T^{-1}))$ and contraction rate one, giving the stated loss exponent by the same comparison.
\end{proof}

\subsection{The averaged law and its endpoint}\label{app:longlaw}
\begin{proof}[Proof of \cref{thm:long}(ii)--(v)]
\emph{Sampling error.}
At the actual probabilities put $\hat w_{ic}=\beta_i p_{ic}$, $\tilde w_{ic}=\pi_i p_{ic}$,
$\widetilde{\bu}_k=\sum_{t<k}\eta_t\widetilde{\bw}_t$, $\widetilde U_k=\one^\op\widetilde{\bu}_k$.
Then $\boldsymbol\zeta_k=\bu_k-\widetilde{\bu}_k$ is a martingale. Since
$0\le\hat w_\alpha\le C_1\tilde w_\alpha$ with $C_1=\bar\beta/\pi_{\min}\ge1$ and $\tilde w_\alpha\le1$,
$\E[(\Delta\zeta_{\alpha,k})^2\mid\mathcal F_k]\le C_1^2\bar\eta\,\eta_k\tilde w_{\alpha,k}$.
For $j\ge0$ stop at $\varkappa_j=\inf\{k:\tilde u_{\alpha,k+1}>2^j\}$, a stopping time by predictability. Up to $\varkappa_j\wedge n$ the predictable quadratic variation is at most $C_1^2\bar\eta\,2^j$. Doob's inequality and $n\to\infty$ give
$\PP(\sup_{k\le\varkappa_j}|\zeta_{\alpha,k}|>A2^{2j/3})\le4C_1^2\bar\eta\,2^{-j/3}/A^2$.
Sum over $j,\alpha$ and take $A$ large. Using the first $2^j\ge\tilde u_{\alpha,k}$ and then Young's inequality gives, with probability at least $1-\afail/4$, for all $k$,
\begin{equation}\label{eq:signalnoise}
 \|\boldsymbol\zeta_k\|_\infty\le2A(1+\widetilde U_k)^{2/3},\qquad
 \tfrac12\widetilde U_k-C_\afail\le U_k\le2\widetilde U_k+C_\afail.
\end{equation}
For normalized batches $\sum_i\beta_{i,k}=1$, the elementary bound $U_k\le S_k$ also holds. No response estimate enters the stopping argument. Intersect with $\|\bmu^0\|_\infty\le B_0$ and part (i), at total failure probability at most $\afail$. Enlarge $\beta_1$ to absorb logarithms. Using $L=1\vee U_k$ for $U_k\le L_m$ gives $\bmu_k=\bmu^0+\bP\bu_k+\be_k=\bmu^0+\bP\widetilde{\bu}_k+\be'_k$, where $\|\be_k\|_\infty\le\omega_m(1+U_k)$, $\omega_m\to0$, and
$\|\be'_k\|_\infty\le C_\afail[\omega_m(1+\widetilde U_k)+(1+\widetilde U_k)^{2/3}]$.

\paragraph{Rescaling.}
Take arbitrary paths on the intersection with $m\to\infty$, $\ell_n=\log T_{k_n}\to\infty$, $\ell_n\le H_m$. Extend finite prefixes by bounded positive full-batch steps if necessary, keeping $\boldsymbol\zeta$ constant and preserving \eqref{eq:signalnoise}. Interpolate $(\bx_n,\tau_n)=(\widetilde{\bu},\log T)/\ell_n$ linearly in $s=(\widetilde U+\log T)/\ell_n$, omitting zero steps. Through the first step past $2+\cK$, $\widetilde U\le(2+\cK)\ell_n+\bar\eta$. Thus $U\le2\widetilde U+C_\afail<L_m$ since $H_m=o(L_m)$, and $\|\be'\|_\infty/\ell_n=o(1)$ uniformly. The coordinates increase weakly from zero with $\one^\op\bx_n'+\tau_n'=1$. Arzelà--Ascoli gives a uniform subsequential limit $(\bx,\tau)$ on $[0,2+\cK]$ with the same constraints. The mesh is $\mathcal{O}(1/\ell_n)$, so the left endpoint margins divided by $\ell_n$ converge uniformly to $\by=\bP\bx$.

\paragraph{Nonnegative margins.}
On each segment $\bx_n'=\sigma_n\widetilde{\bw}$, $\sigma_n=\eta/(\Delta\widetilde U+\Delta\log T)$. On any compact subinterval of $\{\Psi_{\bD}(\bx)>0\}$, $\min_\alpha y_\alpha\le-c<0$. Hence $\one^\op\widetilde{\bw}\ge\pi_{\min}/2$ and $\sigma_n\le2/\pi_{\min}$ for large $n$. Take weak-star limits $\sigma,\bx'$ of $\sigma_n,\bx_n'$ in $L^\infty$ there, identifying $\bx'$ by integration on intervals. Testing the linear constraints $\bx_n'\in\sigma_n\mathcal W$ on measurable sets gives $\bx'\in\sigma\mathcal W$ almost everywhere. Multiplying \eqref{supportgap} (with $\widetilde{\bu},\be^\prime$ in place of $\bu,\be$) by $\sigma_n/\ell_n$ and using uniform convergence of the coefficients gives $\sigma\Psi_{\bD}(\bx)+(\bx')^\op\hat{\bD}\bP\bx=0$. Where $\sigma>0$, $\bx'/\sigma$ maximizes the support functional, so the entry argument gives $(\Psi_{\bD}\circ\bx)'=-(\bx')^\op\hat{\bD}\bP\bx'/\sigma\le0$. Where $\sigma=0$, $\bx'=0$ and the derivative vanishes by Lipschitz continuity. A countable cover gives nonincrease on every positive component, impossible from a zero left endpoint. Thus $\by\ge0$.

\paragraph{Matching the clock.}
Put $\theta=\min_\alpha y_\alpha$, $\mu_*=\min_\alpha\mu_\alpha$. Since $\one^\op\widetilde{\bw}\ge c\min(1,e^{-\mu_*})$ and $\tilde w_\alpha\le\min(1,e^{-\mu_\alpha})$,
\[
 \Delta\tilde u_\alpha\lesssim\Delta\widetilde U\max(e^{-\mu_\alpha},e^{\mu_*-\mu_\alpha}),\qquad
 \Delta\log T\lesssim\Delta\widetilde U\max(T^{-1},e^{\mu_*}/T).
\]
On compact intervals of $y_\alpha>\theta$ the first factor after $\Delta\widetilde U$ tends uniformly to zero. Thus $x'_\alpha=0$ there. Likewise $\tau'=0$ on $\theta<\tau$. Lipschitz functions have equal derivatives almost everywhere on their coincidence set. Consequently on $\theta<\tau$, $\one^\op\bx'=1$ and
$\theta'\one^\op\hat{\bD}\bx'=(\bx')^\op\hat{\bD}\bP\bx'>0$ almost everywhere. The difference $\theta-\tau$ starts at zero and increases wherever negative, so $\theta\ge\tau$. Finally $\Delta\tilde u_\alpha\le\eta e^{-\mu_\alpha}\lesssim\Delta\log T\,T e^{-\mu_\alpha}$ implies $x'_\alpha=0$ wherever $y_\alpha>\tau$, almost everywhere.

\paragraph{Identification.}
Set $\boldsymbol\varrho=\by-\tau\one\ge0$, $\bv=\bx'-\tau'\bq$. Then $(\bx')^\op\hat{\bD}\boldsymbol\varrho'=0$ by coincidence on the support, and $\bP\bv=\boldsymbol\varrho'-\tau'\br$. Since $\bq^\op\hat{\bD}\br=0$,
\[
 \lambda\|\bv\|^2\le\bv^\op\hat{\bD}\bP\bv
 \le-\tau'\bq^\op\hat{\bD}\boldsymbol\varrho'.
\]
If $\tau'=0$, then $\bx'=0$, contradicting unit total speed. Divide by $\tau'>0$ almost everywhere and integrate. Since $\int_0^s\lambda\|\bv\|^2/\tau'\le-\bq^\op\hat{\bD}\boldsymbol\varrho(s)\le0$, $\bx=\tau\bq$ and $\tau=s/(1+\cK)$. Strict increase of the limit forces the first and last times with $\tau_n=1$ to converge to $1+\cK$ inside the window. Thus $\widetilde{\bu}/\ell_n\to\bq$ at the chosen endpoints, and \eqref{eq:signalnoise} gives $\bu/\ell_n\to\bq$.

Agreement of all subsequential limits gives uniformity by contradiction. Substitution gives the margins. Some slack vanishes, so the smallest margin is $(1+o(1))\log T$, giving the loss exponent by \eqref{loss}. Eventually $a_i=\sum_{c\ne y_i}e^{-\mu_{ic}}\le C T^{-3/4}$. Hence $0\le\Lip-\one^\op\widetilde{\bw}\le\sum_i\pi_i a_i^2$ has bounded $\eta$-weighted sum by integral comparison since $T_{t+1}/T_t\le1+\bar\eta$. On the bounded prefix $U\le N\bar\beta S$ bounds the margins via part (i). Thus $\sum_{t<k}\eta_t\Lip_t=\widetilde U_k+\mathcal{O}_\afail(1)$, proving (ii).

For (iii), each score is bounded by $W_{\max}^2\sqrt m$, giving the floor. Multiply by $T$ or $(T-1)/\log T$ and use monotonicity for large $T$ and $\log(1+x)\ge x/2$ for small $x\ge0$.
For (iv)--(v), $U_k\le S_k$ for full batches and $U_k\le N\bar\beta S_k$ in general, so both ranges ensure $U_k\le L_m$. The certificate of \cref{thm:criterion}(ii) gives
$\min_\alpha\mu_{\alpha,k}\le\bomega^\op\bmu_k\le B_0+\omega_m(1+U_k)-\kappa_0U_k\le B_0+1-\kappa_0U_k/2$.
Thus $\one^\op\widetilde{\bw}_k\ge g$ and $\widetilde U_k\ge g S_k$. For full batches $U_k=\widetilde U_k$, while \eqref{eq:signalnoise} gives $U_k\ge g S_k/2-C_\afail$ for minibatches. Use $\Lip_k\ge-\pi_{\min}\min_\alpha\mu_{\alpha,k}$. For normalized batches the same sampled bound holds through $S_k\le L_m$ since $U_k\le S_k$.
\end{proof}

\subsection{A corner in the response at critical time}\label{app:kink}
\begin{proof}[Proof of \cref{thm:kink}]
The tie rule fixes all first codes at one, so $\Gamma=\Lambda=\nu=1$, $\chi=\rho=\sqrt{2/\pi}$ and $\bsens{1}=\bzero$. For margin $\mu$, signal $u$ and $v=u/\sqrt m$, each positive step gives $\Delta u=\eta/(1+e^\mu)$, $\Delta v\le\bar\eta/\sqrt m$. Omit zero steps.

\paragraph{Independent row paths.}
At odd width each second code is the sign of its row's median shadow. Multiply the median, first readout and negated second readout by the initial median sign. Denote the resulting variables by $z/\sqrt m,r_1,r_2$. For fixed $V>1$ and $0\le v\le V$ the median sign can be computed without masking middle updates. The common unmasked shift has total variation at most $2V/\sqrt m$, so more distant entries cannot switch and closer entries keep mask one for large $m$. Away from ties, \eqref{updates} gives
\[
 \Delta z=(\operatorname{sgn}r_1+\operatorname{sgn}r_2)\Delta v,\qquad
 \Delta r_j=\one_{\{|r_j|<1\}}\operatorname{sgn}(z)\Delta v .
\]
The row contributes $Y_{\rm act}=\operatorname{sgn}(z)(\operatorname{sgn}r_1+\operatorname{sgn}r_2)$ to $\sqrt m\,\mu$. At a tie use the oriented code specified by $Q$.

Signal time gives independent ideal row paths despite the common physical clock. Initially $z>0$ and the $r_j$ are independent standard normals independent of $z$. Set $\tau=z(0)/2$ and $t_j=0$ for initially positive $r_j$, $t_j=-r_j$ for $-1<r_j<0$, $t_j=\infty$ otherwise. Define
\[
 Y(v)=2-2\sum_{j=1}^2\one_{\{t_j>v\}},
 \qquad\text{except that }Y(v)=2\text{ if }\tau\le v,\quad \tau<\min(t_1,t_2).
\]
The median approaches zero only while both readouts are negative. If the median crosses first, all signs lock. Otherwise the first positive readout stops or reverses the median, and any remaining movable negative readout eventually crosses.

\paragraph{Accuracy in signal time.}
For $m=2n+1$ the density of $\tau$ on $[0,V+1]$ is, with $y=2s/\sqrt m$,
\[
 f_m(s)=\frac{4m!}{\sqrt m(n!)^2}\varphi_1(y)[\Phi(y)(1-\Phi(y))]^n
 =f(s)+\mathcal{O}(m^{-1}).
\]
Counting $n$ observations on each side of the median gives the density. Stirling's formula and $4\Phi(y)(1-\Phi(y))=1-2y^2/\pi+\mathcal{O}(y^4)$ give the uniform expansion. Hold $\mu$ constant between steps in $v$, using the updated value at each endpoint. Bounded scores and divergent cumulative steps ensure every finite signal level is reached. Write $J_m(v)=m^{-1/2}\sum_iY_i(v)$ for the ideal margin.

Actual contributions are nondecreasing. At $2$ all signs lock, at $0$ the median stays fixed and readouts move toward agreement or remain frozen, and $-2$ is minimal. Put $a=m^{-1/3}$. By binomial concentration at least $cma$ rows satisfy $r_1(0)>0$ and $-a/2<r_2(0)<0$ with high probability. Such rows rise from $0$ to $2$ by $a$ since the mesh is $o(a)$. As $\mu(0)=\mathcal{O}_{\PP}(1)$, steps starting after $a$ have length at most $\bar\eta e^{-cm^{1/6}}/\sqrt m<m^{-4}$ with high probability.

Exclude rows with both $\tau\le 2a$ and some $0<t_j\le 2a$. Independence and bounded densities give $\mathcal{O}_\PP(ma^2)=o_\PP(\sqrt m)$ such rows. Outside the excluded rows the median and a readout cannot compete within a step starting before $a$, even allowing one extra step at a tie. Later the positive finite times in $[0,V+1]$ are separated by more than $4m^{-4}$ except with probability $\mathcal{O}(m^2m^{-4})$, by independence and bounded densities. Thus every race has the correct winner. A switch occurs at the first grid point reaching its time, or one positive step later at a tie. Simultaneous readout crossings before the median give the same outcome in either order.

Consequently $\mu=J_m-E_m+o_\PP(1)$ uniformly on $[0,V]$, where $E_m\ge0$ is the margin still waiting for switches outside the excluded rows. Each pending event lies within the current and preceding steps. For every interval of length $h\le 2\bar\eta/\sqrt m$ the count of positive finite times is at most $Cmh+\mathcal{O}_\PP(m^{1/4}\sqrt{\log m})$ uniformly, by Bernstein on endpoint pairs of mesh $m^{-3}$ and rounding outwards. Thus $\sup E_m=\mathcal{O}_\PP(1)$, and $E_m=o_\PP(1)$ wherever both step lengths are uniformly $o_\PP(m^{-1/2})$. In particular $\sup_{2a\le v\le V}|\mu(v)-J_m(v)|=o_\PP(1)$.

Since $\PP(t_j>v)=\psi(v)$, conditioning on $\tau=s\le v$ adds $2\psi(v)\psi(s)$ per readout, for $t_j>v$ and the other time above $s$. Thus $\E Y(v)=2-4\psi(v)(1-\int_0^v f_m(s)\psi(s)\,ds)=G(v)+\mathcal{O}(m^{-1})$ uniformly. We have $G(0)=0$, $G'(0)=4\varphi_1(0)+4f(0)\psi(0)^2=2(\rho+\rho^2)=1/\cK$ by \eqref{lcp}, and $l>r>0$ at $1$. On every compact interval both one-sided slopes are bounded below by a positive constant since $\int_0^\infty f=1$ and $0<\psi\le 1/2$.

Uniformly on $[0,V]$, $\mu(v)=\sqrt m G(v)+\mathcal{O}_{\PP}(1)$. Indeed $Y_i$ equals $-2$ plus twice each indicator of reaching $0$ and $2$. For either centered count, symmetrization by random swaps with an independent copy bounds the expected supremum by twice the expected maximum absolute partial sum of independent signs ordered by hitting time, at most $4\sqrt m$ by Doob. Linear interpolation of $T$ in $v$ gives
\[
 T(v)=1+\sqrt m\int_0^v(1+e^{\mu(s)})\,ds .
\]

\paragraph{Before the critical scale.}
At the times in (0), $v\to0$ and $\sqrt m v\to\infty$ in probability. Indeed $T(v)\le1+\sqrt m v(1+e^{\mu(v)})$ is tight on $\sqrt m v\le B$ for fixed $B$, whereas for fixed $v_0>0$ integration from $v_0/2$ to $v_0$ gives $\log T(v_0)\ge\sqrt m G(v_0/2)-\mathcal{O}_\PP(1)$. Choose deterministic $v_m\downarrow0$ with $v\le v_m$ with high probability.

For $0\le w\le\sqrt m v$ write $D_v(w)=J_m(v)-J_m(v-w/\sqrt m)$. Its mean is $\sqrt m[G(v)-G(v-w/\sqrt m)]+\mathcal{O}(m^{-1/2})$ and its variance is $\mathcal{O}(w/\sqrt m)$ since a row changes with probability $\mathcal{O}(w/\sqrt m)$. For bounded $w$, Bernstein on both endpoints at mesh $m^{-3}$ and monotone bracketing of the interval give $D_v(w)=G'(0)w+o_\PP(1)$ uniformly for $v\le v_m$, by continuity of $G'$ at zero. Summing $\lfloor w\rfloor$ unit windows gives $D_v(w)\ge cw$ simultaneously for $1\le w\le\sqrt m v$ with high probability.

Now $\mu(v)\ge c\sqrt m v-\mathcal{O}_\PP(1)\to\infty$ in probability. For bounded $w$ the same lower bound up to $\mathcal{O}_\PP(1)$ holds at $v-w/\sqrt m$ and the two preceding step starts, by the mesh bound. Thus the step lengths there are $o_\PP(m^{-1/2})$ by \eqref{signal}, and waiting costs $o_\PP(1)$ uniformly. In
\[
 T(v)e^{-\mu(v)}=(1+\sqrt m v)e^{-\mu(v)}
 +\int_0^{\sqrt m v} e^{-[\mu(v)-\mu(v-w/\sqrt m)]}\,dw
\]
the first term vanishes. The margin difference equals $D_v(w)+o_\PP(1)$ on compacts and is at least $cw-o_\PP(1)$ for $w\ge1$ because earlier waits only lower the earlier margin. Truncating the integral and bounding the tail gives $T\Lip\xrightarrow{\PP}\int_0^\infty e^{-G'(0)w}\,dw=\cK$, since $\Lip\sim e^{-\mu}$.

\paragraph{Inverting the clock at the corner.}
Put $H(w)=lw$ for $w\le0$, $rw$ otherwise. The bounded independent rows give $Z_m=m^{-1/2}\sum_i(Y_i(1)-\E Y_i(1))\Rightarrow Z$ by the central limit theorem. Indeed $Y^2=2Y+8\one_{\{Y=-2\}}$, and $Y(1)=-2$ exactly when $\tau,t_1,t_2>1$. Independence and the density formula give the stated limiting variance, positive since both signs have positive limiting mass. Uniformly on compact intervals of $w$,
\[
 \mu(1+w/\sqrt m)-x_*\sqrt m=Z_m+H(w)+o_{\PP}(1).
\]
For fixed $w$ each row changes with probability $\mathcal{O}(|w|/\sqrt m)$, so the centered difference vanishes in variance. Monotonicity of the ideal paths and continuity of $H$ extend convergence from finite meshes. Hence
\[
 e^{-x_*\sqrt m}T(1+w/\sqrt m)=e^{Z_m}F(w)+o_{\PP}(1),\qquad
 F(w)=\int_{-\infty}^w e^{H(t)}\,dt .
\]
Before rescaling, the integral through $2a$ contributes at most $2a\sqrt m(1+e^{\mu(2a)})=e^{o_{\PP}(\sqrt m)}$. On the remaining interval the estimate is uniform on compacts. For $t<0$ the rescaled exponential integrand is bounded by $e^{\mathcal{O}_{\PP}(1)+ct}$ since $G'\ge c>0$ on $[0,1)$, making the left tail uniformly negligible in probability. Since $F$ increases continuously from zero to infinity and $Z_m$ is tight, the inverse at level $1+\mathcal{O}(\bar\eta e^{-x_*\sqrt m})$ (allowing the last step) lies in a compact interval with arbitrarily high probability. Uniform convergence there and continuity of inversion give $\sqrt m(v_{n_m}-1)=F^{-1}(e^{-Z_m})+o_{\PP}(1)$. Using $\log(1+e^{-\mu})\sim e^{-\mu}$ gives $T_{n_m}\Lip_{n_m}\Rightarrow F(w_*)e^{-H(w_*)}$ for $w_*=F^{-1}(e^{-Z})$. Since $F(0)=1/l$, $w_*\le0$ exactly when $Z\ge\log l$, giving $1/l$. Otherwise $e^{rw_*}=1+r(e^{-Z}-1/l)$, giving the second branch in (ii), smooth and strictly decreasing from $1/r$ to $1/l$ as $Z$ increases from $-\infty$ to $\log l$.

For $x=G(v_0)$, $v_0>0$, $v_0\ne1$, take $V>v_0$ and recenter at $v_0$. Differentiation bounds the one-sided slopes away from zero on $[0,v_0]$. Now $H(w)=G'(v_0)w$ on both sides, giving $F(w)e^{-H(w)}=1/G'(v_0)$. Since $G(0)=0$ and $G$ increases strictly, the argument covers the remaining $0<x<x_\infty$.

\paragraph{Saturation.}
For $x\ge x_\infty$ the endpoint signal diverges in probability since $\log T(V)/\sqrt m\le G(V)+o_\PP(1)<x$ with high probability for fixed $V$. Put $V_m=A\sqrt{\log m}$ for large fixed $A$. Up to $V_m+1$, $4\Phi(y)(1-\Phi(y))\le1-c y^2$ gives $f_m(s)\le C e^{-c s^2}$. A binomial tail bound counting entries below $2V_m/\sqrt m$ gives $\PP(\tau>V_m)\le e^{-cV_m^2}$. Thus all nonexceptional races finish before $V_m+1$ with high probability, using the same separation and virtual median arguments since $V_m/\sqrt m\to0$. Afterwards aligned signs cannot reverse under the mask. Opposite readout signs persist only with the disagreeing weight frozen and middle update zero. Exceptional rows still cost $o_{\PP}(1)$ in the margin.

For fixed $B>0$ and $V>2$, partition $[V,V_m+2]$ into intervals of length $B/\sqrt m$ (possibly shortening the last). Each contains at most $CB\sqrt m e^{-cV^2}$ median times in expectation, hence at most $CB\sqrt m e^{-cV^2}+o_\PP(\sqrt m)$ uniformly by Bernstein and a union bound. Any sliding window of this length meets at most two intervals apart from endpoints. Beyond signal 1 only median crossings change ideal contributions. Taking $V$ arbitrarily large and including the $o_{\PP}(1)$ discretization error makes the margin variation over the final $B/\sqrt m$ of signal $o_\PP(1)$. The final margin diverges by monotonicity and the estimate at $v=1$. Integrating the clock over that window gives $T_{n_m}\Lip_{n_m}\ge B(1-o_\PP(1))$. Let $B$ grow.

\paragraph{Frozen first layer.}
For any single input, condition on its first codes $h_j\in\{-1,1\}$. Then $\Gamma=\Lambda=1$ and only the output and middle terms enter $K$. The variables $V_{{\rm sh},ij}h_j$ start as independent standard normals, the mask is even, and \eqref{updates} shifts each unmasked product in row $i$ by $(A_{i1}-A_{i2})\Delta u/m$. The oriented code $Q(V_{{\rm sh},ij})h_j$ equals the sign of the product away from zero. Near zero the common shift preserves distinct entries almost surely, so at most one can tie per row. Either tie value obeys the same one-step delay bound. The proof therefore applies conditionally with unchanged constants.
\end{proof}

\section{Equilibrium and the missing-class law}\label{app:vi}
\subsection{Probabilities and equilibrium bias}
\begin{proof}[Proof of \cref{thm:vi-prob}]
Work within the budget of \cref{thm:resp}. Conditional on the hidden codes, each of the $GC$ initial logits is a normalized sum of independent centered terms of variance at most $W_{\max}^4$. Bound all logits at any fixed confidence, on which $c,C_0>0$ may depend.

\emph{KL divergence.}
Set $\bu=\sm(\bz)$ and $\bd=\Kpi(\bp-\btheta)+\bomega$, so \eqref{eq:latent-vi} subtracts $\eta\bd$ up to row constants. Each softmax Jacobian is a categorical covariance of trace at most one, giving $\|\bp-\bu\|\le\sqrt{GC}\eps$. For $\mathcal E=\sum_g W_{gg}\KL(\btheta_g\Vert\bu_g)$ we have $\nabla_{\bz}\mathcal E=\bW(\bu-\btheta)$. Completing a square with $\theta_i\omega_i=0$ yields
\[
 \langle\bW(\bu-\btheta),\bd\rangle\ge
 \tfrac\lambda2\|\bu-\btheta\|^2+\sum_i W_i u_i\omega_i
 -\|\bW\Kpi\|_{\rm op}^2GC\eps^2/(2\lambda).
\]
By \eqref{eq:vistep}, $\eta\|\bd\|_\infty\le1$, so intermediate probabilities are at most $e^2u_i$. The weighted covariance Hessian bounds the remainder by
\[
 \tfrac12e^2\eta^2\sum_i W_i u_i d_i^2
 \le e^2\eta^2\left[2w_0a_0^2(\|\bu-\btheta\|^2+GC\eps^2)
 +\|\bomega\|_\infty\sum_i W_i u_i\omega_i\right].
\]
Thus \eqref{eq:vistep} yields
\begin{equation}\label{eq:vi-ent}
 \mathcal E_+-\mathcal E\le\eta[-c\|\bu-\btheta\|^2-c\sum_i u_i\omega_i+C_0\eps^2].
\end{equation}
Near $\btheta$, active probabilities stay bounded below through the next step, bounding both entropies. Elsewhere \eqref{eq:vi-ent} gives nonincrease for small $\eps$. The nonnegative terms in
$\mathcal E=\sum_{i\in I}W_i[\theta_i\log(\theta_i/u_i)+u_i-\theta_i]+\sum_{i\in Z}W_i u_i$
are therefore bounded, keeping active $u_i$ away from zero. Curvature $\theta_i/u_i^2$ on $I$ gives $\mathcal E\asymp\|\bu_I-\btheta_I\|^2+\|\bu_Z\|_1$, hence $\mathcal E^2\lesssim\|\bu-\btheta\|^2$.

For $\omega_i>0$ throughout $Z$, $\mathcal E_+\le(1-c\eta)\mathcal E+C_0\eta\eps^2$ with $c\eta\le1$. Iteration gives $\mathcal{O}(e^{-cS}+\eps^2)$ and the probability bound with $c$ halved. In general $\mathcal E_+\le\mathcal E-c\eta\mathcal E^2+C_0\eta\eps^2$. Choose $c$ small so the right side increases on the bounded range. Then $\mathcal E\le c_*\eps$ is invariant for large fixed $c_*$. Above this level $\mathcal E$ drops by at least $c\eta\mathcal E^2/2$, increasing $1/\mathcal E$ by at least $c\eta/2$. Hence $\mathcal E=\mathcal{O}(\eps+1/T)$.

\emph{Active coordinates.}
Set $l_i=\log\theta_i$ on $I$ and zero elsewhere. The active lower bound gives $\|\by\|^2=\mathcal{O}(\mathcal E)$ for $\by={\bA'}^\op(\bz-\bl)={\bA'}^\op(\log\bu-\bl)$. Conditioning on active classes changes each row by twice its missing mass in $\ell^1$. The resulting softmax on $\log\btheta_I+({\bA'}\by)_I$ has bounded second derivatives. Hence $\bu-\btheta={\bA'}{{\bJ_{\rm sm}}}_I\by+\mathcal{O}(\mathcal E)$ and, since ${\bA'}^\op\bomega=\bzero$,
\[
 \by_+=(\bI-\eta{\bA'}^\op\Kpi{\bA'}{{\bJ_{\rm sm}}}_I)\by+\mathcal{O}(\eta(\eps+1/T)).
\]
In $\|\by\|_{\bH}^2=\by^\op\bH\by$ the linear part has squared operator norm at most $1-2\mu\eta+\eta^2\|{\bC_{\rm act}}\|_{\rm op}^2\le1-\mu\eta$. For $T\ge4/\mu$, contraction reduces $M(\eps+1/T)$ by at least $M\mu\eta(\eps+1/T)/2$, while the bound itself drops by at most $M\eta/T^2$. Large $M$ thus covers the forcing and bounded prefix. For empty ${\bA'}$ the deviation is already $\mathcal{O}(\mathcal E)$. For interior $\btheta$ the loss is Lipschitz on this compact set. At $\btheta=\ba$ its linear term vanishes on centered increments, giving the quadratic bound.

\emph{Budget.}
By \eqref{eq:budget}, $\mathcal V_k^{\rm sig}\le C_0 S_k$, so take $L=\max(1,C_0)m^\gamma$. If $\bJ=\bzero$, then $\btheta=\ba$ and each increment costs at most $C_0\eta\|\bp-\ba\|$. For $L=(\log m)^2$ any admissible prefix satisfies
\[
 \mathcal V_{k+1}^{\rm sig}\le C_0\sum_{t\le k}\eta_t(\eps+1/T_t)
 \le C'_0(\eps S_{k+1}+\log T_{k+1}),
\]
since $\eta_t/T_t\le(1+\sup_j\eta_j)\log(1+\eta_t/T_t)$. The bound is $o(L)$ for $S_{k+1}\le m^\alpha$, excluding a first exit.
\end{proof}
\subsection{Eliminating the positive classes}\label{app:class}
\begin{proof}[Proof of \cref{thm:schur}]
The matrix $\bK_{\rm act}={\bA'}^\op\Kpi{\bA'}$ is invertible since $\sym(\bW_I\bK_{\rm act})\succeq\lambda\bI$. Set
\[
 {\bZ_{\rm cmp}}_*={\bZ_{\rm cmp}}-{\bA'}\bK_{\rm act}^{-1}{\bA'}^\op\Kpi{\bZ_{\rm cmp}},\qquad
 \bR_*^\op={\bZ_{\rm cmp}}^\op-{\bZ_{\rm cmp}}^\op\Kpi{\bA'}\bK_{\rm act}^{-1}{\bA'}^\op.
\]
Both ${\bZ_{\rm cmp}}_*,\bR_*$ restrict to the identity on $Z$ and have centered columns within cells. By construction ${\bA'}^\op\Kpi{\bZ_{\rm cmp}}_*=0$, $\bR_*^\op\Kpi{\bA'}=0$ and $\bR_*^\op\Kpi{\bZ_{\rm cmp}}=\bK_{\rm red}$. For $\bW_Z=\diag(W_i:i\in Z)$, $\bW{\bZ_{\rm cmp}}={\bZ_{\rm cmp}}\bW_Z$ and $\bW{\bA'}={\bA'}\bW_I$, so
$\bW_Z\bK_{\rm red}={\bZ_{\rm cmp}}^\op\bW\Kpi{\bZ_{\rm cmp}}_*={\bZ_{\rm cmp}}_*^\op\bW\Kpi{\bZ_{\rm cmp}}_*$. Hence $\sym(\bW_Z\bK_{\rm red})\succeq\lambda\bI$, also on $Z_0$. Apply the contraction for \eqref{eq:equilVI} to $\bK_{00}\bzeta-\one$ with these weights and orthant projection (coordinatewise positive parts) for existence and uniqueness.

Set $\log\bx=\bR_*^\op(\bz-\bl)$ with $\bl$ as above. Since $\bp-\btheta-{\bZ_{\rm cmp}}\bp_Z$ lies in the range of ${\bA'}$,
\[
 \Delta\log\bx=-\eta(\bomega_Z+\bK_{\rm red}\bp_Z).
\]
Both time ranges of \cref{thm:schur} give $T\eps=o(1)$. On the events of \cref{thm:vi-prob} the active log differences are $\mathcal{O}(1/T)$, and $|\log p_i-\log u_i|\le2\eps$ even on $Z$. Hence $\log\bx=\bR_*^\op(\log\bu-\bl)=\log\bp_Z+\mathcal{O}(1/T)$ and $\bx=\mathcal{O}(1/T)$. For $i\in Z_+$, $\log x_i$ decreases by at least $\eta\omega_i/2$ beyond a fixed $T$, giving $\bp_{Z_+}=\mathcal{O}(e^{-cS})$.

If $Z_0=\varnothing$, summing gives $-\log\bp_Z=\bomega_Z S+\mathcal{O}(1)$. Otherwise set $\bd=T\bx_{Z_0}$ and $\varpi=\eta/T$. Then $\bd$ is bounded, $T\bp_{Z_0}=\bd+\mathcal{O}(1/T)$ and expanding $\log(1+\varpi)$ gives $\Delta\log\bd=\varpi(\one-\bK_{00}\bd)+\mathcal{O}(\varpi/T)$. For $\bW_0=\bW_Z|_{Z_0}$ put $\mathcal U_0=\sum_i(\bW_0)_{ii}[d_i-\zeta_i-\zeta_i\log(d_i/\zeta_i)]$, using $d_i$ at $\zeta_i=0$. In $\log\bd$ the gradient is $\bW_0(\bd-\bzeta)$ and the Hessian $\bW_0\diag(\bd)$ stays bounded along each step. Taylor expansion, $\varpi^2\le(\sup_t\eta_t)\varpi/T$ and complementarity give
\[
 \Delta\mathcal U_0\le-\lambda\varpi\|\bd-\bzeta\|^2-\varpi\bd^\op\bW_0(\bK_{00}\bzeta-\one)+C_0\varpi/T
 \le-\lambda\varpi\|\bd-\bzeta\|^2+C_0\varpi/T .
\]
Telescoping $1/T_t$ gives $\sum_{t\ge j}\eta_t/T_t^2\le(1+\sup_t\eta_t)/T_j$. Thus $\mathcal U_0$ stays bounded from its bounded initial value, keeping $d_i$ away from zero when $\zeta_i>0$. As before $\mathcal U_0^2\lesssim\|\bd-\bzeta\|^2$. For any $\tau>0$, choose the starting $T$ so the remaining positive error sums to less than $\tau$ and the decrease while $\mathcal U_0\ge\tau$ is at least $c\varpi\tau^2$. Since $\sum\varpi$ dominates the increase of $\log T$, any sufficiently long prefix reaches $\mathcal U_0<\tau$ by a uniform time and then stays below $2\tau$. Hence $\mathcal U_0\rightarrow0$ and $T\bp_{Z_0}\rightarrow\bzeta$.

Bounded steps and exponential decay give $\sum\eta\bp_{Z_+}=\mathcal{O}(1)$. Summing the Taylor remainders for $\log(1+\eta/T)$ gives $\sum\eta/T=\log T+\mathcal{O}(1)$, so splitting off a bounded prefix yields $\sum\eta\bp_{Z_0}=\bzeta\log T+o(\log T)$. Summing the exact recursion proves \eqref{eq:schur-law}. Active log probabilities stay bounded. If $\bj=\bzero$, then $\btheta=\ba$ and $\bomega=\bzero$. Expanding $\KL(\ba_g\Vert\bp_g)$ on the active entries gives $\sum_{c:a_{gc}=0}p_{gc}+\mathcal{O}(T^{-2})$ since the linear term is the missing mass. This limit is positive because $\bzeta=\bzero$ violates the inequalities on $Z_0=Z\ne\varnothing$. Arbitrarily high fixed confidence gives convergence in probability.
\end{proof}

\subsection{Bias within one cell}\label{app:bias}
On the unit ternary grid take $p=1$, $C=2$, $\bv=0$ and equiprobable $b=1,2$, with class one exactly at $b=2$. Every rounded classifier gives both inputs the same probability, optimally $1/2$. At class-one probability $u$ the mean first-score increment per unit step is
$(k_2(1-u)-k_1u)/2$. Hence \cref{thm:vi-prob} gives
\[
 \theta_1=\frac{\alpha+2\beta}{2\alpha+3\beta}\simeq0.568>\tfrac12,\qquad
 \mathcal L-\log 2\xrightarrow{\PP}-\tfrac12\log(4\theta_1(1-\theta_1))>0 .
\]
Training favors the label at the larger input. The Gram update predicts a first-score difference of $p_{\rm w}\nu^2(2-3u)/2$ per unit time, nonzero at $1/2$, although the scores always agree.

\subsection{Divergent loss when both classes occur in each cell}
Use the unit ternary grid, mask and coefficients of Section~\ref{sec:examples} and the following two-cell design.
Use $d=p=2$, $C=2$, and two cells of mass $1/2$. Within cell one let $\bX=(1,\pm t)$ with equal probabilities, for $0<t<1/2$. The conditional probabilities of class one at $-t$ and $+t$ are $3/4$ and $1/4$, respectively. In cell two let $\bX=(0,1)$ and give class one probability $u=\beta t/(8k_1)$. Although the perturbation now lies in the second active coordinate, $t<1/2$ keeps the first code equal to $w_1$ in cell one. The first-layer update still uses the second coordinate, allowing its correlation with the label in cell one to alter predictions in cell two.

\begin{proposition}[Positive definite cell response and growing loss]\label[proposition]{prop:diverge}
The cell kernel is $k_1 \bI_2$. Along any diverging cumulative time $S\le m^\gamma$ with fixed $0<\gamma<1/18$ and steps satisfying \eqref{eq:vistep},
\[
 \mathcal L/S \xrightarrow{\PP} u\,\beta t/16>0 .
\]
\end{proposition}
Training pushes the probability of class one in cell two toward zero even though that class occurs there. Loss grows linearly in cumulative step size.
\begin{proof}
The two first features are independent centered ternary codes. Thus $\bGamma=\nu \bI_2$, $\bLambda=\Lambda_0 \bI_2$, $\bF=\beta \bI_2$ and $\bar{\bK}=k_1 \bI_2$. The first column of $\bJ$ is $(0,-t/8)^\op$ and the other is its negative. The operator $\Kpi$ is $k_1 \bI_2/2$. In \eqref{eq:equilVI}, $\btheta_1=(1/2,1/2)$ and $\btheta_2=(0,1)$ give $\bw_1=0$, $w_{21}=\beta t/8-k_1u/2=\beta t/16$ and $w_{22}=-w_{21}$. The minimizing conditions hold since $w_{21}>w_{22}$ and $w_{11}=w_{12}$. The only positive slack is $\omega_{21}=2w_{21}$. By Theorem~\ref{thm:vi-prob}, $\bp\xrightarrow{\PP}\btheta$ as $m,S\rightarrow\infty$. More precisely, the cumulative norm of the probability errors is $\mathcal{O}_\afail(\eps S+\log(1+S))$ by summing the theorem with weights $\eta_k$ and using bounded steps. Divide \eqref{eq:latent-vi} by $S$ after summing. The scores divided by $S$ tend to $-\bw$, since initial scores are tight. Within each row the log normalizer $\log\sum_c\exp(f_{gc})$ differs from the maximum score by at most $\log C$. The slope of the true loss is therefore $\pi_2 u \omega_{21}=u\beta t/16$.
\end{proof}

\section{Last-iterate risk for growing sign designs}\label{app:spectral}
\begin{proof}[Proof of \cref{thm:spectral}]
\emph{Geometry.}
For independent standard normals $g_j$, put $Z=d^{-1/2}\sum_j g_j$ and $W=d^{-1/2}\sum_j Q(g_j)$. Sign and permutation symmetry give $\xi_{\bx}\stackrel{d}{=}Q(W)$ and $\bsens{\bx}=\tau\bx$ with $\tau=\E[ZQ(W)]$. The bivariate central limit theorem gives a Gaussian limit $(Z_G,W_G)$ with $\E W_G^2=\nu$ and covariance $\E[g_1Q(g_1)]$. Each rounding cell has positive limiting mass and null boundary, so all level masses and $\Gamma_0=\E\xi_{\bx}^2$ stay bounded below. Truncating at $|Z|=M$ costs $\mathcal{O}(M^{-1})$ in expectation since $Q$ is bounded and $\E Z^2=1$. Gaussian regression gives $\tau\rightarrow\E[g_1 Q(g_1)]\E[W_G Q(W_G)]/\nu>0$. Thus
\[
 K(\bx,\by)=\rho\Lambda(\bx,\by)+\chi\nu\rho\Gamma(\bx,\by)+\chi\nu^2\tau \bx^\op\by
\]
is positive semidefinite with bounded diagonal and $\chi\asymp1$. The feature $\sqrt{\chi\nu^2\tau}\,\bx$ gives the linear score bound, since the singular value decomposition of the $\sqrt{\mu(\bx)}$-weighted features identifies the $\mathcal H$ norm with the minimum coefficient norm.

On one representative per antipodal pair, the Gaussian forms defining $\bLambda$ are pairwise nonparallel. Proportional forms would imply proportional first features in mean square and hence proportional sensitivities $\tau\bx$. The hyperplane patches of Appendix~\ref{app:sign} thus force each coefficient in an almost sure linear relation of the rounded forms to vanish, proving strict positivity.

\emph{Spectral tail.}
Use noise stability on the uniform cube \citep[Sec.~2.4, Prop.~2.47]{odonnell} with orthonormal basis $\psi_J(\bs)=\prod_{j\in J}s_j$, $J\subseteq\{1,\ldots,d\}$. Simultaneous sign invariance gives
$K(\bs/\sqrt d,\bt/\sqrt d)=\sum_J b_J\psi_J(\bs)\psi_J(\bt)$
with $b_J\ge0$ by testing each $\psi_J$. Independently flipping each sign with probability $1/(2p_{\rm cut})$ gives $\bx'$ with
\[
 \E[K(\bx,\bx)-K(\bx,\bx')]=\sum_J b_J[1-(1-1/p_{\rm cut})^{|J|}]
 \ge(1-e^{-1})\sum_{|J|>p_{\rm cut}} b_J .
\]
Given $F$ flips the preactivations are $(U\pm V)/\sqrt d$, with independent signed code sums $U,V$ over unchanged and flipped positions. For $F\le d/2$ any interval of length $w$ captures $U$ with probability at most $C_0(w+1)/\sqrt d$. Indeed, a positive magnitude of mass $p_0>0$ occurs at least $p_0d/4$ times in $U$ except with probability $\mathcal{O}(1/d)$ by Chebyshev. Given magnitudes and other signs, these terms give fair independent signs at fixed spacing with largest atom $\mathcal{O}(d^{-1/2})$ by the central binomial estimate. A jump requires $U$ within $|V|$ of a scaled threshold. Since $\E[|V|\mid F]\le\sqrt{\nu F}$, $\E F=d/(2p_{\rm cut})$ and $\PP(F>d/2)\le1/p_{\rm cut}$,
$\E[\Gamma_0-\Gamma(\bx,\bx')]=\tfrac12\E(\xi_{\bx}-\xi_{\bx'})^2=\mathcal{O}(p_{\rm cut}^{-1/2})$. 
For the Gaussian pair defining $\bLambda$ put $q=\Gamma(\bx,\bx')/\Gamma_0$. For $q\ge0$ the midpoint has bounded density and is independent of the difference, so the crossing probability is at most a constant times the expected absolute difference, $\mathcal{O}(\sqrt{1-q})$. This bound is trivial for $q<0$. Cauchy--Schwarz gives $\E[\Lambda(\bx,\bx)-\Lambda(\bx,\bx')]=\mathcal{O}(p_{\rm cut}^{-1/4})$. The linear term costs $\mathcal{O}(1/p_{\rm cut})$, hence $\sum_{|J|>p_{\rm cut}}b_J=\mathcal{O}(p_{\rm cut}^{-1/4})$. Under any $\mu$ this sum is the trace of the positive degree-$>p_{\rm cut}$ remainder. The truncation has rank at most $r_{\rm cut}$, so the top $r_{\rm cut}$ eigenvectors capture at least its trace by expansion in the eigenbasis.

\emph{Removing the initial score.}
Since $\mu$ has mass one, the entrywise covariance error $\delta_m$ relative to $\nu\bLambda$ in Appendix~\ref{sec:path} bounds its operator norm and absolute trace. Let $\mathsf{Proj}$ retain the top $r_{\rm cut}$ eigenvectors of $\mathcal K$ with eigenvalues at least $1/S$. Since $\rho\bLambda\preceq\bK$ under $\mu$,
\begin{align*}
 \E\|\mathsf{Proj} \bff^0\|_{\mathcal H}^2/S &\le C r_{\rm cut}(\nu/(\rho S)+\delta_m),\\
 \E\|(\bI-\mathsf{Proj})\bff^0\|_{L^2(\mu)}^2
 &\le C\left(\nu(\mathcal{O}(p_{\rm cut}^{-1/4})+r_{\rm cut}/S)/\rho+(r_{\rm cut}+1)\delta_m\right).
\end{align*}
The first bound divides each projected variance by its eigenvalue times $S$. The second subtracts the projected trace. For $\bv=\bff^\dagger+(\bI-\mathsf{Proj})\bff^0\in \bff^0+\mathcal H$, the expected excess is at most $\risk(\bff^\dagger)-\risk_*$ plus half the second bound. Indeed initialization is centered and categorical variance bounds the log-sum-exp Hessian by one. Also $\|\bff^0-\bv\|_{\mathcal H}^2\le 2\|\mathsf{Proj} \bff^0\|_{\mathcal H}^2+2\|\bff^\dagger\|_{\mathcal H}^2$.

\emph{Conditional descent.}
Fix an initialization satisfying \cref{thm:resp} and any reused labels. Here $\E$ averages over batches and $\E_t$ conditions on the history before batch $t$. Write $F=\risk-\risk_*\ge0$ and use $\mathcal H$ norms. Eigenfunction expansion gives $\langle K(\cdot,\bx)\bu,\bw\rangle=\bu^\op\bw(\bx)$ and $\|K(\cdot,\bx)\bu\|\le\kappa\|\bu\|_2$. Thus on $\bff^0+\mathcal H$, $\nabla F(\bz)=\E_\mu K(\cdot,\bX)(\sm(\bz(\bX))-\ba(\bX))$ and $\nabla^2F\preceq\kappa^2\bI$.
Since the Frobenius budget is at most $4S$, \cref{thm:resp} gives $\bz_0=\bff^0$, $\bff_t=\bz_t+\be_t$ with $\sup_{\bx}\|\be_t(\bx)\|_2\le\eps$, and
\[
 \bz_{t+1}=\bz_t-\eta_t(\nabla F(\bz_t)+\bb_t+\boldsymbol{\zeta}_t),\qquad
 \|\bb_t\|\le b=\kappa\eps+\|\bb_{\rm lab}\|.
\]
For reused labels set $\bb_{\rm lab}=N^{-1}\sum_i K(\cdot,\bx_i)(\ba(\bx_i)-\be_{Y_i})$, zero otherwise. Independence and centering before conditioning give $\E\|\bb_{\rm lab}\|^2\le2\kappa^2\delta_N$. Softmax is $1$-Lipschitz, giving the remaining bias. The batch error $\boldsymbol{\zeta}_t$ is conditionally centered with second moment at most $2\kappa^2/B_t$ since sample gradients have norm at most $\sqrt2\kappa$.
For any comparator $\bw\in \bff^0+\mathcal H$ measurable at step $t$, convexity at $\bz_t$ and smoothness along $\bDelta=\bz_{t+1}-\bz_t$ give
\begin{align*}
 \E_t[F(\bz_{t+1})-F(\bw)]
 &\le\frac{\|\bz_t-\bw\|^2-\E_t\|\bz_{t+1}-\bw\|^2}{2\eta_t}
   +b\|\bz_t-\bw\|+\eta_t(b^2+2\kappa^2/B_t).
\end{align*}
Indeed substitute $\nabla F(\bz_t)=-\bDelta/\eta_t-\bb_t-\boldsymbol{\zeta}_t$ in the inner product against $\bz_{t+1}-\bw$. The residual $-\|\bDelta\|^2/(4\eta_t)-\langle \bb_t+\boldsymbol{\zeta}_t,\bDelta\rangle$ is at most $\eta_t\|\bb_t+\boldsymbol{\zeta}_t\|^2$ by completing the square.

\emph{From suffix averages to the last iterate.}
Let $A_s=U_s^{-1}\sum_{t=s}^{n-1}\eta_t\E F(\bz_{t+1})$. For a comparator known at $s$ set $a=\E F(\bw)$, $d_0^2=\E\|\bz_s-\bw\|^2$, $M=\max_{s\le t\le n}(\E\|\bz_t-\bw\|^2)^{1/2}$. Multiply by $\eta_t$, sum to any endpoint and use $F\ge0$ to obtain
$M^2\le d_0^2+2U_s a+2b U_s M+2b^2 U_s^2+2V_s$. 
Consequently $M\le C_0(d_0+\sqrt{U_s a}+bU_s+\sqrt{V_s})$. Summing over the whole suffix gives
$A_s-a\le d_0^2/(2U_s)+b M+b^2 U_s+V_s/U_s$. 
With $s=0,\bw=\bv$, bounding products by squares yields $A_0\le C_0(a+d_0^2/S+b^2 S+V_0/S)$. For $s<n-1$ repeat from $s+1$ with $\bw=\bz_{s+1}$, so $d_0=0$. Set $A_*=\max_s A_s$. If $A_{s+1}>A_s$, then $a=\E F(\bz_{s+1})<A_{s+1}$, hence
\[
 A_{s+1}-A_s=\frac{\eta_s}{U_s}(A_{s+1}-a)
 \le C_0\frac{\eta_s}{U_s}\left(b\sqrt{U_s A_*}+b^2 U_s+
                  \frac{V_{s+1}}{U_{s+1}}\right).
\]
The bound also holds for nonpositive differences. Since $\sum_s\eta_s/\sqrt{U_s}\le\int_0^S u^{-1/2}\,du=2\sqrt S$, summation and absorption of $C_0 b\sqrt{S A_*}$ give
\[
 \E F(\bz_n)=A_{n-1}\le A_*\le C_1\left(\E F(\bv)+\|\bff^0-\bv\|^2/S+b^2 S+\mathcal N_{\rm batch}\right).
\]
Equal steps give the stated variance bound by harmonic summation. On $L^2(\mu)$ the risk Hessian is bounded by one. Taking a unit gradient step and using $F\ge0$ gives $\|\nabla_{L^2} F(\bz)\|_{L^2}^2\le 2F(\bz)$, hence $F(\bff_n)\le2F(\bz_n)+\eps^2$ by smoothness. Integrate on the good initialization event and bound nonnegative comparator costs by their unconditional expectations. Markov's inequality and the vanishing failure probability prove \eqref{eq:spectral}.
\end{proof}

\section{Covariance and risk of minibatch updates}\label{app:stream}
\begin{proof}[Proof of \cref{thm:streamfloor}]
\emph{Step 1. Conditional recursion.}
Fix bounded initial logits on the event of \cref{thm:resp}. Every batch path satisfies $\mathcal V_n^{\rm sig}\le cS$. As in \eqref{eq:latent-vi}, write the centered scores as $\bff_t=\bz_t+\be_t$, absorbing fixed norm factors into $\eps$. Set
\[
 \bx_t=\bz_t-\bz_*,\qquad \bpsi(\bx)=\sm(\bz_*+\bx)-\btheta,\qquad
 \bp_t-\btheta=\bpsi(\bx_t+\be_t),\qquad \|\be_t\|\le\eps.
\]
Write $\E_t,\operatorname{Cov}_t$ for expectation and covariance given the history before batch $t$. The batch increment per unit step $\bupsilon_t$ satisfies
\[
 \bx_{t+1}=\bx_t+\eta \bupsilon_t,\qquad
 \E_t \bupsilon_t=-\Kpi \bpsi(\bx_t+\be_t),\qquad
 \operatorname{Cov}_t \bupsilon_t=\bOmega(\bp_t)/B_{\rm mb}.
\]
Single-observation increments are bounded affine functions of the probabilities, so $\bOmega$ is Lipschitz. Constants are uniform in $m,n,\eta,B_{\rm mb}$. Write $\overline Z=n^{-1}\sum_{t<n}Z_t$ and $\langle Z\rangle=\E\overline Z$.

\emph{Step 2. Bounds away from equilibrium.}
Define
\[
 V(\bx)=\sum_g W_{gg}\KL\big(\btheta_g\Vert\sm(\bz_*+\bx)_g\big),\qquad
 \widetilde{V}(\bx)=\min(V(\bx),1).
\]
We have $\nabla V=\bW\bpsi$ and a bounded Hessian with $\nabla^2V(0)=\bW\bJ_{\rm sm}\succ0$ on centered arrays. For centered $\bu$, $\log\sum_c e^{u_c}-\btheta_g^\op\bu\ge\min_c\theta_{gc}(\max_c u_c-\min_c u_c)$, giving at least linear growth outside a ball. Taylor expansion and the unique minimum give $V\asymp\|\bx\|^2$ on $V\le1$. Globally $\|\bpsi(\bx)\|^2\asymp\widetilde V(\bx)$ since $\bJ_{\rm sm}$ is invertible on centered arrays and centered logarithms give $\bx\rightarrow0$ whenever $\bpsi(\bx)\rightarrow0$.

Write $\Delta V=V(\bx+\eta \bupsilon_t)-V(\bx)$. The identity
$\sym(\bW \Kpi)=\bPi\sym(\bD_s\bar{\bK})\bPi\succ0$ yields
\[
 \E_t\|\bupsilon_t\|^2\lesssim \widetilde{V}+\eps^2+B_{\rm mb}^{-1},
 \qquad
 \E_t\Delta V\le\eta[-c_0\widetilde{V}+C_0(\eps^2+\delta_b)]
\]
for fixed $c_0,C_0>0$ and small $\eta$. The first bound uses conditional covariance and Lipschitz continuity. For the second, complete a square to bound $-\bpsi(\bx)^\op\bW\Kpi\bpsi(\bx+\be_t)$ by $-c\|\bpsi(\bx)\|^2+\mathcal{O}(\eps^2)$. The Taylor remainder costs $\mathcal{O}(\eta^2\E_t\|\bupsilon_t\|^2)$. Bounded increments also give
\[
 |\Delta V|\lesssim\eta,\qquad
 \E_t(\Delta V)^2\lesssim
 \eta^2(\widetilde{V}+\eta^2)(\widetilde{V}+\eps^2+B_{\rm mb}^{-1}).
\]
For $V\ge1$, Taylor expansion gives $\E_t e^{\Delta V}\le1-c_0\eta/2$ for large $m$. For $V<1$, $e^V$ increases by at most $\mathcal{O}(\eta)$. Iterating this affine bound gives $\sup_{t\le n}\E e^{V(\bx_t)}=\mathcal{O}(1)$, hence bounded endpoint second moments.

\emph{Step 3. Averaged moments.}
Summing the drift gives $\langle\widetilde V\rangle=\mathcal{O}(\delta_b)$ since $S^{-1}+\eps^2=o(\delta_b)$. Expand $(V+\Delta V)^{j+1}$ for $j=1,2$, use $|\Delta V|\lesssim\eta$, sum and drop the nonnegative terminal term. With $U=(\widetilde V+\eta^2)(\widetilde V+\eps^2+B_{\rm mb}^{-1})$,
\[
 \langle V^j\widetilde{V}\rangle\lesssim S^{-1}+(\eps^2+\delta_b)\langle V^j\rangle+\eta\langle(V+\eta)^{j-1}U\rangle.
\]
Since $U$ is bounded and $\langle U\rangle=\mathcal{O}(\delta_b+\eta^2/B_{\rm mb})$, the last term is $o(\delta_b)$ for $j=1$. Using $V^j\le\widetilde V+V^j\widetilde V$ and absorbing gives $\langle V\widetilde V\rangle=o(\delta_b)$ and $\langle V\rangle=\mathcal{O}(\delta_b)$. Thus the last term is $o(\delta_b)$ also for $j=2$, giving $\langle V^2\widetilde V\rangle=o(\delta_b)$. Hence
\[
 \langle\|\bx\|^2\rangle=\mathcal{O}(\delta_b),\qquad
 \langle\|\bx\|^3\one_{\{V\le1\}}\rangle=o(\delta_b),\qquad
 \langle(1+\|\bx\|^2)\one_{\{V>1\}}\rangle=o(\delta_b).
\]
For the middle bound use Cauchy--Schwarz with $\langle V\rangle=\mathcal{O}(\delta_b)$ and $\langle V^2\one_{\{V\le1\}}\rangle\le\langle V\widetilde V\rangle=o(\delta_b)$.

\emph{Step 4. The covariance equation.}
Write $o_1(\delta_b)$ for remainders with expected norm $o(\delta_b)$ over batches. Set $\bZ_n=\overline{\bx\bx^\op}$. Taylor expansion on $V\le1$ and the tail bound give
\[
 \overline{(\bp-\btheta)\bx^\op}={\bJ_{\rm sm}} \bZ_n+o_1(\delta_b),\qquad
 \overline{(\bp-\btheta)(\bp-\btheta)^\op}={\bJ_{\rm sm}} \bZ_n {\bJ_{\rm sm}}+o_1(\delta_b).
\]
The expected error on $V\le1$ is bounded by a constant times
$\langle\|\bx\|^3\one_{\{V\le1\}}\rangle+\eps\langle\|\bx\|\rangle+\eps^2=o(\delta_b)$.
Set $\bxi_t=\bupsilon_t-\E_t\bupsilon_t$. Conditional centering gives orthogonality across steps, hence
\begin{gather*}
 \E\|\overline{\bxi \bx^\op}\|_F^2
     \lesssim \frac{\delta_b}{n B_{\rm mb}}=o(\delta_b^2),\\
 \E\left\|\frac{\eta}{n}\sum_{t<n}
   (\bupsilon_t \bupsilon_t^\op-\E_t[\bupsilon_t \bupsilon_t^\op])\right\|_F^2
     \lesssim\frac{\eta^2}{n B_{\rm mb}}=o(\delta_b^2).
\end{gather*}
The second bound uses bounded $\bupsilon_t$ and
$\langle\|\bupsilon\|^2\rangle=\mathcal{O}(1/B_{\rm mb})$. Both limits follow from $S\rightarrow\infty$ and $B_{\rm mb}/n=\eta^2/(S\delta_b)\rightarrow0$. In the conditional second moment the outer product of the conditional mean costs $\mathcal{O}(\eta\delta_b)$ in mean norm after scaling by $\eta$ and averaging. For the covariance use Lipschitz continuity of $\bOmega$ and $\langle\|\bp-\btheta\|\rangle=\mathcal{O}(\sqrt{\delta_b})$. Thus
$\eta\overline{\bupsilon \bupsilon^\op}=\delta_b\bOmega(\btheta)+o_1(\delta_b)$.
Telescope $\bx_t\bx_t^\op$ and divide by $S$. The endpoint term is $\mathcal{O}(S^{-1})$ in mean norm, so
$\bH \bZ_n+\bZ_n \bH^\op=\delta_b\bOmega(\btheta)+o_1(\delta_b)$. 
On centered arrays $\bW\bJ_{\rm sm}\succ0$ and
$\sym(\bW\bJ_{\rm sm}\bH)=\bJ_{\rm sm}\sym(\bW\Kpi)\bJ_{\rm sm}\succ0$. Differentiating the squared $\bW\bJ_{\rm sm}$-norm of $e^{-t\bH}\bv$ gives exponential decay. Thus
$\bY\mapsto\int_0^\infty e^{-t\bH}\bY e^{-t\bH^\op}\,dt$
is bounded and inverts $\bY\mapsto\bH\bY+\bY\bH^\op$ by integration of the derivative. Hence $\bZ_n=\delta_b\bSigma+o_1(\delta_b)$ with $\bSigma\succeq0$.

\emph{Step 5. The true risk.}
The first-moment recursion gives
$\Kpi\overline{(\bp-\btheta)}=(\bx_0-\bx_n)/S+\overline{\bxi}$. 
The right side is $o_1(\delta_b)$ since $\E\|\overline{\bxi}\|^2=\mathcal{O}(1/(nB_{\rm mb}))=\mathcal{O}(\delta_b/S)$ and $S\delta_b\rightarrow\infty$. Also $\sym(\bW\Kpi)\succ0$ implies invertibility of $\Kpi$. On $V\le1$ probabilities stay uniformly positive. Expanding $\mathcal R$ at $\btheta$ gives gradient $(-\pi_g a_{gc}/\theta_{gc})_{gc}$, Hessian $\bR_a$ and remainder $\mathcal{O}(\|\bp-\btheta\|^3)$ with expected average $o(\delta_b)$ by Step 3. On $V>1$ the risk grows at most linearly in $\|\bx\|$ and the Taylor polynomial is bounded, so the tail also costs $o_1(\delta_b)$. The averaged linear term is negligible and the quadratic term gives \eqref{eq:streamfloor}. For $\btheta=\ba$, the categorical covariance satisfies
${\bJ_{\rm sm}}_g\diag(1/\btheta_g){\bJ_{\rm sm}}_g={\bJ_{\rm sm}}_g$, giving the simplified trace.

Increasing the fixed initial logit bound and applying Markov's inequality gives unconditional convergence in probability. For varying laws on fixed cells the conditional estimates are uniform given common input and response bounds, uniform positive lower bounds on $\pi_g$, $\theta_{gc}$ and $\lambda_{\min}(\sym(\bD_s\bar{\bK}))$, and diagonal scales bounded above and away from zero.
\end{proof}

\section{Limits of approximation by cumulative updates}\label{app:counter}
\subsection{A path selected after initialization in proportional dimension}
\begin{proof}[Proof of \cref{thm:adaptive-fail}]
Give each of $s\le\sqrt m/10$ selected triples initial signals $(5,5/2,5/2)/\sqrt m$ in the stated order, and put zero elsewhere. The total is at most one. The $4\be_i$ term determines every sign on the last two inputs, so the three inputs agree at both hidden layers. Within each triple the signed coefficients sum to zero, freezing $\bA,\bV$, while the signed input sum is $\be_i/\sqrt m$. Thus column $i$ of $\bU$ receives the unmasked increment $\bv/m$, where $\bv=\bB\bb=\bV^\op\bA\bb/\sqrt m$.

Within each triple, the terms containing $\Lambda$ and $\Gamma$ cancel in both kernels. The remaining sensitivity $\bsens{\bx_0}$ in $K$ has equal entries by permutation symmetry and norm at most one by Cauchy--Schwarz applied to $\E[(\bz^\op\bg)\xi_{\bx_0}]$ for each unit $\bz$. Its entries are therefore bounded by $1/\sqrt m$, as are those of the corresponding $\bx_0$ in $G^0$. All scalar factors are bounded since squared codes equal one. Either predicted margin change is $\mathcal{O}(s/m)$.

\paragraph{Selecting rows.}
A readout row $r$ is active if $(\bA\bb)_r=2s_r$ with $s_r\in\{-1,1\}$. Their number $n\sim\operatorname{Bin}(m,1/2)$ lies in $[m/3,2m/3]$ with probability tending to one. Given $\bA$, the $v_j$ are independent copies of $2R_n/\sqrt m$, where $R_l$ sums $l$ independent fair signs. For attainable $|a|\le3\sqrt l$, Stirling's formula gives
$\PP(R_l=a)=2^{-l}\binom{l}{(l+a)/2}=\sqrt{2/(\pi l)}\exp(-a^2/(2l)+\mathcal{O}(1/l))\ge c_0/\sqrt l$.
The error is uniform since the fourth-order term in the exponent is $\mathcal{O}(a^4/l^3)$.

There are order $\sqrt m$ attainable sums in $[\sqrt m/2,\sqrt m]$, so with high probability a positive fraction of $j$ satisfy $1\le v_j\le4$. Also $\sum_jv_j^2\le5m$ and $\max_j|v_j|\le m^{1/3}$ with high probability by Chebyshev's inequality and a fourth-moment union bound, using $\E[v_j^2\mid\bA]=4n/m$ and $\E R_n^4=3n^2-2n$. Reveal $\bA,\bv$ and the signs of $\bU$. A row with $1\le v_j\le4$ is eligible if its signs sum to $-1$. Given $\bA,\bv$, the mass bound at $l=m$ gives conditional mean at least $2c_1\sqrt m$ for the count, and independence bounds the variance by the mean. Thus at least $c_1\sqrt m$ rows qualify with high probability.

\paragraph{Isolating a single flip.}
Column $i$ isolates eligible row $j$ if $-1/(2m)<U_{ji}<0$ and $|U_{ki}|>|v_k|/m$ for every $k\ne j$. Given these signs, $\bA$ and $\bv$, the $|U_{ki}|$ remain independent absolute standard normals. For each negative sign in row $j$, the isolation probability $p_{ij}$ is at least $c_2/m$. The first test has probability of order $1/m$ by the density at zero. The others have joint probability at least
$\prod_{k\ne j}(1-|v_k|/m)\ge\exp(-2\sum_k|v_k|/m)\ge e^{-2\sqrt5}$
by the density bound, the maximum bound and Cauchy--Schwarz.
Each eligible row has $(m+1)/2$ negative signs, so independence across columns gives a uniformly positive chance of isolation. Since $v_j\ge1$, a column can isolate at most one such row. The probability that rows $j,k$ both miss is
$\prod_i(1-p_{ij}-p_{ik})\le\prod_i(1-p_{ij})\prod_i(1-p_{ik})$.
Thus success indicators have nonpositive pairwise covariances, and their sum has variance at most its mean. With probability tending to one, choose $s=\lfloor c_3\sqrt m\rfloor$ successful rows and one isolating column per row for a fixed sufficiently small $0<c_3<1/10$. Break ties by index, using only $(\bA,\bv,\bU)$. Only the isolated entry in each selected column flips sign, since its mask is open and all other entries stay clear of zero. The target code vector $\Xf$ becomes $\Xf'$ after exactly $s$ flips from $-1$ to $+1$.

\paragraph{Signed readout.}
Condition on $(\bA,\bv,\bU)$ on this event, using subscript $*$ for conditional probabilities and moments. On active rows set $y_{rj}=s_rV_{rj}$ and $\by_r=(y_{rj})_{j=1}^m$. Conditioning the independent sign columns on their sums leaves them independent, each uniform with prescribed mean $\delta_j=\sqrt m\,v_j/(2n)$. Thus $\sum_j\delta_j^2\le12$, $\max_j|\delta_j|=o(1)$, and $c_4/\sqrt m\le\delta_j\le c_5/\sqrt m$ on flipped coordinates. Odd $m$ excludes ties. The margin change equals $2m^{-1/2}\sum_{r\ {\rm active}}F(\by_r)$, where
$F(\by)=\operatorname{sign}(\by^\op\Xf')-\operatorname{sign}(\by^\op\Xf)$.

Flip coordinates one at a time in a fixed row. Independence within the row makes the expected sign increment at $j$ equal to $2\delta_j$ times the probability that the other $m-1$ signed terms sum to zero. Under fair signs this tie has probability at least $c_0/\sqrt{m-1}$. Given the tie, simultaneous reversal preserves the fair law, so each sign has mean zero. By Jensen's inequality the mean likelihood ratio of the biased law to the fair law, conditional on this tie under fair signs, is at least
$\exp(\tfrac12\sum_{k\ne j}\log(1-\delta_k^2))\ge e^{-12}$,
by taking logs of $\prod_{k\ne j}(1+\delta_k y_k)$. Summing yields conditional mean margin change at least $c_6s/\sqrt m$.

Split $\by^\op\Xf=Y+Z$ over unchanged and flipped coordinates. These sums are independent, $\E_*|Z|\le\sqrt s+c_5s/\sqrt m$, and a change requires $|Y|\le|Z|$. Each factor in the characteristic function $\E_* e^{\mathrm i\theta Y}$ has squared modulus $1-(1-\delta_j^2)\sin^2\theta$. By Fourier inversion every atom is bounded by the average of $\exp(-c_7m\sin^2\theta)$ over $[-\pi,\pi]$, of order $m^{-1/2}$ since $\sin\theta\ge2\theta/\pi$ on $[0,\pi/2]$. Hence $\operatorname{Var}_*F\le4\PP_*(|Y|\le|Z|)=\mathcal{O}((1+\sqrt s)/\sqrt m)=o(1)$.

Across distinct active rows the standardized signs $(y_{rj}-\delta_j)/\sqrt{1-\delta_j^2}$ have correlation $-1/(n-1)$ by exchangeability and their zero column sum. Within a row their products over subsets $J$ form an orthonormal basis by independence and dimension $2^m$. Expand $F-\E_*F$ in this basis with coefficients $a_J$. Column independence cancels terms for unequal subsets, giving
\[
 |\operatorname{Cov}_*(F(\by_r),F(\by_{r'}))|
 =\left|\sum_{J\ne\varnothing}a_J^2(-1/(n-1))^{|J|}\right|
 \le\operatorname{Var}_*F/(n-1)\qquad(r\ne r').
\]
The conditional margin variance is at most $8n\operatorname{Var}_*F/m=o(1)$. Chebyshev's inequality and the positive mean bound prove the claim.
\end{proof}

\subsection{Changes after a closed sequence of updates}\label{app:loop}
\begin{proof}[Proof of \cref{prop:loop}]
Since $Q(w)=Q(2w)=w$ on the ternary grid, the two signals cancel at every step in the upper layers, fixing $\bA,\bV$. Their first moment equals the signal at input $2$. Put $\ba=\bA^0\bb$, $\bv=(\bV^0)^\op\ba/\sqrt m$. An open first shadow $u=U_j^0$ moves toward $u+\tau v_j$. The shadow retraces the path unless the outward leg reaches the mask boundary. In that case the shadow freezes with the sign of the unmasked endpoint. Initially closed shadows never move. The final code at either input is
\[
 \psi(u,h)=
 \begin{cases}
 \operatorname{sign}(u+\tau h),&|u|<1,\quad |u+\tau h|\ge1,\\
 Q(u),&\text{otherwise},
 \end{cases}
 \qquad h=v_j .
\]
For standard normal $G$ put $r(h)=\E\psi(G,h)$ and $s_2(h)=\E\psi(G,h)^2$. For $h\ge0$, integrating over changed codes gives
$r(h)=\int_{\max(-1,1-\tau h)}^1(1-Q(u))\varphi_1(u)\,du$.
Replacing $Q$ by $Q^2$ gives $s_2(h)-\nu$. By symmetry $r$ is odd and $s_2$ even. Both are Lipschitz, and $r$ is nondecreasing and continuously differentiable except at finitely many corners, with positive derivative on an open interval.

Couple widths by taking the first $m$ rows of an infinite readout. Condition on a realization where the empirical law of $a_i$ converges to that of $a_\circ=Q(G_1)-Q(G_2)$ for independent standard normals, an almost sure event. The columns of $\bV^0$ remain independent and identically distributed. Even after deleting up to two summands, $v_j\Rightarrow Z\sim \mathcal{N}(0,2\nu^2)$ by Lindeberg's theorem. The summands are independent, centered and bounded by $4/\sqrt m$, with total variance tending to $\nu\E a_\circ^2=2\nu^2$. By conditional independence the fraction with $U_j^0\in(-1,-1/2)$ and $\tau v_j>2$ converges in probability to $\PP(-1<G<-1/2)\PP(\tau Z>2)>0$. Each crosses both thresholds before freezing.

In column $j$, abbreviate $(V_{ij}^0,U_j^0,v_j)$ by $(V_i,U,v)$ and put $D_i=V_i\psi(U,v)$. Uniformly in row indices, for $i\ne l$,
\[
 \sqrt m\,\E[D_i\mid\ba]=\mu a_i+o(1),\qquad
 \E[D_i^2\mid\ba]=s^2+o(1),\qquad \E[D_iD_l\mid\ba]=o(1),
\]
where $\mu=\nu\E r'(Z)>0$ and $s^2=\nu\E s_2(Z)>0$ (closed shadows alone give positive variance). Indeed, subtract $V_i r(v_{-i})$ in expectation, where $v_{-i}=v-a_iV_i/\sqrt m$ is independent of $V_i$. The scaled difference $V_i\sqrt m\,[r(v)-r(v_{-i})]$ is bounded and differs from $a_iV_i^2r'(v_{-i})$ by $o(1)$ uniformly outside fixed neighborhoods of the corners. Those neighborhoods have arbitrarily small limiting probability. For the other moments delete the corresponding one or two terms from $s_2(v)$ at cost $\mathcal{O}(m^{-1/2})$ and use independence. The row type $a_i$ has only five possible values.

Summing $D_i$ over columns and dividing by $\sqrt m$ gives the final preactivation in row $i$. For each pair of distinct rows, the multivariate central limit theorem for bounded centered column pairs gives independent limiting normals of means $\mu a_i,\mu a_l$ and variance $s^2$ along each fixed type pair. Thresholds have zero Gaussian probability, so rounded means and products converge. The variance of the average of $a_i$ times the final rounded activation tends to zero, since diagonal terms cost $\mathcal{O}(1/m)$ and off-diagonal covariances vanish uniformly. Its limiting mean is $c_\tau=\E[a_\circ Q(\mu a_\circ+sG)]>0$ for independent $G$, since Gaussian averaging makes the odd staircase strictly increasing and $\PP(a_\circ\ne0)>0$. The initial margin is bounded in probability by its second moment, using readout independence. Removing the conditioning gives the limit. Both linear predictions vanish by cancellation.
\end{proof}

\section{Separation of sign inputs}\label{app:sign}
\begin{proof}[Proof of \cref{sign}]
Signed permutations preserve the Gaussian law and commute almost surely with weight rounding. Hence $\Gamma_{ii}$ and $\chi_i$ are constant across examples. Flip signs of $\bg$ where $\bx_i$ vanishes and permute the remaining coordinates after orienting the inputs positively. These symmetries give $\bsens{i}=\E[\bg\xi_i]=\tau\bx_i$ with common $\tau$. Condition on all but one oriented active coordinate $Y$. Its feature $a(Y)$ is nondecreasing, so for an independent copy $Y'$,
$2\operatorname{Cov}(Y,a(Y))=\E[(Y-Y')(a(Y)-a(Y'))]\ge0$.
For at least one coordinate strict inequality holds with positive probability. Join two code vectors with different features by single-coordinate changes. Some edge changes the feature and both endpoint cells have positive Gaussian mass. Summing with the positive input magnitudes gives $\tau\|\bx_i\|^2>0$.

Factor $\nu\bGamma$ so $z_i=\bl_i^\op\by$ with $\by$ standard Gaussian of dimension $\operatorname{rank}(\bGamma)$. The $\bl_i$ are nonzero and pairwise nonparallel. Indeed $\|\bl_i-a\bl_j\|^2=\nu\E[(\xi_i-a\xi_j)^2]$, so parallelism would force proportional sensitivities, contrary to equal input norms and $\bx_i\ne\pm\bx_j$. Each plane $\bl_i^\op\by=t$ has a patch disjoint from all other threshold planes, since a finite union of proper affine subspaces cannot cover the plane. The same argument covers a single input in dimension one. A small ball there has two open halves with constant codes and positive Gaussian mass. Subtract any almost sure relation $\sum_j c_jQ(z_j)=0$ across the two halves to get $c_i\Delta Q(t)=0$. Thus $\bLambda\succ0$. In \eqref{kernel}, $\rho>0$ and the remaining terms are positive multiples of $\bGamma$ and the input Gram matrix, so $\bK\succ0$.
\end{proof}

\section{The initial Gram matrix and the ternary examples}\label{app:constants}
\subsection{The initial Gram prediction}\label{sec:gram}
\begin{proof}[Proof of \eqref{gram}]
For class $c$, the unmasked STE derivatives in readout column $c$, the middle layer and the first layer of \eqref{updates} are $(\Hf_i^0)_r/\sqrt m$, $A^0_{rc}(\Xf_i^0)_j/m$ and $B^0_{jc}x_{i\ell}/\sqrt m$. Each unmasked block depends only on the other two matrices. Conditional on them, its squared masks are independent, bounded and have mean $p_{\mathrm w}$. The sums of squared coefficients multiplying these masks in each Gram entry are $\mathcal{O}(1/m)$, $\mathcal{O}(1/m^2)$ and $\tO(1/m)$ by bounded codes, $\|\bB^0\|_\infty=\tO(1)$ from Appendix~\ref{sec:path}, and bounded input norms. Conditional bounded-sum concentration thus allows replacement by $p_{\mathrm w}$ with error $\tO(m^{-1/2})$, even uniformly over $C^2 4^d$ pairs in Section~\ref{sec:spectral}. For inputs $i,j$ and classes $c,c'$ the unmasked contributions are
\[
 \one_{\{c=c'\}}\frac{(\Hf_i^0)^\op\Hf_j^0}{m},\quad
 \frac{((\bA^0)^\op\bA^0)_{cc'}}{m}\frac{(\Xf_i^0)^\op\Xf_j^0}{m},\quad
 \frac{((\bB^0)^\op\bB^0)_{cc'}}{m}\bx_i^\op\bx_j .
\]
By \eqref{eq:moms} the sum after mask replacement is $\one_{\{c=c'\}}G^0_{ij}+\tO(m^{-1/8})$. Both vectors in this inner product use the surrogate derivative. \Citet[Eqs.~(6)--(7)]{eilers2024} pair the forward derivative with a backward surrogate.
\end{proof}

\subsection{The three inputs and the learning-rate cutoff}\label{app:failure}

\begin{proof}
Fix a comparison $\alpha=(i,c)$ and put $C_1=\bar\beta/\pi_{\min}\ge1$. The difference $\zeta_{\alpha,k}=u_{\alpha,k}-\tilde u_{\alpha,k}$ is a martingale. Since $\beta_{i,t}\le C_1\pi_i$ and $\pi_ip_{ic,t}\le1$, the conditional second moment of one increment is at most
\[
 \eta_t^2C_1^2(\pi_ip_{ic,t})^2\le C_1^2\bar\eta\,\eta_t\pi_ip_{ic,t}.
\]
The sum of these conditional second moments up to step $k$ is therefore at most $C_1^2\bar\eta\,\tilde u_{\alpha,k}$. For $j\ge0$ stop at the last $k$ with $\tilde u_{\alpha,k}\le2^j$. This index is a stopping time, because $\tilde u_{\alpha,k+1}$ is $\mathcal F_k$-measurable. By Doob's inequality, $|\zeta_\alpha|$ exceeds $A2^{2j/3}$ before the stopping time with probability at most
\[
 \frac{4C_1^2\bar\eta\,2^j}{A^22^{4j/3}}=\frac{4C_1^2\bar\eta}{A^2}\,2^{-j/3}.
\]
The sum over $j\ge0$ and over the $N(C-1)$ comparisons is at most $\afail/2$ if $A$ is large. Outside this event, $|\zeta_{\alpha,k}|\le A\max\bigl(1,2^{2/3}\tilde u_{\alpha,k}^{2/3}\bigr)\le2A(1+\one^\op\tilde\bu_k)^{2/3}$, which is \eqref{eq:signalnoise}. Summing over the comparisons,
\[
 \one^\op\bu_k\ge\one^\op\tilde\bu_k-2AN(C-1)\bigl(1+\one^\op\tilde\bu_k\bigr)^{2/3}.
\]
The last term is at most $\frac12\one^\op\tilde\bu_k+C'_\afail$ by Young's inequality.
\end{proof}
\begin{proof}[Proof of \cref{thm:criterion}]
Intersect $\{\|\bmu^0\|_\infty\le B_0\}$ with the event of \cref{response} for a budget $m^{\gamma'}$, $\gamma<\gamma'<1/18$, and take $m$ so large that $\eps\le1$. Since $\bu_k\ge0$,
\[
 \bomega^\op\bmu_k\le B_0+1+(\bP^\op\bomega)^\op\bu_k ,
\]
and some margin $\mu_{\alpha,k}$ is at most the right side. The loss satisfies $\Lip_k\ge\pi_{\min}\log(1+e^{-\mu_{\alpha,k}})$, which proves (i).

Under the condition of (ii), $\mu_{\alpha,k}\le B_0+1-\kappa_0\one^\op\bu_k$. Because $\log(1+e^{-z})\ge-z$,
\[
 \Lip_k\ge\pi_{\min}\bigl(\kappa_0\one^\op\bu_k-B_0-1\bigr).
\]
At every step some margin is at most $B_0+1$, so the weighted probability of the wrong classes is at least $g$. Full batches therefore give $gS_k\le\one^\op\bu_k\le S_k$, which proves (ii).

For minibatches let $\tilde\bu_k$ be the sum of the conditional means of the increments. Then $\one^\op\tilde\bu_k\ge gS_k$. By \eqref{eq:signalnoise} there is a constant $C'_\afail$ such that, with probability at least $1-\afail/2$, $\one^\op\bu_k\ge\frac12\one^\op\tilde\bu_k-C'_\afail$ for all $k$. The signal stays within the budget, because $\one^\op\bu_k\le N\bar\beta S_k\le m^{\gamma'}$ for large $m$. Hence (iii) holds with $C_\afail=\kappa_0C'_\afail+B_0+1$.
\end{proof}

\begin{proof}[Proof of \cref{thm:failure} and the cutoff]
For any sign row, $|5\zeta_j|>4$ gives $\sgn(5\zeta_j-4\zeta_3)=\sgn(5\zeta_j)=\zeta_j$ for $j=1,2$. The shared third sum is odd. Thus all first codes agree, and so do all later codes, scores and losses. First compute the kernel on $\mathcal X'$.
Put $s=\sqrt{2/\pi}$. For independent uniform signs $\boldsymbol\zeta$, the first two codes are $\zeta_1,\zeta_2$, and the third is the majority of $-\zeta_1,-\zeta_2,\zeta_3$. No sum ties. Averaging the eight patterns gives $\Gamma_{ii}=1$, $\Gamma_{12}=0$, $\Gamma_{13}=\Gamma_{23}=-1/2$ and $\bsens{i}/s=\E[\boldsymbol\zeta\xi_i]$ equal to $\be_1,\be_2,(-1,-1,1)^\op/2$. Also $\nu=1$, $\rho=\chi_i=s$. By rotational symmetry two Gaussian signs disagree with probability $\arccos(\Gamma_{ij})/\pi$, so $\Lambda_{ii}=1$, $\Lambda_{12}=0$, $\Lambda_{13}=\Lambda_{23}=-1/3$. Both moment matrices are positive definite by their Schur complements, hence so is \eqref{gram}. Multiplying $\Delta\bM$ by $a$ in \eqref{eq:steps} costs at most a fixed factor in the budget. Thus $\bP=2\bK(a)$ with
\[
 \bK(a)=s\bLambda+s^2\bGamma+a s^2
 \begin{pmatrix}5&0&-5\\0&5&-5\\-9/2&-9/2&11/2\end{pmatrix}
 =\begin{pmatrix}u&0&-v\\0&u&-v\\-w&-w&z\end{pmatrix}.
\]
At $a=1$ the row $(1,1,7/5)\bK$ has first two entries $8s/15-s^2$ and last entry $11s/15-19s^2/10$. Multiplication by $10/17$ gives $\bomega^\op\bP$ for the normalized weights, with maximum below $-0.124$.

All four scalars are positive. Set $D(a)=uz-2vw$. The constant term is positive by stability at zero and the quadratic coefficient is $-35s^4/2$, so there is exactly one positive root $a_*$. Below the root $\diag(1,1,v/w)\bK$ is symmetric positive definite by the Schur complement. Solving $2\bK\bq=\one$ gives $q_1=q_2=(z+v)/(2D)$ and $q_3=(u+2w)/(2D)$, proving positivity and divergence of the sum. At and above the root, choose $(1,1,t)$ with $u/w\le t\le 2v/z$, strictly inside when possible, and normalize. All column sums have the required signs. For the Gram calculation solve $2\bG^0\bq=\one$ with $p_{\rm w}=\operatorname{erf}(1/\sqrt2)$, obtaining $q_1=q_2\in(.045040,.045041)$, $q_3\in(.064524,.064525)$. Direct substitution using $0.79788456080<s<0.79788456081$ and $0.68268949213<p_{\rm w}<0.68268949214$ gives the stated intervals and $0.65262<a_*<0.65263$. The bounds follow by squaring for $s$ and integrating the alternating series for $s e^{-x^2/2}$ over $[0,1]$ through degrees 22 and 24.
\paragraph{Why the first training set converges.}
For the two inputs with last coordinate zero in Section~\ref{sec:intro}, all first codes, hence $\bGamma,\bLambda$ and the sensitivities, are unchanged. At $a=1$ only $K_{31}$ and $K_{32}$ increase, each by $2s^2$ from \eqref{kernel}. Thus $w$ becomes $w_0=s/3+3s^2$ while $u,v,z$ stay fixed. The same bounds on $s$ give $uz-2vw_0>6$. Hence $\diag(1,1,v/w_0)$ certifies diagonal stability, and \cref{main} applies. Explicitly,
$u=s+6s^2$, $v=s/3+11s^2/2$, $z=s+13s^2/2$. Substituting $w_0$ for $w$ in the solution above gives $2.06130<2q_1+q_3<2.06131$. In $2\bG^0\bq=\one$ use $\bG^0=p_{\rm w}(\bLambda+\bGamma+\bX\bX^\op)$ with input rows $\bX$ from $\mathcal X$. The same enclosures give $q_1=q_2\in(.599695,.599696)$ and $q_3\in(.598427,.598428)$. Parts (ii)--(iii) now follow from \cref{main,thm:batch,thm:criterion}. By \eqref{updates}, the updates of the last two layers depend on the inputs only through the first codes, which agree by (i). With a frozen first layer the two runs therefore coincide. For frozen first weights, omit the first-layer update in the uniform response proof, equivalently set $\Delta\bM=0$ throughout. For a fixed factor $a$ use $a\Delta\bM$. The subsequent loss arguments use only the resulting margin response.
\end{proof}

\paragraph{A positive response without diagonal stability.}
Take sign rounding and the same binary labels on rows $(1,-3,5),(-5,-1,5),(4,3,0)$. Averaging the eight sign rows as above gives
\[
 \bK=\begin{pmatrix}u&v&0\\s/3+4s^2&z&-s/3-4s^2\\s^2&-v&s+5s^2\end{pmatrix}.
\]
The same interval for $s$ gives $-7.12<\det\bK<-7.11$, precluding diagonal stability. To check \eqref{lcp}, solve $2\bK_{JJ}\bq_J=\one$ on each proposed nonempty support $J$, setting other coordinates to zero. The pair determinants in lexicographic order lie in $(12,13),(18,19),(9,10)$. Substitution gives minimum outside slack below $-0.8$ for each singleton and below $-0.99$ for $J=\{1,2\},\{1,3\}$. Full support gives $q_2<-1$. For $J=\{2,3\}$, $.37514<q_2<.37516$, $.48061<q_3<.48063$ and $r_1>1.82$. Thus the unique solution gives $\bP\bq\ge\one$ and sum about $0.856$.
\subsection{The unequal-norm certificate}\label{sec:asymcert}
\begin{proof}[Proof of \cref{prop:asym} for $\bb=(4,2,2,4)^\op$]
For $\bg\sim \mathcal{N}(\bzero,\bI_4)$ set $\bomega=Q(\bg)$ and $z_i=\bomega^\op\bar{\bx}_i$ in \eqref{designs}. Since $z_i\in\tfrac12\mathbb Z$ and ties round away from zero, $\xi_i=\sgn z_i$ for all $b_i\ge1$, with $\sgn 0=0$. Let $\Phi$ be the standard normal distribution function. Then $\nu=2\Phi(-1/2)$, $\rho=2\varphi_1(1/2)$ and $p_{\mathrm w}=2\Phi(1)-1$. Each code with $k$ nonzeros has mass $(\nu/2)^k(1-\nu)^{4-k}$. Integrating $-\varphi_1'$ above $1/2$ and using symmetry gives $\E[\bg\mid\bomega]=\rho\bomega/\nu$. By Appendix~\ref{app:sign}, $\bsens{i}=\tau\bar{\bx}_i$. Projection onto $\bar{\bx}_i$ gives
\[
 \tau=(\rho/\nu)\E|z_i|,\qquad g_0=\Gamma_{ii}=\E\sgn^2z_i,\qquad
 g_1=\Gamma_{12}=\E[(\sgn z_1)(\sgn z_2)].
\]
Signed permutations identify every pair of inner product $1/2$ with rows $1,2$. For an orthogonal pair, orient the first row positively and exchange the positive and negative positions of the second. The permutation negates only the second sum, so the cross moment vanishes. Put $z_{\rm cut}=1/(2\sqrt{\nu g_0})$, $\varrho=g_1/g_0$. Each second-layer Gaussian coordinate has variance $\nu g_0$, giving
\[
 \chi=\frac{2\varphi_1(z_{\rm cut})}{\sqrt{\nu g_0}},\qquad
 \Lambda_{11}=2\Phi(-z_{\rm cut}),\qquad
 \Lambda_{12}=\int_0^\varrho
 \frac{e^{-z_{\rm cut}^2/(1+t)}+e^{-z_{\rm cut}^2/(1-t)}}{\pi\sqrt{1-t^2}}\,dt .
\]
Indeed, direct differentiation of the bivariate standard normal density $f_t(y,z)$ at correlation $t$ gives $\partial_t f_t=\partial_y\partial_z f_t=[t/(1-t^2)+(y-tz)(z-ty)/(1-t^2)^2]f_t$. Integration over upper quadrants leaves the lower-corner density, since a polynomial times a decaying Gaussian dominates the derivatives locally uniformly in $|t|<1$. For a standardized coordinate $y$, the code equals $\one_{\{y>z_{\rm cut}\}}+\one_{\{y>-z_{\rm cut}\}}-1$ almost surely. Marginals are fixed and the product mean at independence is zero. Summing the four corner densities and integrating in $t$ yields the formula.

In \eqref{kernel} the first two terms sum to $(\alpha-2\zeta)\bI+2\zeta\bR\bR^\op$, and $(\bsens{i})^\op\bx_j=\tau b_j\bar{\bx}_i^\op\bar{\bx}_j$. Substitution gives \eqref{eq:factorR} and $K_{21}-K_{12}=\beta>0$. Group indices as $(1,4),(2,3)$. The diagonal blocks are $k_{11}\bI_2,k_{22}\bI_2$ and the off-diagonal blocks have constant entries $k_{12},k_{21}$, respectively. For $\bK$ and $\bG^0$ the tuples $(k_{11},k_{22},k_{12},k_{21})$ are
\[
 (\alpha+4\beta,\alpha+2\beta,\zeta+\beta,\zeta+2\beta),\qquad
 (\alpha'+16\beta',\alpha'+4\beta',\zeta'+4\beta',\zeta'+4\beta'),
\]
where \eqref{gram} gives $(\alpha',\beta',\zeta')=p_{\rm w}(\Lambda_{11}+\nu g_0,\nu^2,\Lambda_{12}+\nu g_1)$. Differences within each group yield eigenvalues $k_{11},k_{22}$ of the symmetric part. Normalized group sums give a block with the same diagonal and off-diagonal $k_{12}+k_{21}$. Its smaller eigenvalue is the minimum,
\[
 \lambda_-=\tfrac12\left[k_{11}+k_{22}-\sqrt{(k_{11}-k_{22})^2+4(k_{12}+k_{21})^2}\right].
\]
In the order of Section~\ref{sec:compare}, take $\bq=(q_1,q_1,q_2,0,q_2,0,q_1,q_1)^\op$. The weighted contrasts at $1,4$ are each $q_1(2\be_1-\be_2-\be_3)$ and at $i=2,3$ are $q_2(\be_i-\be_1)$. Taking class differences after block multiplication gives $3k_{11}q_1-3k_{12}q_2=1$, $-6k_{21}q_1+2k_{22}q_2=1$ on the active coordinates and $k_{22}q_2$ on both inactive ones. Thus
\[
 \Delta_{\det}=6k_{11}k_{22}-18k_{12}k_{21},\qquad
 q_1=\frac{2k_{22}+3k_{12}}{\Delta_{\det}},\qquad q_2=\frac{3k_{11}+6k_{21}}{\Delta_{\det}}.
\]

\paragraph{Interval certificate.}
We enumerate all $81$ codes, round endpoints outward on a $10^{-36}$ grid and bracket Machin's formula with $24$ and $25$ arctangent terms and $e^{-x}$ on $[0,1]$ with degree-$23$ and degree-$24$ Taylor bounds, integrated for normal probabilities. For $0\le t\le\varrho\le0.4$ and $z_{\rm cut}^2\le0.54$, the two exponentials and $(1-t^2)^{-1/2}$ have absolute bounds through derivative order two of $(1,1.5,7.25)$ and $(1.1,0.53,2.1)$, respectively. Thus the integrand's second derivative is bounded by $16$ and the $4096$-panel midpoint error by $16(0.4)^3/(24\cdot4096^2)$. The certified bounds are
\[
\begin{aligned}
 0.75662244&<g_0<0.75662246,& 0.27927285&<g_1<0.27927287,\\
 0.70230423&<\tau<0.70230425,& 0.13823409&<\Lambda_{12}<0.13823411,\\
 0.62066095&<\alpha<0.62066098,& 0.23892424&<\beta<0.23892426,\\
 0.20574725&<\zeta<0.20574726,& 0.18414632&<\lambda_-(\bK)<0.18414633 .
\end{aligned}
\]
Full interval propagation gives $\Delta_{\det}>0$ in both cases, $\lambda_-(\bG^0)>0.285$, and
\[
 \begin{array}{c@{\quad}ccc}
 &q_1&q_2&k_{22}q_2\\
 \bK&(0.71793707,0.71793709)&(1.79546582,1.79546586)&>1.97\\
 \bG^0&(0.35536924,0.35536926)&(1.09492144,1.09492146)&>1.83
 \end{array}
\]
Thus both candidates satisfy \eqref{lcp} and are unique by Section~\ref{sec:law}. Summing $4q_1+2q_2$ gives $|\cK-6.46268|<10^{-5}$ and $|\cG-3.61132|<10^{-5}$.
\end{proof}

\subsection{Scaling the input rows}\label{sec:scaling}
\begin{proof}[Proof of \cref{prop:gap}]
For $b\bO$ with $b\ge1$, the first-layer codes are unchanged and all distinct rows are orthogonal. The symmetry argument of Appendix~\ref{sec:asymcert} gives $\bGamma=g_0\bI$ and sensitivities $\tau\bO_{i,:}^\op$. Thus the second-layer Gaussian coordinates are independent and their codes centered, giving $\bLambda=\Lambda_{11}\bI$. Equations \eqref{kernel} and \eqref{gram} yield $(\alpha+\beta b)\bI$ and $(\alpha'+\beta'b^2)\bI$ with the same four positive coefficients as in Appendix~\ref{sec:asymcert}. For a scalar matrix $\kappa\bI$, each pair of contrasts has Gram block $\kappa\left(\begin{smallmatrix}2&1\\1&2\end{smallmatrix}\right)$ and cross-example blocks vanish. Hence all eight comparison weights equal $1/(3\kappa)$, their sum is $8/(3\kappa)$, and $\cK/\cG=(\alpha'+\beta'b^2)/(\alpha+\beta b)\rightarrow\infty$.
\end{proof}
\begin{proof}[Proof of \cref{prop:asym} for general multipliers]
The moment calculation in Appendix~\ref{sec:asymcert} applies to all $b_i\ge1$. The factorization in \eqref{eq:factorR} therefore gives $K_{21}-K_{12}=\beta(b_1-b_2)/2$. For $\bD_0=\diag(2\zeta+\beta b_i)\succ0$ the bound $\alpha-2\zeta>0.209$ gives
\[
 \bD_0\bK=(\alpha-2\zeta)\bD_0+(\bD_0\bR)(\bD_0\bR)^\op\succ0.
\]
Divide $\bD_0$ by its smallest diagonal entry to obtain the normalized scaling. For $\bb=(16,2,2,16)^\op$ the restriction of $\sym\bK$ to the normalized group sums has diagonal entries $\alpha+16\beta,\alpha+2\beta$ and off-diagonal $2\zeta+9\beta$. Its determinant $(\alpha+16\beta)(\alpha+2\beta)-(2\zeta+9\beta)^2<-1.68$ by the same intervals, proving indefiniteness.
\end{proof}

\subsection{Steps at the balanced input}
\begin{proof}[Proof of \cref{prop:critical}, local bounds]
Write $h=\eta k_b$. For $0<h<4$, oddness and $0<\tanh(x/2)<x/2$ for $x>0$ give $|F(x)|<|x|$ for $x\ne0$, where $F(x)=x-h\tanh(x/2)$. The ratio $|F(x)|/|x|$ extends at zero to $|1-h/2|<1$. At any fixed confidence the initial margin lies in a fixed symmetric compact interval by its bounded second moment (readout independence). The ratio is uniformly below one there, so perturbations of size $h\eps$ preserve the interval for small $\eps$. Iterating the contraction and using $\log\cosh(y/2)\le y^2/8$ at observed margin $y$ proves the bound.

At $h=4$ one still has $|F(x)|<|x|$ away from zero, and $F(x)=-x+x^3/6+\mathcal{O}(x^5)$. On the same compact interval the expansion gives $|F(x)|\le|x|-c|x|^3$ for some $c>0$. Decrease $c$ so that $y-cy^3$ is increasing for nonnegative $y$ in the interval. Above $r=(2h\eps/c)^{1/3}$ the magnitude decreases by at least $c|x|^3/2$. Its inverse square thus increases by at least $c$ until entry, by $(1-u)^{-2}\ge1+2u$ for $0\le u<1$. The interval of radius $r$ is invariant by monotonicity of the bound. Squaring the magnitude estimate and including the observation error proves the claim.

For $h>4$, $h\tanh(x/2)$ is bounded and strictly concave on $x>0$, with initial slope $h/2>2$. Thus $2x_h=h\tanh(x_h/2)$ has a unique positive root. Since $F(\pm x_h)=\mp x_h$ and $|F'(\pm x_h)|=|1-2x_h/\sinh x_h|<1$, small closed intervals of equal radius about $\pm x_h$ map strictly inside one another even under errors of size $h\eps$. Conditional on hidden codes, the initial margin sums independent centered terms of size $\mathcal{O}(m^{-1/2})$ with total variance converging in probability to $2\nu\Lambda_0>0$ by \eqref{eq:moms}. The conditional Lindeberg theorem therefore gives a nondegenerate Gaussian limit (apply along almost surely convergent subsequences of the variance). The intervals have positive limiting probability and keep even the observed margin away from zero.
\end{proof}
\subsection{Attraction to the two-cycle}\label{app:cycle}
\begin{proof}[Conclusion of the proof of \cref{prop:critical}]
First take zero errors. With $y=|x|$ and $f(y)=h\tanh(y/2)-y$, the next magnitude is $|f(y)|$. The increase of $\tanh(y/2)$ and decrease of $\tanh(y/2)/y$ imply $y<f(y)<2x_h-y$ for $0<y<x_h$ and $2x_h-y<f(y)<y$ for $y>x_h$. Thus $||f(y)|-x_h|<|y-x_h|$ except at $0,x_h$. The magnitudes stay bounded and their distances to $x_h$ converge, so continuity restricts accumulation points to $0,x_h$. An orbit avoiding zero cannot accumulate there. Its first visit to $(0,2x_h)$ bounds all later distances strictly below $x_h$. Hence $|z_t|\to x_h$ except for the countably many starts hitting zero, since $F$ has three monotone pieces.

Choose $r<x_h$ and $\theta<1$ with $|F'|\le\theta$ on the radius-$r$ intervals about $\pm x_h$. For any $\xi>0$ choose $n$ so that the exact iterate at $n$ lies within $r/2$ of the cycle with probability $>1-\xi$ under the limiting Gaussian law. This set of starts is open, hence has probability $>1-2\xi$ for large $m$. Lipschitz continuity bounds the perturbation through fixed $n$ by $\mathcal{O}_n(\eps)$. Thereafter signs alternate and $||z_t|-x_h|\le\theta^{t-n}r+h\eps/(1-\theta)$, with another $2\eps$ for observations. Let $\xi\downarrow0$. Finally $2=h(1/2-x_h^2/24+\mathcal{O}(x_h^4))$ gives $x_h^2=3(h-4)+\mathcal{O}((h-4)^2)$ and $\log\cosh(x_h/2)=x_h^2/8+\mathcal{O}(x_h^4)$.
\end{proof}

\section{Experimental protocol and additional measurements}\label{app:experiments}

\subsection{Synthetic designs}\label{app:synthetic}
\begin{figure}[!t]
\centering\includegraphics[width=.87\linewidth]{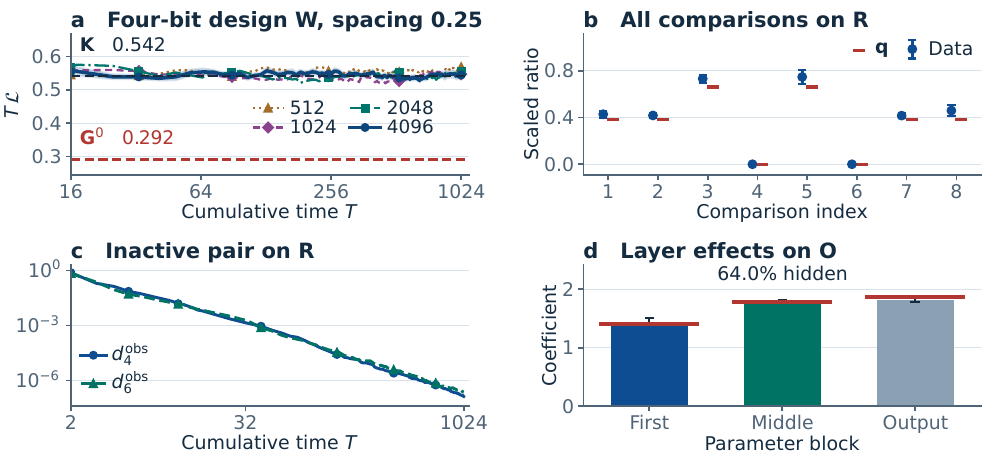}
\caption{\textbf{Testing the components of the prediction.} (a) Scaled loss on $\mathsf W$ at four widths. (b,c) Final ratios and the two vanishing ratios on $\mathsf R$. (d) Layer contributions on $\mathsf O$. Red ticks give predictions. Panels (b)--(d) use $m=4096$. Bars and shading show one SE, with shading only at width 4096.}\label{fig:sharp}
\end{figure}

The four widths through 4096 let us compare individual layers and rivals. Wider runs in Appendix~\ref{app:wider} better resolve how the gaps change with width. Figure~\ref{fig:sharp}(a) shows the separation throughout the plotted interval. The four curves finish between $0.544$ and $0.568$, against predictions of $0.542$ and $0.292$. Averaging $T\Lip/\cK$ across widths per seed and then over 24 fresh seeds gives $1.014\pm0.005$.
With 24 additional starts per design at $m=4096$, the $\mathsf W$ mean $0.5459\pm0.0057$ lies within $0.68$ SE of $\cK$ and more than $44$ SE from $\cG$. On $\mathsf{B}$, the mean $0.6059\pm0.0163$ lies closer to $\cK$ than to $\cG$ but exceeds $\cK$ by $3.29$ SE.
In Figure~\ref{fig:sharp}(b,c), entries 4 and 6 appear to be zero at the endpoint. On a logarithmic scale we see their means at $m=4096$ fall from $0.00558$ and $0.00625$ at $T=17$ to $1.36\cdot10^{-7}$ and $2.34\cdot10^{-7}$ at $T=1024$. Over ten starts the two fitted exponents are $2.60\pm0.06$ and $2.52\pm0.08$. All six active means exceed their limits at the endpoint.

Use the grids of Table~\ref{tab:designs}, four equal masses, labels $(1,2,3,1)$ and comparisons ordered by example then rival class. All five quantizers share a spacing and clip at the extreme levels. Ties round away from zero. Only shadows strictly between the extremes receive updates. We take 1023 simultaneous unit steps.

\paragraph{Independent and paired starts.}
The 312 primary runs use seeds $1,\ldots,n$ at each width for the $n$ starts in \cref{tab:main}. Additional $\mathsf W,\mathsf B$ runs use $1001,\ldots,1024$. At fixed width and seed all designs share the standard Gaussian draws, taken independently in order of first layer, readout and middle matrix. We compute each SE by dividing the sample standard deviation (divisor $n-1$) by $\sqrt n$. For the two inactive comparisons on $\mathsf{R}$, the regressions use all recorded times $T=17,25,\ldots,1017,1024$. \Cref{tab:sweep} reports scaled loss by width.

\begin{figure}[!t]
\centering
\includegraphics[width=0.90\textwidth]{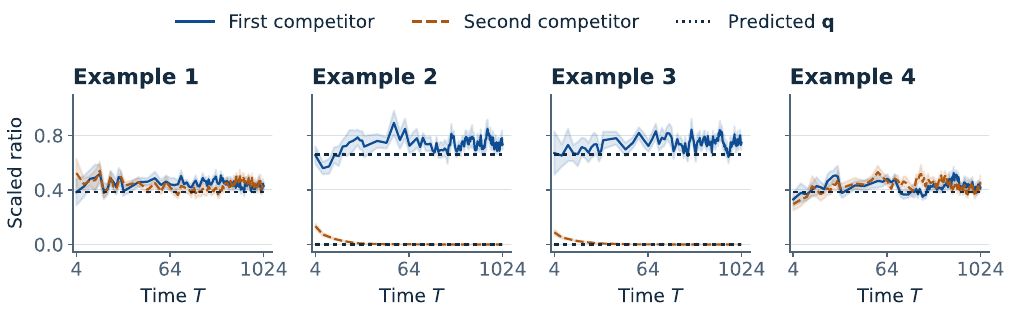}
\caption{On the correlated design $\mathsf{R}$, the scaled ratios for class 3 on example 2 and class 2 on example 3 decay. For examples 1 and 4 the two predicted limits coincide. Each panel orders competitors by increasing class index and shows mean scaled ratios from $T=4$ to $1024$ at width 4096. Shading gives one SE over ten starts.}
\label{fig:full}
\end{figure}

In Figure~\ref{fig:full}, both rivals on examples 1 and 4 have the same predicted share of the loss. On examples 2 and 3 only the first rival remains active. The falling dashed curves correspond to entries 4 and 6 in Figure~\ref{fig:sharp}(b,c).

\begin{table}[!htb]
\centering
\caption{Mean scaled loss at $T=1024$ with one SE. Doubling the width reduces the gap to the prediction $\cK$ at every step on the asymmetric design $\mathsf{A}$. For $\mathsf U$ at width 1024, the 16 starts in the table and 112 independent starts give $2.324\pm0.063$ and $2.529\pm0.025$, respectively.}
\label{tab:sweep}
\small
\setlength{\tabcolsep}{5pt}
\begin{tabular}{@{}lrrrrr@{}}
\toprule
Design & $m=512$ & $m=1024$ & $m=2048$ & $m=4096$ & $\cK$\\
\midrule
$\mathsf{O}$ & $0.554\pm0.024$ & $0.542\pm0.020$ & $0.550\pm0.018$ & $0.529\pm0.022$ &0.528\\
$\mathsf{R}$ & $2.683\pm0.191$ & $3.080\pm0.143$ & $3.236\pm0.112$ & $3.195\pm0.165$ &2.862\\
$\mathsf{W}$ & $0.568\pm0.013$ & $0.547\pm0.009$ & $0.556\pm0.007$ & $0.544\pm0.010$ &0.542\\
$\mathsf{B}$ & $0.687\pm0.039$ & $0.582\pm0.027$ & $0.631\pm0.029$ & $0.592\pm0.033$ &0.552\\
$\mathsf{U}$ & $2.987\pm0.077$ & $2.324\pm0.063$ & $2.359\pm0.062$ & $2.291\pm0.049$ &1.994\\
$\mathsf{A}$ & $13.123\pm0.663$ & $10.508\pm0.349$ & $9.600\pm0.442$ & $9.166\pm0.323$ &6.463\\
\bottomrule
\end{tabular}
\end{table}

\paragraph{Gaussian moments and complementarity.}
For each four-dimensional input we enumerate the $|\operatorname{range}Q|^4$ regions of Gaussian weight space with constant codes. A scalar cell $(l,u)$ has probability $\Phi(u)-\Phi(l)$ and unnormalized first moment $\varphi_1(l)-\varphi_1(u)$, by $\varphi_1'(t)=-t\varphi_1(t)$. Products of probabilities give the weights for $\nu$ and $\bGamma$. Replacing one factor by its first moment gives the weight for that coordinate of $\bsens{i}$. For $\Lambda_{ij}$, we weight each product of code levels by the corresponding bivariate Gaussian rectangle probability. Equivalently, we integrate the derivative with respect to correlation as in Appendix~\ref{sec:asymcert}, multiplying the density at each corner by the two jump heights. For a diagonal entry we use univariate cell probabilities. For each candidate set $\mathcal D$ of positive coordinates of $\bq$, we solve $\bP_{\mathcal D\mathcal D}\bq_{\mathcal D}=\one$, set $\bq_{\mathcal D^c}=\bzero$ and check \eqref{lcp}.

On $\mathsf{O}$ the readout, middle and first terms of \eqref{kernel} have diagonal entries $1.86112837$, $1.77779517$ and $1.40791799$, respectively. The sum is $\kappa=5.04684153$, compared with $4.81253480$ for $\bG^0$. For the nonuniform E2M1 grid at fixed scale $s=1$, numerical evaluation of the exact moment formulas gives
\[
 (\cK,\cG)\simeq
 \begin{cases}
   (0.74740,\,0.75889) & \text{on the input matrix } \bO,\\
   (4.37176,\,4.42824) & \text{on the input matrix } \bR .
 \end{cases}
\]
For E2M1 we report predictions only. Training uses the grids in \cref{tab:designs}.

\paragraph{Layer contributions.}
For example $i$, let $\bx$ be a vector of first-layer codes and write
$\bff(\bA,\bV,\bx)=\bA^\op Q(\bV\bx/\sqrt m)/\sqrt m$.
We take successive differences of the logits along
\[
 (\bA^0,\bV^0,\Xf_i^0)\ \longrightarrow\ (\bA^0,\bV,\Xf_i^0)\
 \longrightarrow\ (\bA^0,\bV,\Xf_i)\ \longrightarrow\ (\bA,\bV,\Xf_i).
\]
For each of the three replacements, let $\bg_i^{\rm diff}$ be the resulting logit change. The projected coefficient equals
$\sum_i(\bg_i^{\rm diff})^\op\pdrv{i}/\sum_i\|\pdrv{i}\|^2$.
Within each run we divide the sum of the first-layer and middle-layer coefficients by the sum of all three to obtain the hidden share. At $m=4096$ on $\mathsf{O}$, the SEs of the first-layer, middle-layer and readout coefficients are $0.0564$, $0.0299$ and $0.0355$, respectively.

\paragraph{Screening middle-layer updates.}
From \eqref{updates}, $m\|\Delta\bV_{\rm sh}\|_\infty\le b_t:=\sum_i\|\bA\Delta\pdrv{i}\|_\infty\|\Xf_i\|_\infty$. Budget $\sum_t b_t$ and restart at the same initialization with a larger budget on overrun. An entry farther from all thresholds than the remaining budget divided by $m$ can skip updates. Until the first discrepancy all codes agree, so the bound prevents that discrepancy.

Across all six designs, screened and dense losses, scaled ratios and projected contributions agreed within $5\cdot10^{-13}$ over 128 steps at width 64 and 64 steps at width 512.

\subsection{Handwritten digits}\label{app:digits}

For each of the 1797 images ($8\times8$) in the original test partition \citep{AlpaydinKaynak1998}, average nonoverlapping $2\times2$ pixel blocks. Code each of the 16 coordinates as $+r$ above its unlabeled mean over all images and $-r$ otherwise, with $r=1$ or $1/4$. In dataset order take four images per class, skipping duplicates up to sign. Use uniform masses on the same 40 examples for training and evaluation.

\paragraph{Kernel calculation.}
Orient Gaussian coordinates by the signs of the first input. For two inputs differing in $j$ signs, sum the codes on the $16-j$ agreeing and $j$ disagreeing coordinates separately to get $Z_+,Z_-$. The preactivations are $r(Z_++Z_-)$ and $r(Z_+-Z_-)$. Finite convolutions give both independent sum laws and hence the joint preactivation law. For a coordinate of $\bsens{i}$, convolve its Gaussian first moment with the other fifteen probability laws.

For $r=1/4$ the smallest eigenvalue of $\bK$ is $0.05561$ at spacing $0.50$ and $0.01707$ at spacing $0.25$. Solving the quadratic problem for $\bq$ in \cref{thm:geometry} gives 80 and 77 positive coordinates, respectively, out of 360. Replacing $\bK$ by $\bG^0$ gives constants $18.7512$ and $32.2682$. At $T=1025$ the Gram recursion gives $16.85\pm.10$ and $29.34\pm.09$. The threshold prediction is closer at spacing $0.50$ and the Gram prediction at $0.25$.

\paragraph{Paired training rules.}
Fix $r=1/4$. Each network has two hidden layers of width 512. We apply 1024 unit updates at W4A4 spacing $0.50$ or $0.25$, using the same eight initializations across spacings and training rules. The base rule of \eqref{updates} gives predictions $\cK=18.50$ and $33.48$, respectively. At $T=1025$ the measured scaled losses $16.47\pm0.31$ and $27.35\pm0.28$ fall $11\%$ and $18\%$ below the limits. The finite-time recursion predicts $16.63\pm.10$ and $30.47\pm.10$. Paired differences (training minus prediction) are $-.15\pm.28$ and $-3.12\pm.24$. At the finer spacing the measured loss is $10.3\%$ below the finite-time prediction. The negative slopes of $\log\Lip$ against $\log T$ over the final three quarters of training give exponents $1.04$ and $1.08$, close to one.

We compare the base rule with five variants. The mask sets both activation derivatives to zero outside the open code range. ReLU, $\max(0,z)$, and the sigmoid linear unit (SiLU), $z/(1+e^{-z})$, each precede the first activation quantizer in a separate run. Backpropagation uses the derivative of the chosen function. Minibatch stochastic gradient descent (SGD) samples eight examples per update. Learned step size quantization (LSQ) adds five trainable spacings to the masked rule, one per weight or activation grid \citep[Secs.~2.1--2.2]{esser2020}.

\begin{figure}[!t]
\centering
\includegraphics[width=0.81\textwidth]{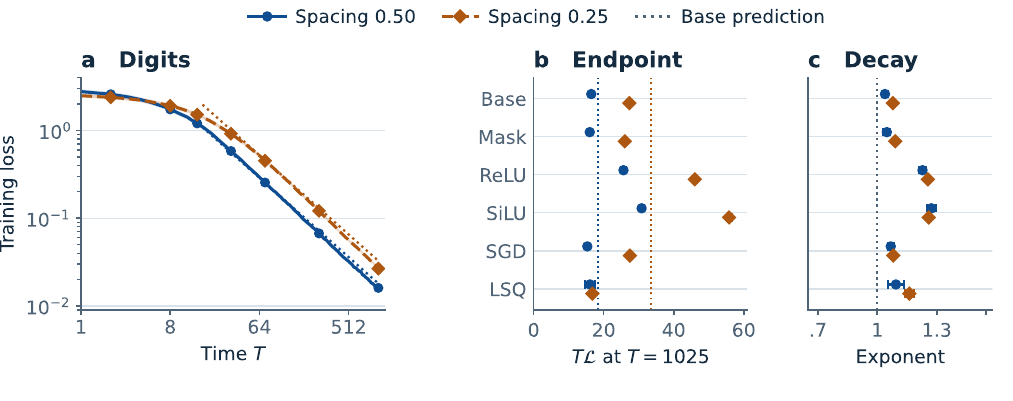}
\caption{\textbf{Digit classification at width 512.} We compare (a) training loss over time, (b) scaled loss at the final step and (c) the fitted decay exponent. Dotted lines mark the base predictions $\cK/T$, $\cK$ and one. Shading and bars show one SE over eight paired starts.}
\label{fig:digits}
\end{figure}

Figure~\ref{fig:digits}(a) shows nearly parallel measured and predicted loss curves at late times. The vertical gap persists. In (b), every fixed-grid pair has higher final loss at the smaller spacing (Table~\ref{tab:digits}). With LSQ the gap shrinks to $0.69\pm1.42$, positive in six of eight pairs. Panel (c) shows why a steeper slope can accompany a higher final loss. SiLU gives exponents $1.27$ and $1.26$ yet the largest scaled losses, $30.84$ and $55.82$. Whether the ReLU and SiLU exponents persist remains open.
Pair all rules and spacings by seeds 0 through 7. The mask uses $\one_{\{|z|<7s\}}$ at both activation quantizers. ReLU and SiLU retain the base quantizer derivatives and differentiate the first-layer nonlinearity, with $\mathrm{ReLU}'(0)=0$. SGD draws a fresh uniform subset of eight distinct examples per step. Evaluate on all 40 examples.

LSQ starts from the masked rule and trains a separate spacing for each of the three weight matrices and two activation arrays. Let $Q_s(z)$ denote the output of the symmetric quantizer with spacing $s$. Following \citet[Secs.~2.1--2.2]{esser2020}, we use the surrogate derivative with respect to $s$
\[
 \frac{Q_s(z)}{s}-\frac{z}{s}\one_{\{|z|<7s\}} .
\]
For an array of $n_{\rm elt}$ entries, we multiply the gradient of the spacing by $1/\sqrt{7n_{\rm elt}}$. Each hidden activation array has $n_{\rm elt}=40m$. No spacing reached the lower bound $10^{-4}$.

Per start we negate the least-squares slope of $\log\Lip$ against $\log T$ at updates $256,272,\ldots,1024$ (Table~\ref{tab:digits}). All 96 runs classify every training example correctly at the endpoint. Signals use mean wrong-class probability over the sampled examples.

\begin{table}[!htb]
\centering
\caption{Learning the spacings reduces the effect of their initial values on the digit loss. The paired difference subtracts the final $T\Lip$ at initial spacing $0.50$ from the value at $0.25$, with $T=1025$. We report means over eight starts, with one SE for loss, exponent and paired difference.}
\label{tab:digits}
\small
\setlength{\tabcolsep}{3pt}
\begin{tabular*}{\linewidth}{@{\extracolsep{\fill}}lrrrrrrr@{}}\toprule
 & \multicolumn{2}{c}{Scaled loss $T\Lip$} & \multicolumn{2}{c}{Decay exponent} & Paired & \multicolumn{2}{c}{$U_k/\sqrt m$}\\
\cmidrule(lr){2-3}\cmidrule(lr){4-5}\cmidrule(lr){7-8}
Rule & $s=0.50$ & $s=0.25$ & $s=0.50$ & $s=0.25$ & difference & $s=0.50$ & $s=0.25$\\
\midrule
Base & $16.47\pm0.31$ & $27.35\pm0.28$ & $1.039\pm0.015$ & $1.078\pm0.009$ & $10.87\pm0.34$ & $3.32$ & $5.06$\\
Mask & $16.04\pm0.21$ & $26.05\pm0.21$ & $1.048\pm0.017$ & $1.090\pm0.007$ & $10.01\pm0.29$ & $3.32$ & $4.95$\\
ReLU & $25.67\pm0.65$ & $46.02\pm0.61$ & $1.228\pm0.019$ & $1.255\pm0.008$ & $20.35\pm0.55$ & $5.73$ & $8.51$\\
SiLU & $30.84\pm0.59$ & $55.82\pm0.70$ & $1.273\pm0.022$ & $1.259\pm0.009$ & $24.97\pm0.50$ & $6.63$ & $9.53$\\
SGD & $15.35\pm0.24$ & $27.50\pm0.22$ & $1.068\pm0.016$ & $1.081\pm0.008$ & $12.15\pm0.25$ & $3.33$ & $5.07$\\
LSQ & $16.11\pm1.43$ & $16.80\pm0.40$ & $1.094\pm0.040$ & $1.161\pm0.023$ & $0.69\pm1.42$ & $3.46$ & $4.16$\\
\bottomrule\end{tabular*}
\end{table}

\subsection{Matched trajectories and response measurements}\label{app:replication}
\begin{figure}[!t]\centering
\includegraphics[width=.72\linewidth]{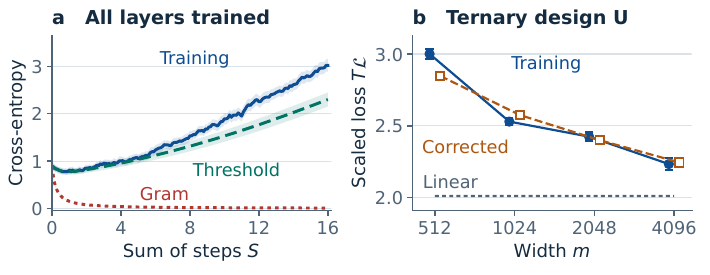}
\caption{\textbf{Training and response calibration.} (a) Loss on $\mathcal X'$ over $0\le S\le16$ at width 16,384 (24 starts). (b) Response measured at width 1024 improves the prediction on $\mathsf U$ at four widths. Bands and bars give one SE.}\label{fig:extra}
\end{figure}
In Figure~\ref{fig:extra}(a), over $0\le S\le16$ the mean loss rises from $0.891$ to $3.019\pm0.134$ at $S=16$. The threshold recursion gets the direction right but predicts only $2.298\pm0.148$. The Gram prediction falls to $0.00983$. Halving the first-layer step brings the measured endpoint down to $0.557\pm0.038$, and freezing that layer gives $0.154\pm0.006$.
In Figure~\ref{fig:extra}(b) we use the response measured at width 1024 to rescale the prediction on $\mathsf U$. The absolute error falls at every width, from $0.99$ to $0.15$ at $m=512$ and from $0.22$ to $0.01$ at $m=4096$. At width 1024 the original 16 starts give $2.324\pm.063$ and 112 fresh starts give $2.529\pm.025$, both after 1023 updates with no exclusions.

On $\mathsf A$ the means fall from $13.12$ through $10.51$ and $9.60$ to $9.17$, still $42\%$ above $\cK$ at width 4096. At widths $1024,2048,4096$ the corrected predictions are $11.81,10.00,9.58$ against $10.24,9.80,8.82$ on 24 fresh starts per width. On $\mathsf R$ the same calculation gives $3.10,3.09,3.32$ against $3.08,3.24,3.19$. Averaging along one direction can miss differences between competing classes.
\paragraph{Paired training runs.}
On $\mathcal X^{\prime}$ at each width all 24 paired starts give the ordering below for the three first-layer factors $a$ after 160 steps of size $0.1$. For the separate balanced task ($b=10$, $\eta k_b=6$), the last columns give mean peak absolute margin over steps 1--200, count at zero and median first hitting time. The two times censored at 200 exceed both central observations.
\begin{table}[H]\centering\footnotesize\caption{Reducing the first-layer step lowers the loss on $\mathcal X^{\prime}$ at $S=16$. On the balanced task, wider networks take longer to hit zero margin.}
\begin{tabular*}{\linewidth}{@{\extracolsep{\fill}}lrrrrrr@{}}\toprule
&\multicolumn{3}{c}{Three inputs, cross-entropy at $S=16$}&\multicolumn{3}{c}{Balanced labels, 200 updates}\\
\cmidrule(lr){2-4}\cmidrule(lr){5-7}
$m$&Frozen&Half step&Full step&Peak magnitude&At zero&Median step\\\midrule
1024&$.157\pm.008$&$.621\pm.061$&$1.500\pm.077$&$2.599\pm.175$&12/12&30.5\\
4096&$.157\pm.006$&$.679\pm.076$&$2.870\pm.152$&$2.534\pm.059$&12/12&41.5\\
16384&$.154\pm.006$&$.557\pm.038$&$3.019\pm.134$&$2.519\pm.100$&8/10&106\\\bottomrule
\end{tabular*}
\end{table}
\paragraph{Ternary inputs.}
We drew 29,382 triples of independent uniform nonzero vectors in $\{-20,\ldots,20\}^3$ using the PCG64 generator with seed 3212026. For the unit ternary grid, one triple had a normalized principal minor $\det(\bK_{JJ})/\prod_{j\in J}K_{jj}<-0.003$. Multiplying all inputs by 20 preserves the first codes since the inner products are integers, yet raises the count to 870. Diagonal stability would make all principal minors positive, since the scaled principal submatrices would have eigenvalues with positive real part. The test alone does not imply training failure.

\paragraph{Finite time and signal.}
Each cell gives the threshold prediction for $T\Lip$ followed by the measured $U_k/\sqrt m$, averaged over the same starts as Table~\ref{tab:sweep}. On $\mathsf W$ with one uniform example per step at $m=1024$, 24 fresh starts in runs independent of Table~\ref{tab:E2} give $0.540\pm.009$ against $0.516\pm.001$ using the same draws. The mean normalized signal is $0.147$.
\begin{table}[H]\centering\footnotesize\caption{The finite-time prediction changes little as the normalized signal falls. Each cell gives predicted $T\Lip$ and measured $U_k/\sqrt m$.}
\begin{tabular*}{\linewidth}{@{\extracolsep{\fill}}lrrrrrr@{}}\toprule
$m$&$\mathsf O$&$\mathsf R$&$\mathsf W$&$\mathsf B$&$\mathsf U$&$\mathsf A$\\\midrule
512&.520 / .189&2.892 / .808&.539 / .197&.549 / .217&2.008 / .733&6.577 / 2.073\\
1024&.521 / .130&2.889 / .573&.540 / .136&.550 / .150&2.008 / .474&6.566 / 1.344\\
2048&.524 / .101&2.890 / .401&.541 / .101&.551 / .110&2.012 / .337&6.579 / .923\\
4096&.524 / .070&2.890 / .280&.541 / .071&.549 / .073&2.011 / .230&6.558 / .628\\\bottomrule
\end{tabular*}
\end{table}
\paragraph{Prescribed signals.}
At $v=L/\sqrt m=j/32$, $0\le j\le64$, we drive all layers along $\bu=L\bq/\cK$ in equal increments. Write $g(v)=\bq^\op\overline{(\bmu-\bmu^0)}/\sqrt m$, averaging over initializations. Since $\bq^\op\bP\bq=\cK$, linear response gives $g(v)=v$. The entries are the fractional loss $1-g(v)/v$.
\begin{table}[H]\centering\footnotesize\caption{At fixed normalized signal, the fractional loss of response varies little across widths.}
\begin{tabular*}{\linewidth}{@{\extracolsep{\fill}}lrrrrrrrrr@{}}\toprule
& &\multicolumn{4}{c}{$\mathsf U$, normalized signal $v$}&\multicolumn{4}{c}{$\mathsf W$, normalized signal $v$}\\
\cmidrule(lr){3-6}\cmidrule(lr){7-10}
$m$&Starts&$1/4$&$1/2$&$1$&$2$&$1/4$&$1/2$&$1$&$2$\\\midrule
256&64&.072&.139&.241&.364&.043&.050&.097&.257\\
1024&40&.078&.142&.246&.364&.030&.043&.089&.253\\
4096&16&.081&.142&.243&.365&.025&.041&.087&.253\\
16384&5&.072&.145&.244&.365&.023&.038&.086&.252\\\bottomrule
\end{tabular*}
\end{table}
For Figure~\ref{fig:extra}(b), we interpolate $g$ linearly from 160 starts at width 1024. In the recursion of Section~\ref{sec:experiments}, evaluate the next signal at $\bmu^0+[g(v)/v]\bP\bu$, taking the factor as one at zero. We match initial scores across the $112,112,64,32$ fresh training runs. The measured means are $3.001,2.529,2.424,2.233$, versus $2.848,2.575,2.400,2.245$ after correction. We estimate prediction SEs by independently resampling calibration and paired training starts 400 times. For $\mathsf A$ and $\mathsf R$ we use 40 calibration starts per design.

\subsection{Width, sampling and critical steps}\label{app:wider}
\begingroup
\setlength{\tabcolsep}{2pt}
\setlength{\intextsep}{4pt plus 1pt minus 1pt}
\renewcommand{\arraystretch}{1.12}
\paragraph{Paired predictions.}
We start both recursions at each network's initial scores. For each start we divide the difference between training and the threshold prediction by that prediction and report the gap as a percentage. We compare $T\Lip$ at the endpoint and averages of $T\Lip$ over $\log T$ from $T=64$ to the endpoint. The $\pm$ values give one SE across starts.
\begin{table}[H]
\centering\footnotesize
\caption{Digits at $T=1025$ with W4A4 spacing $1/4$. The limits $(\cK,\cG)$ are $(9.01,4.14)$ for pixels $\pm1$ and $(33.48,32.27)$ for $\pm1/4$. With $\pm1/4$, the Gram prediction is closer at the endpoint for $m=1024$, but the average at $m=16{,}384$ exceeds the Gram prediction by $(4.9\pm0.4)\%$.}\label{tab:E1}
\begin{tabular*}{\linewidth}{@{\extracolsep{\fill}}lrrrrrrr@{}}
\toprule
Pixels & $m$ & Starts & Measured $T\Lip$ & Threshold & Gram & Final gap (\%) & Average gap (\%)\\
\midrule
$\pm 1$ & $1024$ & $24$ & $8.88\pm 0.05$ & $8.31$ & $3.80$ & $+6.8\pm 0.7$ & $+6.1\pm 0.5$ \\
 & $4096$ & $24$ & $8.50\pm 0.04$ & $8.30$ & $3.80$ & $+2.3\pm 0.4$ & $+2.5\pm 0.3$ \\
 & $8192$ & $16$ & $8.47\pm 0.04$ & $8.28$ & $3.79$ & $+2.3\pm 0.4$ & $+1.7\pm 0.3$ \\
 & $16{,}384$ & $12$ & $8.37\pm 0.06$ & $8.32$ & $3.81$ & $+0.6\pm 0.6$ & $+1.2\pm 0.3$ \\
\addlinespace[2pt]
$\pm 1/4$ & $1024$ & $24$ & $29.3\pm 0.2$ & $30.5$ & $29.4$ & $-3.9\pm 0.4$ & $-0.1\pm 0.3$ \\
 & $4096$ & $24$ & $30.5\pm 0.1$ & $30.5$ & $29.4$ & $+0.2\pm 0.3$ & $+0.8\pm 0.2$ \\
 & $8192$ & $16$ & $30.7\pm 0.2$ & $30.5$ & $29.3$ & $+0.6\pm 0.4$ & $+1.1\pm 0.2$ \\
 & $16{,}384$ & $8$ & $30.7\pm 0.2$ & $30.7$ & $29.5$ & $+0.3\pm 0.6$ & $+0.9\pm 0.3$ \\
\bottomrule
\end{tabular*}
\end{table}
\begin{table}[H]
\centering\footnotesize
\caption{Four designs at $T=1024$. The limits $(\cK,\cG)$ are $(6.463,3.611)$ on $\mathsf A$, $(1.994,0.896)$ on $\mathsf U$, $(2.862,2.977)$ on $\mathsf R$ and $(0.542,0.292)$ on $\mathsf W$. The last four rows sample one example per step. All other rows use full batches.}\label{tab:E2}
\begin{tabular*}{\linewidth}{@{\extracolsep{\fill}}lrrrrrrr@{}}
\toprule
Design & $m$ & Starts & Measured $T\Lip$ & Threshold & Gram & Final gap (\%) & Average gap (\%)\\
\midrule
$\mathsf A$ & $1024$ & $24$ & $10.45\pm 0.33$ & $6.56$ & $3.62$ & $+59.2\pm 5.0$ & $+45.2\pm 2.1$ \\
 & $4096$ & $64$ & $8.88\pm 0.12$ & $6.57$ & $3.63$ & $+35.1\pm 1.8$ & $+24.9\pm 1.0$ \\
 & $16{,}384$ & $64$ & $8.08\pm 0.10$ & $6.58$ & $3.63$ & $+22.9\pm 1.5$ & $+16.6\pm 0.7$ \\
 & $65{,}536$ & $32$ & $7.50\pm 0.08$ & $6.58$ & $3.63$ & $+14.0\pm 1.1$ & $+10.2\pm 0.8$ \\
\addlinespace[2pt]
$\mathsf U$ & $1024$ & $24$ & $2.54\pm 0.06$ & $2.01$ & $0.90$ & $+26.5\pm 2.9$ & $+18.3\pm 1.7$ \\
 & $4096$ & $48$ & $2.27\pm 0.04$ & $2.01$ & $0.90$ & $+13.0\pm 1.9$ & $+9.2\pm 0.9$ \\
 & $16{,}384$ & $48$ & $2.14\pm 0.03$ & $2.01$ & $0.90$ & $+6.2\pm 1.3$ & $+5.4\pm 0.6$ \\
 & $65{,}536$ & $24$ & $2.06\pm 0.03$ & $2.01$ & $0.90$ & $+2.7\pm 1.5$ & $+2.6\pm 0.6$ \\
\addlinespace[2pt]
$\mathsf R$ & $1024$ & $24$ & $3.08\pm 0.11$ & $2.89$ & $3.01$ & $+6.4\pm 3.8$ & $+7.8\pm 1.7$ \\
 & $4096$ & $48$ & $3.17\pm 0.07$ & $2.89$ & $3.01$ & $+9.7\pm 2.3$ & $+10.4\pm 1.1$ \\
 & $16{,}384$ & $48$ & $3.08\pm 0.05$ & $2.89$ & $3.01$ & $+6.7\pm 1.8$ & $+8.8\pm 0.8$ \\
 & $65{,}536$ & $24$ & $3.15\pm 0.06$ & $2.89$ & $3.01$ & $+9.0\pm 2.2$ & $+3.8\pm 0.9$ \\
\addlinespace[2pt]
$\mathsf W$ & $1024$ & $24$ & $0.544\pm 0.008$ & $0.540$ & $0.291$ & $+0.7\pm 1.5$ & $+1.0\pm 0.9$ \\
 & $4096$ & $48$ & $0.546\pm 0.004$ & $0.541$ & $0.291$ & $+1.0\pm 0.7$ & $+0.7\pm 0.4$ \\
 & $16{,}384$ & $24$ & $0.543\pm 0.005$ & $0.541$ & $0.291$ & $+0.5\pm 0.9$ & $+0.8\pm 0.4$ \\
 & $32{,}768$ & $12$ & $0.546\pm 0.006$ & $0.540$ & $0.291$ & $+1.0\pm 1.0$ & $+0.9\pm 0.5$ \\
\addlinespace[2pt]
$\mathsf W$, one example & $1024$ & $24$ & $0.529\pm 0.008$ & $0.516$ & $0.134$ & $+2.5\pm 1.6$ & $+2.4\pm 1.3$ \\
 & $4096$ & $48$ & $0.524\pm 0.003$ & $0.520$ & $0.155$ & $+0.8\pm 0.7$ & $+1.1\pm 0.6$ \\
 & $16{,}384$ & $24$ & $0.522\pm 0.006$ & $0.514$ & $0.122$ & $+1.4\pm 1.0$ & $+1.3\pm 0.6$ \\
 & $32{,}768$ & $12$ & $0.525\pm 0.007$ & $0.518$ & $0.147$ & $+1.4\pm 1.3$ & $+0.8\pm 0.6$ \\
\bottomrule
\end{tabular*}
\end{table}
\begin{table}[H]
\centering\footnotesize
\caption{Decay exponents for the two inactive comparisons on $\mathsf R$. The last column averages the two measured exponents and subtracts the finite-time threshold prediction. The limiting exponent is $2.329$. At $m=65{,}536$ the Gram recursion gives $2.38$, close to the threshold prediction.}\label{tab:E3}
\begin{tabular*}{\linewidth}{@{\extracolsep{\fill}}rrrrrr@{}}
\toprule
$m$ & Starts & Comparison 4 & Comparison 6 & Threshold & Mean difference\\
\midrule
$1024$ & $24$ & $2.76\pm 0.06$ & $2.81\pm 0.08$ & $2.42$ & $0.37\pm 0.06$ \\
$4096$ & $48$ & $2.63\pm 0.04$ & $2.66\pm 0.04$ & $2.40$ & $0.25\pm 0.03$ \\
$16{,}384$ & $48$ & $2.60\pm 0.03$ & $2.63\pm 0.04$ & $2.40$ & $0.22\pm 0.03$ \\
$65{,}536$ & $24$ & $2.49\pm 0.04$ & $2.50\pm 0.04$ & $2.40$ & $0.09\pm 0.03$ \\
\bottomrule
\end{tabular*}
\end{table}
\begin{table}[H]
\centering\footnotesize
\caption{Critical step at $b=100$, $m=65{,}536$. For each of 24 starts per step size, we average absolute margins over steps 10--40. The table gives the median across starts and the count below $0.5$. The response per unit signal is the least-squares slope of margin change against signal over steps with absolute margin at least one and $\eta k_b\ge4.5$. Divided by $k_b$, the slope is $0.999\pm0.006$, $1.003\pm0.004$ and $1.006\pm0.005$ at widths 4096, 16,384 and 65,536.}\label{tab:E4}
\begin{tabular*}{\linewidth}{@{\extracolsep{\fill}}lrrrrrrr@{}}
\toprule
$\eta k_b$ & $2$ & $3$ & $3.5$ & $4.5$ & $5$ & $6$ & $8$ \\
\midrule
Median average absolute margin & $0.08$ & $0.12$ & $0.23$ & $1.12$ & $1.69$ & $2.43$ & $3.70$ \\
Threshold prediction & $0$ & $0$ & $0$ & $1.24$ & $1.78$ & $2.58$ & $3.83$ \\
Gram prediction & $102$ & $153$ & $178$ & $229$ & $255$ & $306$ & $408$ \\
Starts with average below $0.5$ & $24$ & $23$ & $18$ & $5$ & $3$ & $2$ & $0$ \\
\bottomrule
\end{tabular*}
\end{table}
\begin{table}[H]
\centering\footnotesize
\caption{Cross-entropy $\Lip$ at step size $0.1$. Each pair starts at identical weights and equal loss. At $S=16$ all 272 pairs show lower loss on $\mathcal X$ and higher loss on $\mathcal X'$ than at initialization. $\bK$ and $\bG^0$ give finite-time predictions.}\label{tab:E5}
\begin{tabular*}{\linewidth}{@{\extracolsep{\fill}}lrrrrrrrrrr@{}}
\toprule
& & & \multicolumn{3}{c}{$\mathcal X$, $S=16$} & \multicolumn{2}{c}{$\mathcal X'$, $S=8$} & \multicolumn{3}{c}{$\mathcal X'$, $S=16$}\\
\cmidrule(lr){4-6}\cmidrule(lr){7-8}\cmidrule(lr){9-11}
Batch & $m$ & Starts & Measured & $\bK$ & $\bG^0$ & Measured & $\bK$ & Measured & $\bK$ & $\bG^0$\\
\midrule
Full & $4096$ & $48$ & $0.149\pm 0.005$ & $0.140$ & $0.122$ & $1.67\pm 0.08$ & $1.46$ & $2.80\pm 0.07$ & $2.49$ & $0.010$ \\
 & $16{,}384$ & $48$ & $0.146\pm 0.003$ & $0.139$ & $0.121$ & $1.61\pm 0.08$ & $1.42$ & $3.21\pm 0.09$ & $2.45$ & $0.010$ \\
 & $65{,}536$ & $40$ & $0.140\pm 0.006$ & $0.138$ & $0.121$ & $1.43\pm 0.10$ & $1.42$ & $2.86\pm 0.15$ & $2.44$ & $0.010$ \\
\addlinespace[2pt]
One example & $4096$ & $48$ & $0.155\pm 0.008$ & $0.140$ & $0.120$ & $1.72\pm 0.09$ & $1.55$ & $2.82\pm 0.10$ & $2.51$ & $0.009$ \\
 & $16{,}384$ & $48$ & $0.151\pm 0.005$ & $0.139$ & $0.118$ & $1.69\pm 0.09$ & $1.50$ & $3.07\pm 0.10$ & $2.45$ & $0.009$ \\
 & $65{,}536$ & $40$ & $0.144\pm 0.006$ & $0.139$ & $0.120$ & $1.62\pm 0.12$ & $1.52$ & $2.84\pm 0.17$ & $2.46$ & $0.009$ \\
\bottomrule
\end{tabular*}
\end{table}
\begin{table}[H]
\centering\footnotesize
\caption{One input at odd width $160{,}001$. For 600 starts per column we follow successive threshold crossings in the small-step limit. At $x=\log T/\sqrt m$ the prediction is $1/G'(v)$ with $G(v)=x$ (\cref{thm:kink}). All five values precede the corner at $x\simeq1.562$.}\label{tab:E6}
\begin{tabular*}{\linewidth}{@{\extracolsep{\fill}}lrrrrr@{}}
\toprule
$\log T/\sqrt m$ & $0.05$ & $0.1$ & $0.3$ & $0.8$ & $1.2$ \\
\midrule
Mean $T\Lip$ & $0.354\pm 0.001$ & $0.362\pm 0.001$ & $0.396\pm 0.001$ & $0.550\pm 0.001$ & $0.822\pm 0.002$ \\
Limit & $0.355$ & $0.362$ & $0.397$ & $0.549$ & $0.826$ \\
\bottomrule
\end{tabular*}
\end{table}
\paragraph{Independent checks.}
The wider runs trace the approach to the prediction beyond $m=4096$. For $\mathsf A,\mathsf U,\mathsf R,\mathsf W$ at widths $1024$ and $4096$ (using the 112 fresh starts on $\mathsf U$ at $1024$), and for $\mathcal X'$ at $m=16{,}384$, the nine means differ from the corresponding independent runs by at most $1.2$ combined SEs.
\endgroup

\paragraph{What the measurements resolve.}
On $\mathsf A$ and $\mathsf U$ the gaps shrink but remain positive at the largest width. A combination of $m^{-1/4}$ and $m^{-1/2}$ fits both without an intercept. The fit cannot establish a rate or a zero limit. \Cref{main} concerns growing time and width. On $\mathsf R$ the final gap shows no trend and the largest drop in the averaged gap occurs at the last width ($8.8\%$ to $3.8\%$). Above the critical step the median amplitude is about $3.5$--$10\%$ below the prediction. At $\eta k_b=4.5,5,6$, respectively, five, three and two of 24 starts have mean absolute margin below $0.5$ over steps 10--40 (Table~\ref{tab:E4}). On $\mathcal X'$ at $S=16$ the full-batch excesses are $12.5\%,30.8\%,17.5\%$ in order of increasing width. The endpoint $S=16$ lies beyond $m^\gamma$ for all three widths and $0<\gamma<1/18$. \Cref{thm:failure} gives an asymptotic lower bound on growth, which allows faster growth.
\end{document}